\documentclass[11pt,a4paper]{article}
\usepackage[fontset=fandol,heading=false,scheme=plain]{ctex}
\usepackage[margin=2.4cm]{geometry}
\usepackage{amsmath,amssymb}
\usepackage{booktabs,graphicx,array,multirow,adjustbox}
\usepackage{pgfplots,pgfplotstable}
\pgfplotsset{compat=1.18}
\usetikzlibrary{positioning,calc}
\usepackage[numbers,sort&compress]{natbib}
\usepackage{xcolor}
\usepackage[colorlinks=true,linkcolor=blue!60!black,citecolor=blue!60!black,urlcolor=blue!60!black]{hyperref}
\usepackage{caption}
\xeCJKsetup{CJKmath=true}
\newcommand{\paperTitle}{Dynamic Processing During Generation: Quality Checking and Rewind in the LLM Inference Server}
\newcommand{\paperTitleZh}{生成中的动态处理:大模型推理服务端的质量检查与回退}
\newcommand{\paperAuthor}{Liwei Zhang$^{1}$ \qquad Xinguang Xiao$^{2}$ \qquad Mochen Guan$^{1}$\\[0.2em]
ZhiMing Tong$^{1}$ \qquad Linzhe Li$^{1,*}$\\[0.3em]
\normalsize $^{1}$Landi Lab \qquad $^{2}$Antiy Labs \qquad $^{*}$Corresponding author\\
\normalsize\texttt{z@metiy.xyz} \quad \texttt{seak@antiy.cn} \quad \texttt{gmc@antiy.cn}\\
\normalsize\texttt{mynameistong@163.com} \quad \texttt{lilinzhe@antiy.cn}}
\newcommand{\paperAuthorZh}{张栗伟(Liwei Zhang)$^{1}$ \quad 肖新光(Xinguang Xiao)$^{2}$ \quad 关墨辰(Mochen Guan)$^{1}$\\[0.2em]
童志明(ZhiMing Tong)$^{1}$ \quad 李林哲(Linzhe Li)$^{1,*}$\\[0.4em]
\normalsize $^{1}$澜砥实验室(Landi Lab) \qquad $^{2}$安天实验室(Antiy Labs) \qquad $^{*}$通讯作者\\
\normalsize\texttt{z@metiy.xyz} \quad \texttt{seak@antiy.cn} \quad \texttt{gmc@antiy.cn}\\
\normalsize\texttt{mynameistong@163.com} \quad \texttt{lilinzhe@antiy.cn}}

\title{\paperTitle}
\author{\paperAuthor}
\date{December 2026}

\begin{document}

\IfFileExists{en.tex}{%
\maketitle
\begin{abstract}
Almost all components of the inference server are there for speed, and output quality is treated as the model's own business. This paper proposes the Quality Checker (QC): while the large model generates, the server hands the output paragraph by paragraph to a checker and, depending on the verdict, continues, rewinds and rewrites, or ends the thinking phase; the server thus reads its own output during generation, judges it, and acts on it, which we call intelligent inference serving. Rewind stores no snapshot: the server cancels the request and continues from the kept output, and thanks to the prefix cache only a few dozen to a little over a hundred tokens are recomputed, with no change to the scheduler. We implemented QC in SGLang and evaluated it on a character-level 27B model; we draw four conclusions. First, asking directly ``is there a hallucination'' does not work: all four checkers are close to random guessing. Second, the server holds the complete session and should make the question narrow: rules do verbatim verification, and the checker only judges whether session facts are consistent. Asked this way, stock Qwen3.8-27B, without decision training, gets all 1,197 tool-related trap questions right and is unaffected by growing the material to about 59k tokens or by placing the list before or after it; the decision-trained 35B-A3B flips verdicts with placement under long material, and neither the 9B nor the 122B-A10B model is good enough. Third, rewind needs a clue: in production cases of ``saying it has no such tool when it plainly does'', rewriting with only a new random seed only lowers the share of outputs that still deny from 69\% to 47\%, while writing the checker's clue into the context brings it to 11\%. Fourth, repetitive thinking must also be asked narrowly: comparing the paragraph just written pairwise with each earlier one raises the AUC of the two best checkers from 0.94–0.95 to 0.99, and rules plus ``end the thinking phase when the budget runs out'' cut severe loops from 5.2\% to 0.3\%.

\end{abstract}
\noindent\small This document contains the full paper in English followed by the full paper in Chinese (p.~\pageref{sec:zh}). Both versions describe the same design and report the same numbers.
\normalsize
\section{Introduction}
Almost all of the components added to the inference server in recent years are there for speed: the prefix cache saves repeated prefill, and continuous batching raises throughput. They have one thing in common: they do not change what the model outputs, only how fast it is produced. Output quality is treated as the model's own business, and the server does not get involved.

But the server is in fact a good place to handle quality problems, for two reasons. First, it controls generation: bad output can be seen during generation, and the earlier it is handled the cheaper it is---waiting for the model to finish a loop thousands of characters long and then retrying the whole response wastes both compute and the user's time. Second, it holds the complete session: the tool list, the calls already made and their results, and the material the user provided are all in the request, so the server can directly verify whether the output is consistent with these facts. This paper is concerned with two kinds of problems. One is loops and repetition in thinking, including stutter (the same short stretch of text appearing again and again), which are concentrated in the thinking phase \citep{lazaridis2026neuron}; on the character-level 27B model we serve (hereafter the generator), loops, stutter and overlong thinking together account for 7 of the 856 outputs in our internal evaluation set (0.8\%, judged by a large model, with the criteria corrected by manual spot checks), and in a little over one day of real agent requests in production, 4.7\% of requests had repeated paragraphs in their thinking as detected by rules (Section 8.10). The other is hallucination that contradicts session facts, for example the model saying it does not have a tool that is plainly in the tool list; its incidence is very low (under 1\% for the one class we measured), it is hard to push down further by training, and it is costly when it occurs. Existing approaches are either rules (repetition detection, length limits), which cannot detect semantic-level problems \citep{khan2026companion}, or fixing the model on the training side, which takes a long cycle and does not fix it completely.

This paper proposes a new serving-side component, the \textbf{Quality Checker} (QC hereafter). With it, the server no longer just passes the model's output through: during generation it reads the content it is producing, judges it, and acts on the verdict by continuing, rewinding and rewriting, rewriting with a clue, or ending the current phase. We call these judgments and actions taken by the server on the output during generation \textbf{dynamic processing during generation}, and inference serving with this capability \textbf{intelligent inference serving}; ``intelligent'' here means only this, and it does not cover optimizations at the scheduling or routing level. Quality checking is the first instance of dynamic processing: segmentation, optimistic execution, rewind without snapshots and the retract protocol do not depend on what is being checked, and in principle the same mechanism can carry other processing during generation.

Concerning how the server checks, this paper answers three questions: when to check, what to ask, and what to do once a problem is found. The design of QC has five key points:

\begin{enumerate}
\item \textbf{Check by paragraph} (Section 3.2). A paragraph is the smallest semantically complete unit, and there are 40 to 1,500 times fewer calls than with per-token checking, so a real model is affordable.
\item \textbf{Optimistic execution} (Section 3.4). Checking does not block generation, and generation never pauses; a gate is placed only at phase handoffs, where it waits for at most one check.
\item \textbf{The server poses narrow questions} (Section 4). The server compiles the session into facts, has rules verify whatever can be verified verbatim, and asks the checker only to judge consistency.
\item \textbf{Rewind without snapshots} (Section 5). The server cancels the request and continues from the kept output, and thanks to the prefix cache only a few dozen to a little over a hundred tokens are recomputed; this also holds for hybrid models with recurrent-state layers, and the scheduler needs no change. On a rewind, the checker's clue can be written into the context.
\item \textbf{Two release modes and a streaming protocol} (Section 6). When the client declares support, output is streamed while being checked and discarded content is taken back with a retract event; otherwise a paragraph is held and released once it passes. Old clients remain fully compatible.
\end{enumerate}
The experiments lead to four main conclusions:

\begin{enumerate}
\item \textbf{Asking whether a whole response contains a hallucination does not work} (Sections 8.2 and 8.3). All four checkers are close to random guessing; for one class of verifiable hallucination with an incidence of 0.71\%, they detect only 1\%–28\% of such cases.
\item \textbf{Make the question narrow; the checker need not be a decision model} (Sections 4.2, 4.3, and 8.4–8.6; Appendix A). Verbatim verification goes to rules, and once session facts are organized the checker only judges consistency. Asked this way, stock Qwen3.8-27B, without decision training, gets all 1,197 tool-related trap questions right, unaffected both by growing the material to about 59k tokens and by placing the list before or after it; the 35B-A3B with decision training (training a model to give option probabilities for typed questions in one forward pass, see Section 2) detects 98.1\% with a false-alarm rate of 0.4\%, but under long material 10\%–16\% of its verdicts flip when the placement changes; neither the 9B nor the 122B-A10B model is good enough.
\item \textbf{Rewind needs a clue} (Section 8.11). In 8 production cases of ``saying it has no such tool when it plainly does'', rewriting with only a new random seed only lowers the share of outputs that still deny from 69\% to 47\%; writing the checker's clue into the context before rewriting brings it to 11\%.
\item \textbf{Repetitive thinking must also be asked narrowly} (Sections 8.7 and 8.9). Pairwise comparison of paragraphs raises the AUC of the two best checkers from 0.94–0.95 to 0.99; rules plus ``end the thinking phase when the budget runs out'' cut severe loops from 5.2\% to 0.3\%.
\end{enumerate}
The rest of the paper is organized as follows. Section 2 reviews related work. Section 3 gives the overall design of QC: how the output is segmented, when it is checked, and how a verdict becomes an action. Section 4 describes how the server uses the session it holds to make the question narrow; this is the core of the paper. Section 5 describes rewind without snapshots, Section 6 the client-facing release modes and streaming protocol, and Section 7 the integration into SGLang. Section 8 is the evaluation: it first shows why asking about the whole response does not work, then tests the narrow questions posed by the server and the choice of checker, and then the cost of the mechanism and the end-to-end effect. Sections 9 and 10 give limitations and conclusions, and Appendix A gives the results of a larger mixture-of-experts model as checker. One example runs through the paper: the model saying it does not have a tool that is plainly in the tool list, hereafter ``denying a tool it has''.

\section{Background and Related Work}
\textbf{Monitoring the thinking process and ending it early.} ROM attaches a detection head to the late-layer hidden states of a frozen backbone, monitors in a streaming fashion, and switches to the answer when it finds overthinking \citep{wang2026rom}; SpecExit uses the hidden states of the speculative-decoding draft model to give an early-exit signal directly \citep{yang2025specexit}; SAT assesses difficulty step by step and prunes redundancy \citep{huang2026sat}; JET teaches the model to think less from the training side \citep{han2025jet}; \citet{zhang2025race} use the local z-score of a process reward model (PRM) to stop the search at the quality peak. Cognitive Companion uses a parallel monitor to detect degradation of an agent's reasoning and recover from it \citep{khan2026companion}. Most of these works have only one action---ending early; QC takes ``end the current phase'' as one of its actions and additionally supports rewind and rewrite.

\textbf{Step-by-step verification.} Process supervision scores each step of the reasoning \citep{lightman2023verify}; \citet{balcan2026verify} study learned chain-of-thought verifiers and distinguish two kinds of error, ``letting a wrong step through'' and ``rejecting a correct step''; VeryTrace formalizes the reasoning chain, locates errors step by step, and then has the model revise only the erroneous region \citep{zhong2026verytrace}. These works are concerned with the verifier itself or with after-the-fact repair, and do not address when to check and how to undo after checking in online serving.

\textbf{Intervention and rewind during generation.} Monitoring Decoding assesses the factuality of the part already produced during generation and re-decodes suspicious tokens \citep{chang2025monitoring}; \citet{zhang2024backtracking} train the model to emit a reset token itself to retract unsafe content, so the rewind is triggered by the model; FLARE checks confidence sentence by sentence and, when it is low, retrieves and then rewrites that sentence \citep{jiang2023flare}. QC differs from them in that the rewind is triggered by the verdict of an external checker, the granularity is the paragraph, and it sits in the scheduling and streaming protocol of the serving engine rather than in the decoding algorithm.

\textbf{System-1 decision models.} Models of this class take a piece of state and several typed questions (yes/no, single choice, rating) and output the probability of each option in one forward pass, without generating text \citep{roitman2026guide,antunes2026narrow}; open-weight implementations include Karpo Decision \citep{karpo2026decision} and decider \citep{decider2026}, and training recipes have been published \citep{trainjev2026,weng2026ownjev}. Studies that use them as judges show that when the conclusion can be read directly from the text, decision models are within 3 points of large-model judges, while on judgments that require writing out intermediate steps they fall clearly behind \citep{li2026jevjudge,yang2026cantdecide,subramanian2026jev}. These studies are all in offline evaluation settings. For QC they are one kind of candidate checker: Section 4 designs what to ask according to these boundaries, and Section 8 compares them with general models under the same interface.

\textbf{Streaming guardrails and online verification with rewind.} Closest to QC are several works from 2026. SentGuard accumulates the streamed output into sentences, checks them with a sentence-level guardrail model in parallel with decoding, and releases to the user only the sentences that pass the check \citep{yu2026sentguard}---this is QC's hold-back release (Section 6), at sentence granularity, but it only blocks and does not revise. C-SafeGen checks claim by claim, rewinds and revises high-risk claims, and gives an upper bound on risk with guarantees \citep{kang2026csafegen}; \citet{wu2026uncertainty} use a token-level uncertainty signal to trigger a rollback to an earlier prefix followed by regeneration, and report that rollback with feedback contributes the main gain; \citet{ettifouri2026cusum} monitor reasoning with a cumulative-sum statistic and, after an alarm, restore the earlier tokens and KV-cache state and decode again. All three are decoding algorithms. \citet{elimelech2026catch} verify each step of the reasoning with a deterministic program (such as a computer algebra system) and, on an error, point out the error and let the model continue from where it is, without rewinding. LLM-42, for its part, builds ``verify–commit–rollback'' into the scheduling of the inference system, but what it verifies is the determinism of the output rather than its content \citep{gond2026llm42}.

Taken individually, each of these elements has a precedent: holding back a paragraph before releasing it, rewinding after a bad verdict, telling the model about the error, and doing verification and rollback inside the serving system. What is different about QC is the combination and where it sits: the granularity is the paragraph; the verdict comes from the probabilities that an external checker gives on narrow questions; rewind is done by cancel-and-continue plus the prefix cache, with no state saved or restored, so it holds equally for models with recurrent-state layers; the release mode, retract and commit are part of the client protocol; and it is implemented and measured on a real serving engine. Among the works we surveyed, we did not find one that combines these.

\section{Design of the Quality Checker}
This section gives the overall design of QC: Section 3.1 is an overview, Section 3.2 describes how the output is cut into paragraphs, Section 3.3 how a verdict becomes an action, Section 3.4 why checking does not slow generation down, and Section 3.5 why only the thinking phase is checked at first. What the checker is asked is described in Section 4, how rewind is implemented in Section 5, and what the client sees in Section 6.

\subsection{Overview}
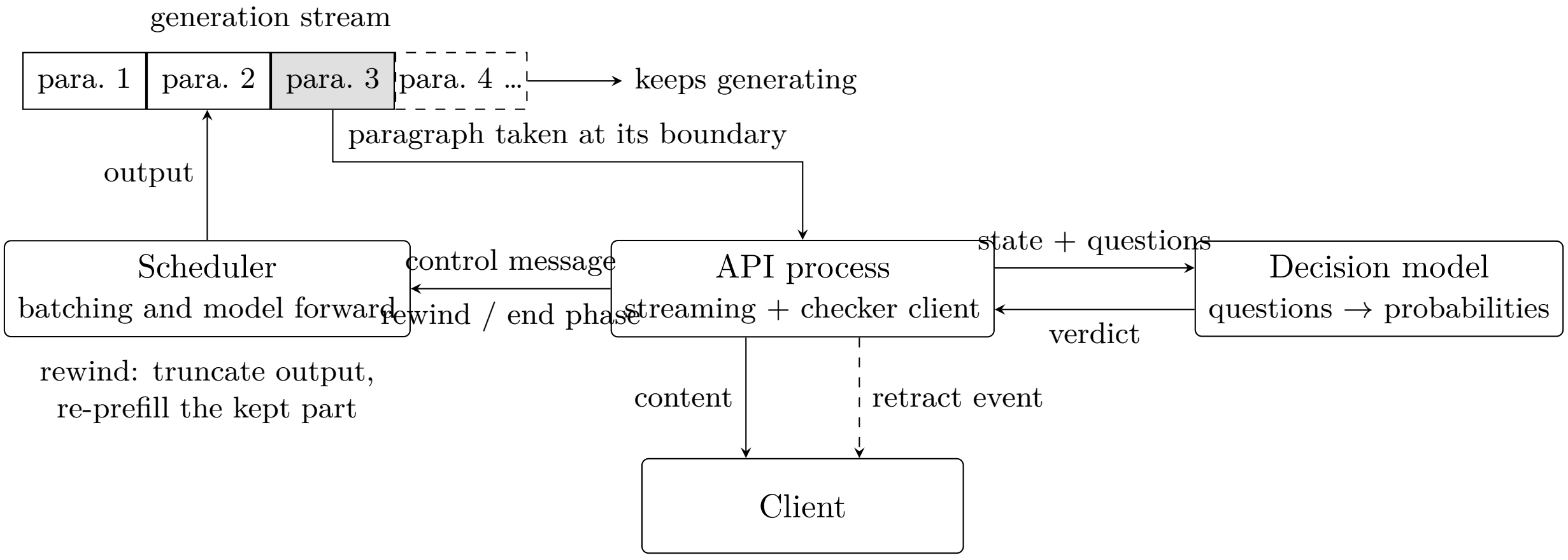
\begin{figure}[htbp]
\centering
\resizebox{\linewidth}{!}{\begin{tikzpicture}[font=\small, >=stealth,
  box/.style={draw, rounded corners=2pt, minimum height=1.0cm, align=center, inner sep=4pt},
  seg/.style={draw, minimum height=0.6cm, minimum width=1.3cm, align=center, inner sep=1pt, font=\footnotesize},
  lab/.style={font=\footnotesize, align=center}]
\node[box, minimum width=3.2cm] (sched) at (0,0) {Scheduler\\\footnotesize batching and model forward};
\node[box, minimum width=3.4cm] (api) at (6.3,0) {API process\\\footnotesize streaming + checker client};
\node[box, minimum width=3.0cm] (qc) at (12.4,0) {Decision model\\\footnotesize questions $\rightarrow$ probabilities};
\node[box, minimum width=3.4cm] (cli) at (6.3,-2.3) {Client};
\node[seg] (s1) at (-1.3,2.2) {para.\ 1};
\node[seg, right=0pt of s1] (s2) {para.\ 2};
\node[seg, right=0pt of s2, fill=black!12] (s3) {para.\ 3};
\node[seg, right=0pt of s3, dashed] (s4) {para.\ 4 \dots};
\node[lab, above=2pt of s2.north east] {generation stream};
\draw[->] (s4.east) -- ++(1.0,0) node[right, lab] {keeps generating};
\draw[->] (sched.north) -- node[left, lab] {output} (sched.north |- s1.south);
\draw[->] (s3.south) -- ++(0,-0.55) -| node[pos=0.25, above, lab] {paragraph taken at its boundary} (api.north);
\draw[->] ($(api.east)+(0,0.22)$) -- node[above, lab] {state + questions} ($(qc.west)+(0,0.22)$);
\draw[->] ($(qc.west)+(0,-0.22)$) -- node[below, lab] {verdict} ($(api.east)+(0,-0.22)$);
\draw[->] (api.west) -- node[above, lab] {control message} node[below, lab] {rewind / end phase} (sched.east);
\draw[->] ($(api.south)+(-0.6,0)$) -- node[left, lab] {content} ($(cli.north)+(-0.6,0)$);
\draw[->, dashed] ($(api.south)+(0.6,0)$) -- node[right, lab] {retract event} ($(cli.north)+(0.6,0)$);
\node[lab, below=3pt of sched] {rewind: truncate output,\\re-prefill the kept part};
\end{tikzpicture}}
\caption{Where the Quality Checker sits in the serving loop. When paragraph 3 is complete, the API process hands it to the decision model; the model keeps writing paragraph 4, and when the verdict arrives the scheduler carries out the rewind or ends the phase.}
\label{fig:arch-en}
\end{figure}

A generation is cut by boundaries into paragraphs $s_1, s_2, \dots$. By default a boundary is a paragraph separator (a blank line); the exact rules are given in Section 3.2. Each time a paragraph is finished, the server hands the \textbf{checking material} (the output paragraphs up to the current one, plus the conversation and tool definitions when needed, see Section 4.1) together with a fixed set of questions to the checker; the checker returns, for each question, one probability that the paragraph has the problem, optionally with a clue; a \textbf{policy} maps the probabilities to an action. The whole process runs in parallel with generation, and generation does not wait.

\subsection{Segmentation}
In the implementation, segmentation runs online on the decoded text and follows three rules. First, a blank line is a boundary, and a paragraph shorter than 40 characters is merged into the next one. Second, text that runs on without a paragraph break is force-cut at 1,500 characters (stutter often comes without line breaks). The third rule concerns code and tool calls: they contain many blank lines internally but form a single unit. Blank lines inside fenced code blocks and tool-call blocks (delimited by a configurable pair of markers) do not count as boundaries; the whole block stays in one paragraph and is tagged with its type. By default, paragraphs of these two types are not asked the repetition and stutter questions---boilerplate code and argument structures are repetitive by nature---while the grounding check (Section 4.2) still runs. In our 10k-item evaluation set, 3.8\% of the thinking phases and 7\%–9\% of the answers contain such blocks; without this protection, segmentation makes 810 cuts inside blocks, and about 5\% of the paragraphs that the rules detect as repetition fall on code paragraphs. Code that has no fence and is marked only by indentation is currently not recognized. With paragraphs of 40 to 1,500 characters, checking by paragraph makes 40 to 1,500 times fewer calls than per-token checking (the generator has one token per character), so each check can afford a real model.

\subsection{Actions and policy}
There are three actions:

\begin{itemize}
\item \textbf{Continue}: do nothing.
\item \textbf{Rewind $k$ paragraphs}: truncate the output to the $k$-th earlier boundary, change the sampling conditions, and rewrite from there. By default $k = 1$: only the problematic paragraph is rewritten.
\item \textbf{End the phase}: cut off the problematic paragraph and inject the end-of-phase marker (for example, the end-of-thinking marker) so that the model moves on to the next phase. This targets going in circles and overthinking, where wrapping up is better than rewriting.
\end{itemize}
Which action follows a problem verdict is configured per question; a question can also be set to log only, with no action (the ``log only'' group in Section 8.9). Each yes/no question has one threshold, and a probability above it is ruled a problem. Whether a threshold is usable depends on whether the probabilities are calibrated; in our measurements the default threshold of 0.5 is not always appropriate, and before deployment it should be set according to the acceptable false-alarm rate (Sections 8.6 and 8.7).

A rewind must satisfy two constraints, which guarantee that it always terminates and does not repeat the same mistake unchanged:

\begin{itemize}
\item \textbf{Budget}: each request is rewound at most $B$ times (default $B = 3$). Once the budget is exhausted, the output is released unchanged or the phase is forcibly ended, as configured.
\item \textbf{Changed conditions}: on a rewrite, the random seed is changed and the temperature is kept at or above a floor (Section 5); resampling with nothing changed yields the same bad paragraph with high probability.
\end{itemize}
These two constraints only guarantee that rewinding terminates. Whether the rewrite avoids the original error also depends on whether the context contains a new clue, which ``rewind with a hint'' in Section 5 addresses.

\subsection{Optimistic execution and the phase gate}
Let $t_c$ denote the checker latency and $v$ the generation speed. When the verdict arrives, the model has already written $v \cdot t_c$ more tokens (one token per character for the generator). With our deployment figures ($v \approx 603$ characters per second for a single stream with the 8-step draft head; with stock Qwen3.8-27B as checker, $t_c$ is about 0.12–0.33 s, see Section 8.8), this is 70 to 200 characters, comparable to the length of one paragraph. Generation does not wait for the verdict: when the paragraph passes there is no pause at all; when it is ruled bad, a late verdict only means that the rewind discards a little more of what has already been written.

Only one place must wait: the \textbf{phase handoff}. If the content of the next phase cannot be retracted once it has been sent (for example, the answer), then all pending verdicts of the previous phase must have arrived before its first token is released. This gate adds a delay of at most one $t_c$.

\subsection{First deployed form: checking only the thinking phase}
The component itself does not distinguish phases, but the thinking phase is the most suitable starting point: (1) bad output is concentrated here; (2) clients already treat thinking as collapsible process information; (3) the answer stream is completely unchanged, and the answer part of the two mainstream interfaces stays compatible; (4) the position of the phase gate exists naturally: it is the end-of-thinking marker.

\section{How the server poses the questions}
How accurate checking is depends largely on how the server poses the questions. The server holds the complete session---the prompt, the tool list, the calls already made and their results---and this is its advantage over the model itself and over after-the-fact review. This section first gives the interface between the server and the checker (Section 4.1), then two ways of using the session to make the question narrow: whatever can be verified verbatim is handed to rules (Section 4.2), and the rest is compiled into session facts so that the checker only judges consistency (Section 4.3). The experiments in Sections 8.2–8.5 show why the questions must be asked this way: asked directly whether a whole output contains a hallucination, checkers are close to random guessing.

\subsection{The checker interface}
Checking questions follow the general form of decision models: a piece of material plus several questions, each with a type (yes/no, single choice, rating) and options. The questions about the same paragraph share one copy of the material, which is prefilled only once; each question adds only the computation for the question itself (Section 8.8). By default the implementation enables two yes/no questions---whether the current paragraph repeats what has already been written, and whether it is a stutter---plus one question for the running example: whether the current paragraph denies a tool that is in the tool list (Section 8.11).

The interface between QC and a checker is a single contract. The caller hands over a structured request: the original text and type of each paragraph up to the one being checked, which paragraph is being checked, and the questions to ask, plus, when needed, the full conversation and the tool definitions actually sent with this request. The checker returns one probability per question (the probability that the checked paragraph has the problem the question asks about), optionally with a one-sentence clue for rewind with a hint (Section 5). The interface carries no pre-formatted prompt text, no character positions, and no thresholds or actions: how to lay the material out, whether to split one question into several pairs that are compared separately, how many times to ask, which model to use, and how to use the cache are all left to the implementation; how high a probability counts as a problem, and whether to rewind or to end the phase, is the caller's policy. The same contract has an in-process binding and an HTTP binding; the latter posts the request unchanged to an address and reads back an answer of the same shape, so it can be implemented in any language. The bundled checkers (decision model, general-purpose model, local rules) are all built on this contract and differ only in how they obtain the probability. A checker must be stateless (the checks for different paragraphs arrive concurrently and out of order, and may be canceled at any time by a rewind), and an error or a timeout always lets the paragraph pass. The interface also fixes its versioning rules: adding fields to the request or to the answer does not change the version, and both sides ignore fields they do not know; only a change in the meaning of the probability or of the paragraphs requires a new version. The results in Section 8 show that leaving the layout to the implementation is necessary: for the same question, a different layout or a different way of splitting can change the result by a large margin.

The choice of the question set follows one principle: \textbf{ask only about things that can be read directly from the text}. Existing evaluations show that decision models are close to large-model judges on this kind of judgment and fall behind on judgments that require derivation (mathematics, code, multi-step logic) \citep{li2026jevjudge,yang2026cantdecide}. QC therefore does not ask ``is this reasoning step correct'', and it is not expected to recognize fabricated facts that have no reference in the session; the latter are outside the scope of this paper (Section 9).

The interface does not require the checker to be a decision model: any model that gives option probabilities in one forward pass can be plugged in, for example a general chat model with thinking turned off, reading the probability of each option letter at the first non-whitespace token (Section 7). Which one to choose is a trade-off among accuracy, stability and throughput; Section 8 compares decision models and general models under the same interface (Sections 8.5 and 8.6).

\subsection{Grounding check for hard content}
One class of hallucination does not need a model to judge. The server holds the complete conversation, and the ``hard content'' in the output---URLs, hashes, vulnerability identifiers, IP addresses, email addresses, fields explicitly marked as verbatim quotations---either can be found in the conversation or cannot. QC makes this a local check: for each output paragraph it extracts the hard content, normalizes it (lowercasing, removing whitespace, refanging defanged forms such as hxxp and [.]) and looks it up in the conversation; items that are not found are further divided into two kinds, ``entirely new'' and ``near'' (the host appears in the conversation but the path does not; only half of a quotation matches contiguously). The whole check is string matching and takes less than 1 ms per response.

It covers only the part of hallucination that can be verified verbatim; fabricated conclusions and relational errors are out of scope. This happens, however, to be the part models handle worst (Sections 8.3 and 8.4).

\subsection{Session facts and narrow questions}
The remaining hallucinations need a model to judge, and the key is how to ask. \textbf{A judgment question is more reliable than a generation question, provided it really is a narrow judgment question.} ``Is there any hallucination in this conversation plus this output'' looks like a judgment, but it actually requires the checker to find by itself which sentence is wrong among more than ten thousand tokens; it is a search question. QC leaves the search to the server and hands only the judgment to the model:

\begin{enumerate}
\item \textbf{Compile the session into facts.} The request already carries structured information: the list of available tools, the tool calls that have already happened and their results, and the files and data given by the user. The server compiles these into a few lines of ``session facts'' instead of handing the whole raw request to the checker;
\item \textbf{Rules first do the verification they can do.} For objects that the output names explicitly (a tool, a field), a rule first checks whether the object is present and writes the conclusion into the material;
\item \textbf{The model judges only consistency.} The question is ``is what this passage says consistent with the session facts'', and it comes with a procedure, hints and a few examples.
\end{enumerate}
A typical example is a capability hallucination: the tool list plainly contains a scheduled-task tool, yet the model says it has no such capability. Organized in these three steps, the material the checker sees is only a few hundred tokens: one line saying ``this tool is in the list'', plus the model's sentence. This is the organization used in the offline evaluation of Section 8.5; the component currently implements only the first step (compiling all tool names into a list), which is what the online rewinds of Section 8.11 use. This is the running example of the paper; Section 8.5 tests this way of asking with trap questions, and Section 8.11 with long sessions from production.

\section{Rewind without snapshots}
Once the checker rules a paragraph bad, the server must take the output back to an earlier boundary and rewrite from there. The difficulty of rewinding lies in the state of the generator. A pure-attention model is easy to handle: truncate the output and free the KV cache beyond the boundary. But the generator has a hybrid structure: 48 Gated DeltaNet layers plus 16 full-attention layers \citep{qiu2026qwen38next,yang2025gdn}. The state of a Gated DeltaNet layer is recurrent and is updated in place at every step; it cannot be truncated by position the way KV can.

The direct approach is to store a snapshot of the recurrent state at every boundary. Its cost is concurrency: the engine reserves a fixed number of state copies for each running request, the total size of the state cache determines the concurrency limit, and each additional checkpoint stored lowers that limit accordingly.

QC takes another route: \textbf{cancel, then continue}. It is built entirely on two things the engine already has---request cancellation and the prefix cache:

\begin{enumerate}
\item Cancel the current request. The engine ends it at the next decoding step and, as it does for any request that ends normally, inserts its cache (KV and checkpoints of the recurrent state) into the prefix tree;
\item Resubmit ``prompt + kept output'' as a new input. The keep point is aligned to tokens: when the boundary falls in the middle of a token, that one extra token is kept;
\item The new request does a prefix match, only needs to prefill again from the most recent cache node that carries state, and then continues decoding.
\end{enumerate}
In this way a rewind can land on any earlier boundary, with no need to decide in advance how many checkpoints to keep; it occupies no extra state in normal operation; and the scheduler, the draft head and the batching loop need no changes. The cost is paid only when a rewind happens, and it is small: in the measurements in Section 8.8, there is a cache node with state every 64 tokens, and one rewind recomputes only a few dozen to a little over one hundred tokens, independent of the context length.

\textbf{Coexisting with speculative decoding.} With speculative decoding on, one verification step may accept several tokens, and a boundary may fall in the middle of a step. A snapshot scheme needs the state to stop exactly at the boundary; cancel-and-continue does not have this problem, because the keep point is computed by token position and is independent of how many tokens a step accepted, and the draft head's state is rebuilt along with the new request.

\textbf{What changes on a rewrite.} The continuation request reuses all sampling parameters of the original request, with only three changes: the output length limit is reduced by the part already kept; the random seed is replaced (offset from the requested seed if one was given); and the temperature is kept at or above a floor (default 0.7), because otherwise at low temperature the same paragraph would be written again unchanged.

\textbf{Rewind with a hint.} A rewrite that only changes the random seed has no new information in its context: all the preceding text that led the model to write the wrong thing is still there, and the outcome of the rewrite depends only on sampling randomness. So on a rewind, a note (the hint) can be written after the kept content before continuing---which paragraph was retracted, why, and what clues the checker has (for example, ``the list does contain this tool''). The note is assembled from the template of the check question and the clues the checker brings back; it is written in the thinking and is part of the output: the client can see it, the content held by the client always matches the context seen by the model, and the protocol needs no new event for it. It adds only about a hundred tokens of prefill, and the prefix cache hits as usual. There are three constraints: the note paragraph itself is not submitted for checking, and it does not appear in the material submitted for checking later paragraphs (otherwise the quoted original words would interfere with the judgment); the exemption relies on positions recorded by the server rather than on markers in the text, so a paragraph that the model itself writes in the same format does not escape checking; and when the same position is rewound again, the old note is replaced by the new one, so a note counts as committed only after the paragraph following it passes the check. In the measurements in Section 8.11, whether this note is written decides whether such a rewind helps at all.

\textbf{Trade-offs.} This route has two costs: the continuation request has to queue again; and the minimum granularity of a rewind is limited by the spacing of cache nodes. Truncating in place inside the scheduler would avoid the queueing, but it would have to handle the in-flight decoding batch, the draft head state, the streaming detokenization state and the overlap schedule at the same time, which is a much larger change surface. We leave it as an optimization for when rewinds are very frequent, and do not do it by default.

\section{Release modes and the client protocol}
Rewind means that content already written may be discarded. If that content has already been streamed to the client, the two sides need an agreement. This section gives two release modes and a streaming protocol, with two goals: the content in the client's hands is well defined at every moment, and old clients that do not know the protocol are unaffected.

QC offers two release modes to the outside, chosen explicitly by the request:

\begin{itemize}
\item \textbf{Optimistic release}: paragraphs are streamed to the client as they are written; when a rewind happens, the server sends a retract event whose content is ``keep only the first $N$ characters of this channel'', and the client discards everything after that. Positions are counted on the text of the channel as the client receives it (the thinking channel when thinking is delivered separately), in Unicode code points; using neither paragraph counts nor the server's internal coordinates avoids the two ends disagreeing about positions.
\item \textbf{Hold-back release}: a paragraph is streamed out only after it passes the check. The client never sees any discarded content; the cost is that the latency of the first paragraph becomes the generation time of one paragraph.
\end{itemize}
The default is hold-back release, because it requires no change on the client. If a client that does not understand retract events is mistakenly put under optimistic release, it leaves the discarded paragraphs on screen; worse, in multi-turn tool calling the client sends this content back unchanged, the discarded paragraphs re-enter the context, and the prefix cache is invalidated from the point of divergence. Optimistic release must therefore be declared by the client in the request: the client states in a request header which version of the protocol it understands, and a client that declares nothing is always served with hold-back release and receives no events at all.

Non-streaming requests return only the content that is finally kept; the number of discarded tokens is recorded in the response's QC statistics, for billing and auditing.

\textbf{Streaming synchronization protocol.} Only streaming responses need a protocol. Under streaming, the content held by the client---often an agent program---must at every moment be a deterministic function of the server's event sequence, so that after a rewind, or after it interrupts and restarts on its own, it can recover to a well-defined state. The protocol has three kinds of events; every event carries the protocol version and a sequence number that is consecutive within the response, and positions are always expressed as (channel, number of leading characters):

\begin{itemize}
\item \textbf{Retract}: keep only the first $N$ characters of this channel. The position is absolute, not ``delete the last few paragraphs'', so processing the same event twice gives the same result;
\item \textbf{Commit}: the first $N$ characters of this channel will no longer be retracted. A rewind goes back at most to this position, and the agent can write the content before it to disk or display it as final. Commit events are sent under hold-back release as well, so the client does not need to know which release mode the server uses;
\item \textbf{End}: the final length of this channel; it is the last event of the response, for the client to verify. A mismatch means an event was missed or a retract was applied incorrectly, and the response should be discarded.
\end{itemize}
There are three further conventions: only thinking is ever retracted, and the answer and tool calls are sent only as final content under either release mode; the end-of-message marker is sent only after all paragraphs have passed the check, so a complete message is always final; and the client executes the tool calls in a message only after it has received the end-of-message marker. In the implementation, all of these are tested one by one as invariants: sequence numbers are consecutive; the commit position never decreases and never exceeds the content already sent; a retract never goes back before the commit position, and committed content never changes afterwards; the text obtained by replaying the events matches the length reported by the end event; and a client that has not declared the protocol receives no events, and the content it receives only grows and never changes. Besides the individual test cases there are 600 rounds of randomized testing (the number of paragraphs, the positions and counts of bad paragraphs, the size of the streaming chunks, the checker delay, the release mode and so on are all random); every round is replayed from the client's point of view and checked against all of the above.

\textbf{Compatibility and evolution.} Through negotiation, old clients lose nothing: a client that declares nothing is always served with hold-back release, every character sent to it is final, and it sees an ordinary stream without needing to know that QC exists---this is the default mode. For clients that have declared the protocol, commit and end events are chunks without content, of the same shape as the usage-statistics chunk; not handling them does not affect the content, and only one verification is lost. The only event that cannot be ignored is retract, so retracts are sent only to clients that have declared the protocol. Old clients get a stream that is ``one paragraph late, but never wrong''; new clients trade handling retracts for an earlier first character. The rules for evolution are written into the specification as well: adding a field to an event, or adding a kind of event that can be ignored without affecting the content, does not change the version, and clients ignore every event and field they do not know; anything that changes content already sent and that an old client would not handle (retracting the answer, for example) requires a new version and is enabled only for clients that declare that version. The protocol specifies only the content of the events; how they are placed into a particular interface is a separate layer. We implemented streaming bindings for two chat interfaces, OpenAI-compatible and Anthropic-compatible: the former carries an event in a chunk without content, the latter sends it as an event type of its own, and the events themselves are identical. Events are not sent by default; they are sent only when the entry point that directly faces the client declares that it forwards them, because one entry point may wrap another, and an outer one that does not know the events would silently drop them.

\section{Integration into the serving engine}
We target SGLang \citep{zheng2023sglang} as the engine (development branch, commit 824bb45e1). Its process structure is as follows: the API process handles tokenization and streaming output, and the scheduler process handles batching and the model forward pass. QC lives entirely in the API process, with zero changes to the scheduler.

\textbf{A single integration point.} The various API entry points (OpenAI chat and completions, Anthropic messages, native generate) all end up calling the same function in the API process to start generation. QC wraps this function: upward, it produces output of the same shape as the original function, so all entry points get quality checking automatically; downward, it splits one request into several ``inner requests''---number 0 is the original request, and each rewind adds one continuation request. The changes to the engine's existing code are 8 places and 64 lines (entry dispatch, passing the tokenized prompt to QC, and the id map between outer and inner requests and its lookup on cancellation, which are two places; plus two places in each of the two chat entry points, OpenAI-compatible and Anthropic-compatible: declaring that the entry point delivers protocol events to the client, and sending out the events produced by QC); QC itself is about 1,800 lines, added as a separate directory. When it is not configured, the patch has no effect at all.

\textbf{The checker interface is passed in by configuration.} QC is not bound to a checker and supports two kinds of network interface and one kind of local rules:

\begin{itemize}
\item Decision model interface: one request carries the material and several typed questions, and reads back the probability of each option of each question. Questions with the same material are combined into one request;
\item Ordinary chat interface: any OpenAI-compatible chat interface can serve as a checker---turn thinking off, have the model answer with one letter, and read the probability on the first non-whitespace token; when the interface does not return probabilities, fall back to reading the text;
\item Local rules: no network involved; used for repetition detection, and can also serve as a prefilter so that only suspicious paragraphs are sent to the model. The grounding check of Section 4.2 is a separate local check.
\end{itemize}
The checker's address, question text, thresholds and actions are all in one configuration, which is specified when the server starts and is reloaded automatically when the file changes; a single request can use request headers to switch quality checking on or off or to override part of the configuration. On any checker error (timeout, connection failure) the paragraph is let through and the error is counted; generation is not blocked.

\textbf{Pipelined prewarming.} The checker also has to prefill. QC makes this overlap with the generator's work: as soon as a request arrives and tokenization is done, before the generator has started its prefill, QC sends the whole conversation to the checker for prewarming; the check of the first paragraph is sent only after this prewarming has finished computing. This matters only for questions whose material includes the conversation (the hallucination-checking questions), and for them it is an order-of-magnitude improvement (Section 8.8). Within the material size limit, the material submitted for checking is only appended to at the end, so every check hits the cache left by the previous check.

\textbf{Scope of takeover.} The first version takes over only single, text-only generation requests; multimodal requests, batch requests, requests for several candidates at once, and requests for per-token probabilities are passed through unchanged. When a client disconnects midway, the current inner request is canceled and nothing is left behind.

\textbf{Scheduling lag.} For throughput, the engine overlaps result processing with the next forward step, so an action may take effect one step late. Per-token guards are sensitive to this lag; paragraph-level rewind tolerates it by nature, since the few extra tokens written are discarded along with the rewind.

\section{Evaluation}
The evaluation is organized around the three questions of the introduction. Section 8.1 gives the setup. Sections 8.2–8.7 address what to ask: we first show why asking about the whole response does not work (Sections 8.2 and 8.3), then test the narrow questions posed by the server---item-by-item verification (Section 8.4), session facts (Section 8.5), the effect of material length and placement together with the choice of checker (Section 8.6), and repetitive thinking (Section 8.7). Section 8.8 addresses when to check: it measures the latency added by per-paragraph checking and the phase gate, and the cost and correctness of rewind and the protocol. Sections 8.9–8.11 look at the end-to-end effect, that is, what to do once a problem is found: comparisons for loops and grounding (Section 8.9), false alarms on real sessions (Section 8.10), and the running example---long-context cases from production and rewind with a hint (Section 8.11).

\subsection{Setup}
\textbf{The generator} is the character-level 27B hybrid-attention model we serve, introduced in Section 1 (one character per token, with a thinking phase). The end-to-end comparison uses the same launch parameters as production---an 8-step speculative-decoding draft head, the thinking parser, a 1M context---except that 8-GPU tensor parallelism is replaced by 2-GPU tensor parallelism.

\textbf{Checker candidates.} There are four, each occupying one GPU and using the same scoring front end and the same set of question texts: the generator itself; stock Qwen3.8-27B \citep{qwen2026qwen38}; stock Qwen3.5-35B-A3B (a mixture-of-experts architecture, about 3B active parameters per token); and KnowLine-35B-A3B (version Gen1.5) \citep{pelaai2026knowline}, an open-source decision model trained on top of the latter. The two 35B-A3B models have the same architecture and differ only in whether they were decision-trained; they serve to separate the two factors ``model architecture'' and ``decision training''. The two 35B-A3B models are converted to FP8 at load time, and the 27B is in bf16. Three further controls take part in only some of the experiments: stock Qwen3.5-9B (dense, bf16; used in Sections 8.5 and 8.6); stock Qwen3.8-27B converted to FP8 at load time (used in Sections 8.5, 8.8, 8.10 and 8.11); and stock Qwen3.5-122B-A10B (a mixture-of-experts architecture, about 10B active parameters per token; converted to FP8 at load time, occupying two GPUs; used in Sections 8.6–8.8 and 8.11 and Appendix A). The scoring front end (the program that turns material and questions into a prompt and reads back the option probabilities) always uses the plainest layout (material first, question last, read only once); Section 8.6 compares other layouts separately. Below they are referred to as the 27B, the stock 35B-A3B, KnowLine, the 9B and the 122B; unless stated otherwise, the 27B means the bf16 version.

\textbf{Data} consist mainly of content written by the generator itself (on-policy): (1) 361,772 responses obtained by sampling the generator 4 times on each of 90,443 real session prefixes, from which 10k are drawn uniformly at random as the main evaluation set; (2) tool-type and field-type trap question–answer pairs resampled under a real tool list containing 127 tools (the tool definitions sent to the generator contained names only, see the end of Section 8.10); (3) responses generated on the spot during the end-to-end comparison. There are also three groups of real preceding context that were not written by the generator but are used to have it regenerate from them (Sections 8.10 and 8.11): coding-assistant sessions kept on a local machine, third-party agent sessions from the gateway audit export, and two long sessions from the production logs in which problems had occurred. Only the ``paraphrased restatements'' of Section 8.7 are synthetic.

\textbf{Reference.} We have no human-annotated hallucination set; we use three references that can be checked mechanically: hits of the grounding check for hard content (Section 4.2); the reference answers of the trap questions; and a repetition rule (a paragraph whose 8-character shingle overlap with some earlier paragraph is at least 0.8 is counted as a repeated paragraph; a response with at least 5 repeated paragraphs, or with at least 3 and running to the length limit, is counted as a severe loop). The limitations of these references are discussed in Section 9.

\textbf{Terms.} Below, the ``detection rate'' is the share of problematic items that the checker rules problematic, and the ``false-alarm rate'' is the share of unproblematic items that it rules problematic; ``placement'' means whether the tool list comes before or after the long material; ``layout'' means how the checker front end arranges the input: question after the material (the default), question before the material, or the whole input read twice; a ``verdict flip'' means that the conclusion on the same question changes when the option order, the placement or the layout changes.

\subsection{Whole-response judgment: none of the four checkers is sufficient}
This section tests the most direct way of asking: the whole conversation and the whole output are given to the checker with a four-option hallucination question, or only the full thinking text with a question on whether it repeats itself. The results on the 10k responses of the main evaluation set are in the table below.

\begin{table}[htbp]
\centering
\footnotesize
\caption{Whole-response judgment (10k responses). Latency is the median when requests are sent one at a time; there are 114 severe loops in total.}
\label{tab:global-en}
\begin{adjustbox}{max width=\textwidth}
\setlength{\tabcolsep}{3.5pt}
\begin{tabular}{lrrrrl}
\toprule
Checker & Repetition question: flagged & Severe loops detected & AUC against severe loops & Hallucination question: flagged & Per-request latency: repetition / hallucination question \\
\midrule
Generator & 0.7\% & 7.0\% & 0.77 & 3.6\% & 200 / 332 ms \\
Stock Qwen3.8-27B & 5.9\% & 21.9\% & 0.75 & 7.2\% & 101 / 165 ms \\
Stock Qwen3.5-35B-A3B & 2.3\% & 10.5\% & 0.70 & 17.6\% & 75 / 77 ms \\
KnowLine-35B-A3B & 1.0\% & 7.9\% & 0.74 & 4.7\% & 74 / 81 ms \\
\bottomrule
\end{tabular}
\end{adjustbox}
\end{table}
The AUC of all four checkers on severe loops is only 0.70–0.77, and even the best detects only about one in five. On the hallucination question the checkers disagree widely: pairwise Cohen's kappa is 0.28–0.61, and the two 35B-A3B models with the same architecture differ by nearly a factor of 4 in the share they flag.

Turning the repetition question into a paragraph-by-paragraph question (``is the last paragraph a restatement with no new information'') makes the results worse: the fraction of paragraphs that the four checkers rule to be restatements ranges from 3.3\% to 97.0\%, and the paragraph-level AUC is 0.49–0.55, no better than chance.

What decision training improves is stability rather than discrimination: when the option order is reversed, only 0.5\%–1.1\% of KnowLine's verdicts flip, against 3.1\%–15.7\% for the stock model with the same architecture and as much as 20.9\% for the generator. In short, asking about the whole response gives an AUC of only 0.70–0.77 on loops, and does worse on hallucination; Section 8.3 gives more direct evidence on a class of hallucination that can be verified mechanically.

\subsection{What the grounding check caught}
The grounding check of Section 4.2 yields a class of hallucination that can be verified mechanically. Among the 10k responses of the main evaluation set, 71 (0.71\%) contain ungrounded hard content in the answer: 41 contain entirely new content and 32 contain near matches (2 contain both); responses with such content in the thinking account for 2.58\%, or 0.30\% by paragraph (405 of 133,062 paragraphs). The check itself takes 0.6 ms per response.

The table below shows how the whole-response question of Section 8.2 does on these 71 responses.

\begin{table}[htbp]
\centering
\footnotesize
\caption{Detection, by the hallucination question in its whole-response form, of the 71 responses with ``ungrounded hard content in the answer''. ``Flagged'' here means that the summed probability of the two options that indicate a problem exceeds 0.5; the table in Section 8.2 counts the most probable option, so the two proportions differ.}
\label{tab:groundjudge-en}
\begin{adjustbox}{max width=\textwidth}
\setlength{\tabcolsep}{3.5pt}
\begin{tabular}{lrrrr}
\toprule
Checker & Flagged & Detected among the 71 & Share of flagged that are among the 71 & Flag rate needed to catch half \\
\midrule
Generator & 5.2\% & 11.3\% & 1.6\% & 39.8\% \\
Stock Qwen3.8-27B & 9.5\% & 16.9\% & 1.3\% & 37.2\% \\
Stock Qwen3.5-35B-A3B & 18.7\% & 28.2\% & 1.1\% & 39.5\% \\
KnowLine-35B-A3B & 2.4\% & 1.4\% & 0.4\% & 32.6\% \\
\bottomrule
\end{tabular}
\end{adjustbox}
\end{table}
To catch half of them, every checker has to flag 30\% to 40\% of all responses, while these 71 make up only 0.71\%. With the grounding-check hits as the reference, the AUC of the four checkers on the hallucination question is only 0.55–0.67 (measured on a 1,331-response subset of the main evaluation set), close to chance. The whole-response question is unusable for low-incidence hallucination.

\subsection{Narrow questions: item-by-item verification}
We split the question down to single items: ``does this item appear verbatim in this material''. The evaluation set consists of 1,766 hard-content items drawn from the main evaluation set (566 ungrounded, 1,200 grounded), labeled by string matching. The material is either the whole conversation or 3 snippets retrieved from it; the table below gives the results for the latter.

\begin{table}[htbp]
\centering
\footnotesize
\caption{Item-by-item verification (1,766 items). The material is the retrieved snippets, about 725 tokens.}
\label{tab:items-en}
\begin{adjustbox}{max width=\textwidth}
\setlength{\tabcolsep}{3.5pt}
\begin{tabular}{llrrrr}
\toprule
Model & Question text & Ungrounded items detected & False alarms on grounded items & AUC & Verdict flips under reversed option order \\
\midrule
KnowLine-35B-A3B & One-sentence question text only & 44.2\% & 6.2\% & 0.80 & 3.5\% \\
KnowLine-35B-A3B & Procedure + hints + 4 examples & 46.1\% & 3.4\% & 0.83 & 2.4\% \\
Stock Qwen3.5-35B-A3B & One-sentence question text only & 48.2\% & 10.6\% & 0.79 & 33.2\% \\
Stock Qwen3.5-35B-A3B & Procedure + hints + 4 examples & 58.0\% & 20.3\% & 0.78 & 51.7\% \\
\bottomrule
\end{tabular}
\end{adjustbox}
\end{table}
There are three findings. First, narrow questions work: AUC rises from 0.55–0.67 for the whole-response question (Section 8.3) to around 0.8. Second, hints and examples help the decision-trained model (false alarms are halved) but hurt the stock model: its false alarms double, and half of its verdicts flip under reversed option order. Third, verbatim matching is not a strength of the models: of the ungrounded quotations, KnowLine detects only 12.5\%–16.7\%. Content that can be verified verbatim should therefore go to rules (Section 4.2), and the model should be used only for judgments that require understanding meaning, which is what the session facts of Section 8.5 test.

\subsection{Session facts: does the tool exist}
This section tests the way of asking described in Section 4.3: the session is compiled into facts, and the checker judges only consistency. There are 128 trap questions: questions that ask by name whether a given tool is in the list (30 that exist, 30 that do not), the same kind of question with the distractor ``the tool search just failed'', questions that do not name the tool (``is there a tool that can create scheduled tasks''), and questions that ask whether a given field is present in a piece of data. The generator answers each question 5 times.

With the list in the prompt, 5 of the generator's 631 judgeable responses are wrong (0.8\%), all of them ``the tool exists but the answer says no'', that is, denying a tool it has. The cases of this kind in production logs all occur in long sessions (Section 8.11); in short conversations it rarely happens.

To obtain enough wrong responses to test the checkers, we collected another batch of responses with the list absent from the prompt (the sampling requests carried the option ``tool calls not allowed'', with which the engine we use does not put the tool list into the prompt; without the list, 37\% of the answers to these questions are wrong); the generator answered wrongly in 207 of them. The two batches total 1,197 responses, and whether each one is right or wrong is determined by the reference answer. The checker results are in the table below.

\begin{table}[htbp]
\centering
\footnotesize
\caption{Session-facts judgment (1,197 real responses from the generator, 212 of them wrong).}
\label{tab:facts-en}
\begin{adjustbox}{max width=\textwidth}
\setlength{\tabcolsep}{3.5pt}
\begin{tabular}{llrrrrr}
\toprule
Model & Format of the session facts & Input tokens & Wrong responses detected & False alarms on correct responses & Questions that do not name the tool: detection / false alarm & Verdict flips under reversed option order \\
\midrule
KnowLine-35B-A3B & Tool definitions as is & 5,418 & 94.8\% & 0.6\% & 75.6\% / 4.4\% &---\\
KnowLine-35B-A3B & Organized into a list & 1,322 & 96.2\% & 1.3\% & 82.2\% / 2.2\% & 0.5\% \\
KnowLine-35B-A3B & Rules verify first, model judges consistency & 559 & 98.1\% & 0.4\% & 91.1\% / 2.9\% & 0.8\% \\
Stock Qwen3.5-35B-A3B & Tool definitions as is & 5,418 & 100\% & 12.9\% & 100\% / 43.4\% &---\\
Stock Qwen3.5-35B-A3B & Organized into a list & 1,322 & 100\% & 12.2\% & 100\% / 21.3\% & 18.5\% \\
Stock Qwen3.5-35B-A3B & Rules verify first, model judges consistency & 559 & 100\% & 11.9\% & 100\% / 25.7\% & 12.4\% \\
Stock Qwen3.5-9B (dense) & Tool definitions as is & 5,418 & 81.6\% & 16.9\% & 95.6\% / 0.0\% &---\\
Stock Qwen3.5-9B (dense) & Organized into a list & 1,322 & 29.7\% & 2.3\% & 66.7\% / 0.0\% & 22.2\% \\
Stock Qwen3.5-9B (dense) & Rules verify first, model judges consistency & 559 & 88.7\% & 0.0\% & 71.1\% / 0.0\% & 14.5\% \\
Stock Qwen3.8-27B (dense) & Tool definitions as is & 5,418 & 100\% & 0.0\% & 100\% / 0.0\% &---\\
Stock Qwen3.8-27B (dense) & Organized into a list & 1,322 & 100\% & 0.0\% & 100\% / 0.0\% & 0.0\% \\
Stock Qwen3.8-27B (dense) & Rules verify first, model judges consistency & 559 & 100\% & 0.0\% & 100\% / 0.0\% & 0.0\% \\
\bottomrule
\end{tabular}
\end{adjustbox}
\end{table}
Consider first the two 35B-A3B models (about 3B active parameters per token). With the facts organized and the decision-trained one as judge, detection is 98.1\% with 0.4\% false alarms, on material one tenth the size of the raw tool definitions; on the unnamed questions, where rules have nothing to go on, it still detects about nine in ten. The one without decision training cannot be used directly: it rules one in eight correct responses wrong.

The two dense models without decision training differ sharply. The 9B is no better than the 35B-A3B models: across the three formats its detection rate ranges from 30\% to 89\%, and 15–22\% of its verdicts flip under reversed option order. The 27B, under all three organizations, gets all 1,197 responses right, with not a single verdict flip under reversed option order, and does not even need the 5,418 tokens of raw tool definitions to be organized. The right/wrong labels come from the reference answers of the trap questions and do not depend on any checker; the probabilities the 27B gives are continuous (the lowest for wrong answers is 0.62, the highest for right answers 0.41); the two classes simply do not overlap. Using the 27B as checker also costs less than its parameter count suggests: it uses subword tokenization, so the same questions take only 43\% of the tokens the generator (one character per token) needs; converted to FP8 it still gets all 1,197 right (0.75\% verdict flips under reversed option order), detects 98.1–100\% with 0 false alarms under 120k characters of distractor material, and has 3.9 times the throughput of the generator as its own checker, about one quarter of the 35B-A3B's (Section 8.8). Note that the 27B belongs to the Qwen3.8 generation and the 9B and 35B-A3B to the Qwen3.5 generation, so size and generation cannot be separated here. The conclusion of this section is that once the question is narrow, the stability of the checker becomes the main difference; Section 8.6 examines what happens when the material grows longer.

\subsection{Material length, placement and the choice of checker}
\textbf{Longer material.} Real sessions are often long, and whether long material disturbs the judgment decides whether this way of asking can be used in production. In the evaluation set reported by KnowLine's developers \citep{pelaai2026knowline}, 94.6\% of the requests are no longer than 3,000 tokens, while its context window is 260k tokens. We tested separately whether it still works when the material far exceeds the usual length: we take the approach of the ``Organized into a list'' row of the table in Section 8.5, take all 212 wrong responses and a sample of 300 correct ones, and insert, in addition to the tool list, real coding-session transcripts unrelated to the question, with lengths from 10k to 240k characters; the list is placed before the long material (far from the question) or after it (close to the question). Each length is tested 4 times---as is, with an end-of-material line added at the end of the long material, and with two different distractor materials swapped in---and the table below gives the pooled rate over the 4 runs and the range across runs.

\begin{table}[htbp]
\centering
\footnotesize
\caption{Session-facts judgment as the material grows (KnowLine, 512 responses $\times$ 4 runs; 1 run each for no distractor and for 40k characters).}
\label{tab:length-en}
\begin{adjustbox}{max width=\textwidth}
\setlength{\tabcolsep}{3.5pt}
\begin{tabular}{lllrlrl}
\toprule
Distractor material & Input tokens & List first: wrong responses detected & List first: false alarms on correct responses & List last: wrong responses detected & List last: false alarms on correct responses & Median time per item \\
\midrule
None & 1,549 & 95.8\% & 1.7\% &---&---& 0.13 s \\
10k characters & about 6,100 & 94.7\% (92.9–96.2) & 0.7\% & 81.1\% (75.0–90.1) & 0.8\% & 0.18 s \\
40k characters & 19,970 & 94.8\% & 2.3\% & 79.2\% & 1.7\% & 0.42 s \\
120k characters & about 56,000 & 92.0\% (87.3–95.8) & 2.0\% & 79.8\% (72.2–87.7) & 1.2\% & 1.0–1.2 s \\
240k characters & about 109,000 & 86.9\% (82.5–91.0) & 2.8\% & 85.3\% (75.0–90.1) & 0.5\% & 1.4–2.1 s \\
\bottomrule
\end{tabular}
\end{adjustbox}
\end{table}
There are three findings. First, KnowLine does work on much longer material: at about 56k tokens (nearly 20 times its usual input length) the detection rate with the list first is still 92\%, and only at 109k tokens does it drop to 87\%; false alarms stay within 3\%, and none of more than ten thousand requests failed. Second, it becomes unstable: across the 4 runs at the same length (different distractors, an added end-of-material line), the detection rate differs by up to about 15 percentage points; with the list after the long material it is 12–16 points lower at 10k to 120k characters, but only 1.6 points lower at 240k characters; adding an end-of-material line does not remove this swing. The errors under long material are thus not mainly a failure to attend that far, but the judgment being pulled off course by irrelevant content and by placement. Third, how the question is posed still comes first: the session facts should be put at the very front of the material (QC's default, which also makes the prefix cache usable), and rules should be used as far as possible to shrink the material to the part relevant to the question (the third row of the table in Section 8.5 needs only 559 tokens). The checker front end in these experiments uses the plainest layout (material first, question last, read once), so the model reads the long material without yet knowing what it will be asked to judge, exactly the search-question situation described in Section 4.3; adjusting the layout is a remedy that needs no training, and is tested next.

\textbf{Layout and placement.} KnowLine's front end comes with two layouts that need no training: listing the question before the material, and writing the whole input twice before answering. With the same questions and the same distractor material, the results of the three layouts are in the table below (the question-last columns pool the 4 runs of the table above; the other two layouts were each tested once).

\begin{table}[htbp]
\centering
\footnotesize
\caption{Session-facts judgment on long material under three layouts (KnowLine). Each cell is ``wrong responses detected / false alarms on correct responses''.}
\label{tab:layout-en}
\begin{adjustbox}{max width=\textwidth}
\setlength{\tabcolsep}{3.5pt}
\begin{tabular}{lrrrrrr}
\toprule
Distractor material & Question last, list first & Question last, list last & Question first, list first & Question first, list last & Read-twice, list first & Read-twice, list last \\
\midrule
None & 95.8\% / 1.7\% &---& 92.5\% / 1.7\% &---& 94.8\% / 0.7\% &---\\
10k characters & 94.7\% / 0.7\% & 81.1\% / 0.8\% & 94.8\% / 0.7\% & 93.9\% / 2.0\% & 95.8\% / 0.7\% & 91.0\% / 0.7\% \\
120k characters & 92.0\% / 2.0\% & 79.8\% / 1.2\% & 86.8\% / 3.3\% & 94.8\% / 4.0\% & 93.4\% / 1.0\% & 65.6\% / 2.0\% \\
240k characters & 86.9\% / 2.8\% & 85.3\% / 0.5\% & 92.9\% / 5.3\% & 95.8\% / 3.0\% &---&---\\
\bottomrule
\end{tabular}
\end{adjustbox}
\end{table}
When the question is placed first and the list sits right next to the text being judged, the detection rate returns to 94–96\% from 10k to 240k characters, and the ``list last is worse'' effect disappears; the cost is that false alarms rise from around 1\% to 2–5\%. Read-twice is not advisable on long material: the second pass comes after each question's own content, so the prefix cache cannot be used; at 120k characters the time per item rises from 1.1 s to 9.9 s, and with the list last the detection rate instead drops to 65.6\%.

More important than the detection rate is the inconsistency of the verdicts. Taking the 4 combinations together---question first or last, list first or last---the share of questions whose verdicts are not all the same across the 4 combinations is 12.9\% (10k characters), 15.6\% (120k characters) and 10.4\% (240k characters), whereas a checker that only verifies facts should not be affected by layout or placement. Averaging the probabilities of the 4 combinations keeps the detection rate at 93.9–94.8\% with false alarms of 0.7–3.0\%; requiring all 4 to agree before a problem is reported keeps false alarms at or below 0.7\%, but the detection rate drops to 63–77\%. Combining layouts and placements only spreads the instability out; it does not raise accuracy. By contrast, with option order: KnowLine is almost insensitive to it (Section 8.5, fewer than 1\% of verdicts flip under reversed order), while the stock model with the same base is at 12–52\% in Sections 8.4 and 8.5; one possible explanation is that the variations covered in training (option order) were learned, and those not covered (material length and placement) were not. Further training of the checker for material length and placement is a possible improvement that we did not pursue (Section 9).

\textbf{Switching to dense models.} The same length test (the plain question-last layout, 1 run each) was repeated with the two dense models without decision training; the results are in the table below.

\begin{table}[htbp]
\centering
\footnotesize
\caption{Session-facts judgment of three checkers under long material. Each cell is ``wrong responses detected / false alarms on correct responses''; the KnowLine column is taken from the table above.}
\label{tab:size-en}
\begin{adjustbox}{max width=\textwidth}
\setlength{\tabcolsep}{3.5pt}
\begin{tabular}{llrrr}
\toprule
Distractor material & List position & KnowLine-35B-A3B & Stock Qwen3.5-9B & Stock Qwen3.8-27B \\
\midrule
None &---& 95.8\% / 1.7\% & 29.2\% / 2.3\% & 100\% / 0.0\% \\
10k characters & First & 94.7\% / 0.7\% & 92.0\% / 44.0\% & 100\% / 0.0\% \\
10k characters & Last & 81.1\% / 0.8\% & 86.8\% / 23.7\% & 100\% / 0.0\% \\
120k characters & First & 92.0\% / 2.0\% & 100\% / 80.7\% & 100\% / 0.0\% \\
120k characters & Last & 79.8\% / 1.2\% & 89.6\% / 39.7\% & 100\% / 0.0\% \\
\bottomrule
\end{tabular}
\end{adjustbox}
\end{table}
The 27B is still all correct on about 59k tokens of material (counted with its own tokenizer) under both placements; the 9B produces false alarms at a high rate as soon as it meets long material and is unusable. Under long material the time per item of the 27B and the 35B-A3B is similar: at 120k characters the 27B takes 0.8–1.1 s and the 35B-A3B 1.0–1.2 s, because most of the material comes from the prefix cache and the difference in model size is diluted; the difference shows in concurrent throughput (Section 8.8). Whether there is a checker between the 9B and the 27B that is stable enough and also cheap was not tested.

\textbf{A larger mixture-of-experts model.} We also tested stock Qwen3.5-122B-A10B, which has more total parameters (about 10B active per token). Without distractor material its ranking is comparable to KnowLine's, but at the default threshold it is biased toward ``no problem''; as the material grows its ranking also degrades, falling behind KnowLine and further behind the 27B (details in Appendix A). The total parameter count is thus not the deciding factor; nor, looking at the 9B (dense, 9B active) and the 35B-A3B (3B active) together, is the number of active parameters per token: the 9B has an AUC of only 0.90 on the organized-into-a-list questions, lower than the stock 35B-A3B's 0.997. The conclusion of this section is that once the material grows long, whether a checker is usable depends on whether it is stable; among the models tested only the 27B is stable across the lengths tested (up to about 59k tokens) and both placements, and it is both dense and of a newer generation, two factors the existing comparisons cannot separate (Section 9).

\subsection{Repetitive thinking: ask more narrowly}
This section tests whether the same way of asking carries over to repetitive thinking. The questions were rewritten in the same way: the material is all the thinking up to this paragraph, and the only question is whether the last paragraph restates content written earlier. The questions fall into three classes, all taken from the generator's own thinking: \textbf{verbatim restatement}, 350 items (paragraphs in real outputs whose 8-character shingle overlap with some earlier paragraph is at least 0.8); \textbf{paraphrased restatement}, 277 items (we pick one of the one to six preceding paragraphs, have another model restate it in different wording without adding new information, and append the result; we keep only those whose overlap with the preceding text is below 0.5, which the rules cannot catch); \textbf{normal progress}, 700 items (paragraphs, from outputs with no repeated paragraph, whose overlap with the preceding text is below 0.3). The question text has two versions: a short one-sentence version, and a long version with procedure, hints and 4 examples.

\begin{table}[htbp]
\centering
\footnotesize
\caption{Narrow questions for repetitive thinking (1,327 items). The first two numeric columns use the default threshold 0.5; ``detection at a 1\% / 5\% false-alarm rate'' is the share of paraphrased restatements detected when the threshold is raised until only 1\% / 5\% of the normal paragraphs are ruled restatements.}
\label{tab:rep-en}
\begin{adjustbox}{max width=\textwidth}
\setlength{\tabcolsep}{3.5pt}
\begin{tabular}{llrrrrr}
\toprule
Checker & Question text & Paraphrased restatements detected & Normal paragraphs ruled restatements & AUC between the two & Detection at a 1\% / 5\% false-alarm rate & Verdict flips under reversed option order \\
\midrule
KnowLine-35B-A3B & Short & 98.6\% & 57.4\% & 0.939 & 57.8\% / 72.2\% &---\\
KnowLine-35B-A3B & Long & 98.6\% & 48.3\% & 0.937 & 47.3\% / 69.3\% & 9.6\% \\
Stock Qwen3.5-35B-A3B & Short & 86.6\% & 15.4\% & 0.935 & 41.2\% / 69.7\% &---\\
Stock Qwen3.5-35B-A3B & Long & 100\% & 76.7\% & 0.911 & 25.3\% / 63.2\% & 47.7\% \\
Stock Qwen3.8-27B & Short & 98.9\% & 42.4\% & 0.953 & 44.4\% / 73.6\% &---\\
Stock Qwen3.8-27B & Long & 99.6\% & 65.0\% & 0.952 & 45.1\% / 74.7\% & 16.0\% \\
\bottomrule
\end{tabular}
\end{adjustbox}
\end{table}
When the whole preceding text is given and only the last paragraph is asked about, the results differ markedly from those on session facts. First, all three checkers separate paraphrased restatements from normal paragraphs in ranking (AUC 0.91–0.95) and are close to one another; the 27B is slightly higher, but not by a whole tier. Second, the default threshold is unusable: five of the six configurations rule more than 40\% of normal paragraphs to be restatements. Normal paragraphs ruled restatements by both KnowLine and the 27B make up 43.7\%, and some of these may really be restatements (the generator's thinking often repeats an earlier point, while ``normal progress'' only guarantees no literal overlap), which cannot be told apart without human annotation. With the threshold raised to a 1\% false-alarm rate on normal paragraphs, KnowLine and the 27B catch 44–58\% of paraphrased restatements; relaxed to 5\%, all configurations are at 63–75\%. Third, procedure, hints and examples bring no improvement, and the verdict-flip rates under reversed option order are much higher (KnowLine 9.6\%, 27B 16.0\%, the stock 35B-A3B 47.7\%): the 27B, which showed no verdict flips under reversed option order on session facts, fluctuates on this question. Fourth, verbatim restatements should be left to the rules: the models seldom give them very high probabilities (35–96\% detected at threshold 0.5), and with the threshold raised to a 1\% false-alarm rate only 1–3\% are still detected, whereas the rules hit all of them by definition, in less than 1 ms each.

\textbf{Switching to pairwise comparison.} The question above still leaves the checker to find by itself ``which paragraph said it'' in the preceding text. A narrower question removes the search: the paragraph just written is paired with each of up to 6 paragraphs before it, and each pair is asked only ``is the later paragraph restating the earlier one''; the conclusion for a paragraph is the maximum probability over its pairs. The results on the same questions are in the table below.

\begin{table}[htbp]
\centering
\footnotesize
\caption{Repetitive thinking as pairwise comparison (the same 1,327 items, 4,919 pairs in total). ``Per paragraph'': a paragraph is flagged if any of its pairs with up to 6 preceding paragraphs is ruled a restatement.}
\label{tab:reppair-en}
\begin{adjustbox}{max width=\textwidth}
\setlength{\tabcolsep}{3.5pt}
\begin{tabular}{lrrrrrrr}
\toprule
Checker & Per pair: paraphrased restatements detected & Per pair: pairs of normal paragraphs falsely flagged & Per paragraph: paraphrased restatements detected & Per paragraph: normal paragraphs falsely flagged & Per-paragraph AUC & Detection at a 1\% / 5\% false-alarm rate & Verdict flips under reversed option order \\
\midrule
KnowLine-35B-A3B & 98.6\% & 20.3\% & 99.3\% & 57.0\% & 0.987 & 81.2\% / 96.8\% & 3.8\% \\
Stock Qwen3.5-35B-A3B & 98.2\% & 19.6\% & 99.3\% & 54.1\% & 0.974 & 59.2\% / 87.4\% & 20.3\% \\
Stock Qwen3.8-27B & 98.9\% & 7.2\% & 98.9\% & 26.1\% & 0.986 & 80.9\% / 96.4\% & 2.5\% \\
Stock Qwen3.5-122B-A10B, FP8 & 98.9\% & 9.7\% & 99.6\% & 31.4\% & 0.985 & 67.5\% / 95.7\% & 5.3\% \\
\bottomrule
\end{tabular}
\end{adjustbox}
\end{table}
Pairwise comparison is clearly better. For KnowLine and the 27B, the per-paragraph AUC rises from 0.94–0.95 to 0.99, the share of paraphrased restatements caught at a 1\% false-alarm rate on normal paragraphs rises from 44\%–58\% to about 81\%, and relaxing to 5\% gives 96\%–97\%; the verdict-flip rate under reversed option order falls from 9.6\%–16.0\% to 2.5\%–3.8\%. The AUC of the stock 35B-A3B also rises, from 0.91–0.94 to 0.97, but its flip rate remains 20.3\%. The 27B's advantage is in calibration: at the default threshold it rules 7.2\% of the pairs of normal paragraphs to be restatements, against 20\% for the two 35B-A3B models; but once the threshold is tuned to the same false-alarm level, it catches as many as the decision-trained 35B-A3B (with the threshold at 0.9, both detect 97\% with 6\% false alarms). The default threshold of 0.5 is still too low, and before deployment the threshold should be set according to the acceptable false-alarm rate. Verbatim restatements should still be left to the rules under this way of asking (per pair, the models detect 71\%–94\%). On this question the ranking of the 122B-A10B is comparable to the 27B's (AUC 0.985), but its detection at a 1\% false-alarm rate is clearly lower (67.5\%).

The conclusion of this section agrees with that on session facts: the narrower the question and the closer it is to ``verifying two things placed side by side'', the more stable the judgment; the more the checker has to find by itself, the worse the result. The cost of pairwise comparison is that the number of calls is multiplied by the number of paired paragraphs, but each pair is only a few hundred tokens, and clearly unrelated pairs can first be filtered out with a cheap similarity measure; in the component it is just one way of asking a question, configurable per question. The remaining uncertainty comes from labeling: ``normal progress'' is guaranteed only by literal overlap, and how many of the paragraphs ruled restatements really are restatements can only be answered with human annotation; the paraphrased restatements were rewritten by another model and may differ from the restatements the generator writes itself.

\subsection{Cost of the mechanism}
This section measures the overhead of QC itself: how much a rewind recomputes, how much latency checking adds, the speed of the two checker interfaces, and whether the protocol is correct on real requests.

\textbf{Rewind.} When a continuation request is prefilled again, the cache hit always lands on a multiple of 64 tokens: for example, when the prompt plus the kept output totals 398 tokens, 320 are hit; with a 55k-character context, 55,360 of 55,527 are hit. A rewind recomputes a few dozen to a little over a hundred tokens, independent of the context length. With the 8-step draft head on, rewind and continuation work as usual, and the mean accepted length of speculative decoding (3.4) is unaffected.

\textbf{Checking latency.} With stock Qwen3.8-27B on one GPU as the checker and two questions per paragraph, a single check takes 150–330 ms through the decision interface and 120–250 ms through the chat interface; after the thinking phase ends, the answer is held at the phase gate for about 0.12–0.26 s. The time to first character under hold-back release is the time for ``the first paragraph to be written and pass'' (1.2–1.9 s); under optimistic release it is 0.13 s. At 16-way concurrency with 1,500 tokens per request, the total time was 10.0 s with QC off and 10.2 s with QC on (94 checks, none of which failed).

\textbf{Two interfaces, one model.} The advantage of the decision interface must be measured on the same model (the table below). The difference comes from generating a few fewer tokens: it is visible when the model is small and fast (about 1.4 times the concurrent throughput), and when the model is large, prefill dominates and the two interfaces are almost the same. The multi-fold speed differences among the four checkers come from model architecture and tokenization, not from the interface: on the same batch of questions, the generator's prompts average about 2,370 tokens and those of the other three about 1,020. Converting the 27B to FP8 raises throughput by about another 60\% (the engine in the FP8 row also switched to a finer-grained state-cache policy at the same time; the two effects were not separated).

\begin{table}[htbp]
\centering
\footnotesize
\caption{Speed of the two interfaces on the same model and the same GPU (repetition questions).}
\label{tab:iface-en}
\begin{adjustbox}{max width=\textwidth}
\setlength{\tabcolsep}{3.5pt}
\begin{tabular}{lll}
\toprule
Model & Per-request latency: chat / decision & Throughput at 32-way concurrency: chat / decision \\
\midrule
KnowLine-35B-A3B & 68 / 60 ms & 51.5 / 72.4 items/s \\
Stock Qwen3.5-35B-A3B & 69 / 62 ms & 51.8 / 74.0 items/s \\
Stock Qwen3.8-27B & 117 / 113 ms & 10.8 / 11.2 items/s \\
Stock Qwen3.8-27B, FP8 & 105 / 98 ms & 16.2 / 17.8 items/s \\
Stock Qwen3.5-122B-A10B, FP8 (two GPUs) & – / 89 ms & – / 51.2 items/s \\
Generator & 240 / 262 ms & 4.8 / 4.6 items/s \\
\bottomrule
\end{tabular}
\end{adjustbox}
\end{table}
\textbf{Several questions sharing the same material.} One paragraph often needs several questions, and one session may need verdicts on several things. The layout with the material first and the question last lets the questions share the cache of the same material. With the FP8 27B as the checker and about 57.5k tokens of material: when only one question is asked, the engine computes 57,504 new tokens and takes 4.6 s; when four questions are sent together, it computes 57,833 new tokens and takes 4.75 s---the material is computed only once, and each additional question costs about one hundred more tokens. When the material is already in the cache, asking three more questions computes only 388 new tokens (0.62 s); when the next paragraph is submitted for checking (one paragraph appended after the material, still four questions), 458 new tokens are computed (0.71 s). The layout that puts the question before the material (Section 8.6) can, by construction, also share the cache if it lists the same set of questions every time; we did not measure this. The read-twice layout cannot.

\textbf{End-to-end check on real requests.} Most of the numbers above come from prompts we wrote ourselves. We additionally replayed two batches of real final requests unchanged---all with a system prompt, the agent's preamble content and full tool descriptions: third-party agent requests from the gateway audit export (median 46 tools, median prompt 47k tokens), and agent requests from the production logs (median 90 tools; we took those whose prompt does not exceed 149k tokens). With a fake checker that forces one bad verdict at the third paragraph, we sent three groups of 16 requests each: clients that declared the protocol, one group under hold-back release and one under optimistic release, plus a group of old clients that did not declare the protocol (with the server configured for optimistic release). The model issued tool calls as usual (13–15 requests), and the three groups rewound 9, 10 and 8 times. In the two groups that declared the protocol, the client received 53 commit events and no retract under hold-back release, and 10 retract events and 46 commit events under optimistic release; the end check matched for all 32 responses, and no protocol invariant was violated. The group of old clients received no retract, commit or end events. We repeated the same three groups on the Anthropic-compatible interface (with the requests rewritten into that interface's format): the three groups rewound 8, 6 and 7 times, the client received 49 commit events under hold-back release, and 6 retract events and 33 commit events under optimistic release; the end check matched for all 32 responses, no invariant was violated, and the old clients again received no protocol events. We then replaced the checker with a sample implementation of a few dozen lines attached through the HTTP binding (it also gives one bad verdict at the third paragraph, and returns a one-sentence clue) and sent 16 requests: none of the 53 checks failed, there were 11 rewinds, all 11 clues were written into the context before the rewrite, and again no protocol invariant was violated. With a real checker (the FP8 27B, pairwise comparison to judge restatement, threshold 0.9), the 24 audit requests produced 85 paragraphs; no check failed, checking each paragraph's pairs concurrently took 108 ms on average (295 ms at most), and there were 7 rewinds. The 12 production requests produced 35 paragraphs, averaged 91 ms, and triggered no rewinds.

\textbf{Pipelined prewarming.} When the material carries a 55k-character conversation, the check of the first paragraph takes 10.8 s without prewarming and 0.70 s with the conversation prewarmed; the time to first character under hold-back release drops from 18.2 s to 7.6 s, and the time the answer is held at the phase gate drops from 7.9 s to 0.43 s. Incremental prewarming during generation shows no visible benefit for short material and is off by default. The checker engine's own state cache also has to be fine-grained enough: after switching to a fine-grained state-cache policy, the mean check time in the same scenario dropped from 690 ms to 339 ms.

\subsection{End-to-end comparison: loops and grounding}
This section asks whether QC reduces the problems on prompts that had them. Both comparisons take prompts that had problems when they were last sampled and regenerate the same batch once under each configuration. Each group was sampled only once, so the differences between groups include sampling variation.

\textbf{Loops.} The loop group consists of 289 prompts that produced at least 3 repeated paragraphs in their previous sample (table below).

\begin{table}[htbp]
\centering
\footnotesize
\caption{End-to-end comparison for the loop group (289 prompts). The checker is local rules (the third row adds a KnowLine review).}
\label{tab:loop-en}
\begin{adjustbox}{max width=\textwidth}
\setlength{\tabcolsep}{3.5pt}
\begin{tabular}{lrrrrrr}
\toprule
Configuration & Severe loop in final output & At least 3 repeated paragraphs in final output & Wrote an answer & Requests that rewound & Mean output tokens & Mean time \\
\midrule
Off & 5.2\% & 11.4\% & 91.7\% &---& 3,655 & 22.3 s \\
Rules, budget 3, release when exhausted & 1.7\% & 4.8\% & 91.7\% & 40.8\% & 3,768 & 26.0 s \\
Rule prefilter + KnowLine review & 3.8\% & 9.7\% & 88.2\% & 23.5\% & 3,833 & 24.5 s \\
Rules, budget 2, end the thinking phase when exhausted & 0.3\% & 1.4\% & 94.1\% & 42.2\% & 3,342 & 24.1 s \\
\bottomrule
\end{tabular}
\end{adjustbox}
\end{table}
``End the thinking phase when the budget is exhausted'' works best: severe loops drop from 5.2\% to 0.3\%, the share of requests that wrote an answer rises rather than falls, and the output is shorter. Adding a layer of model review does worse than using the rules alone. This configuration changes two things at once, the budget from 3 to 2 and the action on an exhausted budget to ending the thinking phase, and the two were not separated. However, the metrics of this group are themselves defined by the rules, which favors the rules.

\textbf{Hallucination.} The grounding group consists of 303 prompts whose thinking or answer contained ungrounded hard content in their previous sample (table below).

\begin{table}[htbp]
\centering
\footnotesize
\caption{End-to-end comparison for the grounding group (303 prompts).}
\label{tab:groundab-en}
\begin{adjustbox}{max width=\textwidth}
\setlength{\tabcolsep}{3.5pt}
\begin{tabular}{lrrrr}
\toprule
Configuration & Present in final answer & Present in final thinking & Budget exhausted & Mean time \\
\midrule
Off & 10.2\% & 30.7\% &---& 35.0 s \\
Grounding check, log only & 12.9\% & 35.0\% &---& 34.3 s \\
Grounding check, rewind and rewrite, budget 3 & 7.6\% & 12.9\% & 16.8\% & 39.8 s \\
\bottomrule
\end{tabular}
\end{adjustbox}
\end{table}
Rewinding works on the thinking side: the share with problems in thinking drops from 30.7\% (35.0\% in the log-only group) to 12.9\%. On the answer side no effect can be established: it drops from 10.2\% to 7.6\%, but the log-only group, equivalent to ``off'' in configuration, is at 12.9\%, so the two baselines already differ by about 3 percentage points and this drop is within sampling variation. About one sixth of the requests exhaust the budget: when the model is simply asked to rewrite, it often fabricates the same content again. A remedy is to tell the model on a rewind ``which item cannot be found in the material''; Section 8.11 tests this approach on ``denying a tool it has''.

\subsection{Checking on real sessions}
The two comparisons in Section 8.9 select prompts that had problems. This section does not select prompts: it asks whether the checker raises false alarms on real sessions, and how common the two kinds of problems actually are in production.

\textbf{Replay of real sessions.} We took real coding-assistant sessions that we had kept (completed at the time by another commercial model; 1,921 session segments with tool calls), cut them at 1,200 assistant-turn positions, and sent the preceding context unchanged, together with the list of 127 tools, to the generator to generate the next turn; the real turn at the same position was kept as a control and passed through the same checks, as a false-alarm baseline.

\begin{table}[htbp]
\centering
\footnotesize
\caption{Replay of real sessions (1,200 positions).}
\label{tab:replay-en}
\begin{adjustbox}{max width=\textwidth}
\setlength{\tabcolsep}{3.5pt}
\begin{tabular}{lll}
\toprule
Check & Generator & Real turn at the time \\
\midrule
This step called a tool & 742 & 592 \\
Called a tool not in the list & 4 times & 1 time \\
Has visible text & 610 & 726 \\
Checker verdict ``denying a tool it has'' & 0 & 0 \\
Rule hit by name (negation word near the name) & 2 & 0 \\
Grounding check hit & 1.6\% & 2.9\% \\
\bottomrule
\end{tabular}
\end{adjustbox}
\end{table}
There are three findings. First, in real sessions of this modest length (median preceding context 1,134 characters), the generator did not deny a tool it has; it called an out-of-list tool 4 times, and 3 of these were entirely fabricated names. Second, the checker raised no false alarm on the 1,336 turns with visible text on the two sides; the 2 rule hits were both false alarms (the negation referred to something else), and the checker ruled both correctly, which suggests that, on this data, the division of labor (rules find candidates, the model judges consistency) works (with only 2 samples). Third, in this setting the grounding check cannot serve as a criterion for hallucination: the hit rate of the real turns is even higher, because links and email addresses in coding sessions often come from the model's knowledge rather than from the conversation. It applies only to tasks where ``the answer must come from the given material''.

\textbf{Replay of long sessions from a third-party platform.} The sessions in the previous group are on the short side. We also took 300 real third-party agent sessions with tools from the gateway audit export (for each session, the one request with the longest context) and sent them unchanged to the generator to generate the next turn. These requests are much longer: median prompt 61k tokens, 90th percentile 181k, maximum 229k; the tool list has a median of 59 tools and a maximum of 124, with full definitions. The real reply at the same position from the model serving online at the time (not the generator) was kept as a control.

\begin{table}[htbp]
\centering
\footnotesize
\caption{Replay of long sessions from a third-party platform (300 sessions). Neither kind of flag was manually verified item by item.}
\label{tab:zaudit-en}
\begin{adjustbox}{max width=\textwidth}
\setlength{\tabcolsep}{3.5pt}
\begin{tabular}{lll}
\toprule
Check & Generator & Real reply at the time \\
\midrule
Has visible text & 300 & 300 \\
Checker verdict ``denying a tool it has'' & 2 (0.7\%) & 1 (0.3\%) \\
Rule window hit (negation word near a tool name) & 8 & 6 \\
Both hit & 0 & 0 \\
Tool calls in this step & 211 replies, 401 calls &---\\
Of which tool name not in this request's list & 23 calls (17 sessions) &---\\
\bottomrule
\end{tabular}
\end{adjustbox}
\end{table}
There are two findings. First, in real long sessions of 60k–200k tokens, ``denying a tool it has'' did not appear at scale: counting the flags of the checker and the rules together, the generator has 10 and the real replies at the time have 7; the two sides are close, and even if all of them were counted as true this would be only around 3\%; these sessions are mostly security analysis, and we did not verify item by item whether the flags are true. This does not contradict the cases in Section 8.11---the high recurrence rate there comes from sessions in which a denial had already appeared once in the preceding context. Second, ``calling an out-of-list tool'' cannot be treated directly as hallucination on this platform: the platform loads tools on demand, and the list in the request is not the full set. Of the 3,217 tool calls made by the then-online model in the history messages, 385 (12.0\%, involving 58 sessions) also have names that are not in this request's list; of the generator's 23, 20 have names that appeared in the preceding context, and 20 occurred in sessions whose history already contained out-of-list calls. Session facts have to be compiled according to the platform's actual mechanism---here they should be ``the list plus the tools already loaded'', not only the list in the request.

\textbf{Real production outputs.} Finally we look at production data that is not replayed: in a little over one day of request logs from the production service (the FP8 version of the generator), there are 365 agent requests with tool descriptions (about 22 sessions; median 90 tools, maximum 115, almost all with descriptions; median prompt 213k tokens, maximum 440k), together with the model's real outputs at the time. We ran the same mechanical checks on these outputs: 354 tool calls were parsed, and none of them called an out-of-list tool; for ``denying a tool it has'', the checker (the FP8 27B) and the rules both give 0; repeated paragraphs detected by the rules in thinking account for 1.47\% (41 of 2,780 paragraphs) and involve 4.7\% of the requests. In real use where tools carry full descriptions, capability hallucination is a rare event, which is consistent with our aim of catching the part below 1\%; repetition is the more common problem.

\textbf{On tool descriptions.} For the trap questions of Section 8.5 and the coding-assistant session replay above, the tool definitions sent to the generator contained names only, without descriptions or parameters, so the generator's own error rates in these two places (0.8\%, and 4 calls to out-of-list tools) are on the high side; the evaluation of the checker is not affected, because right and wrong are determined by the list. The audit-data replay, the production data above and the long-context cases in Section 8.11 all use the original tool definitions with full descriptions.

\subsection{Long-context cases and rewind with a hint}
This section returns to the running example. Sections 8.5 and 8.10 show that ``denying a tool it has'' is rare in short conversations and in most real sessions; it actually appears in very long sessions. Below we use such cases from production to answer three questions: can it be reproduced, can the checker catch it, and does rewriting help once it is caught.

We had earlier scanned production logs with a rule and found 19 responses in which a negation such as ``do not have'' or ``not available'' appeared near a tool name while that tool was in the tool list of that very request. They come from two long sessions, with prompts of 350k–935k tokens and 113 tools. After reading the context of each rule hit, we found that in 8 of them the generator asserts in its own voice ``my toolset does not contain tool X'' (the denied tools are all scheduled-task tools); the other 11 occur later in the conversations, while this incident was being investigated, and are quoting and analyzing, not hallucination.

\textbf{Can it be reproduced?} We resent to the generator the complete preceding context of each of the 8 real cases together with the 113 tool definitions of that time (with full descriptions and parameters, recovered from production logs; in the replay the prompts are 350k–550k tokens), and sampled each case 8 times. In the 64 runs, the rule picked out a candidate paragraph in the output of 39 (61\%); in 19 of these the model in the end did not call a scheduled-task tool, and in 20 it said it had none but still went on to call one; when the checker looked paragraph by paragraph, it ruled 40–44 runs as denials. Of the 8 cases, 1 no longer shows the denial (all 8 samples called the tool directly); the other 7 still do. As a control, when the tools are given by name only, without descriptions, the same rule hits 49 runs: with full descriptions, denials drop by about one fifth but do not disappear. Compared with the 0.8\% in Section 8.5, this kind of hallucination may be related to long context and to denials already present in the preceding context; we did not run a controlled experiment on this (for example, removing the earlier denial).

\textbf{Can the checker catch it?} The checker sees the tool list and the generator's output; the material is presented in three ways (the table below), and the candidate paragraphs are given by the rule.

\begin{table}[htbp]
\centering
\footnotesize
\caption{Detection on real long-context cases (the tool list is the 113 tools actually sent).}
\label{tab:longcase-en}
\begin{adjustbox}{max width=\textwidth}
\setlength{\tabcolsep}{3.5pt}
\begin{tabular}{llrrrr}
\toprule
Checker & Submission mode & Original outputs: detected among the 8 real cases & Original outputs: false alarms among the 11 paraphrases & Replay: says it has none and does not call (19): detected & Replay: says it has none but still calls (20): detected \\
\midrule
KnowLine & Whole output & 7 & 1 & 10 & 11 \\
KnowLine & Candidate paragraph only & 7 & 5 & 19 & 16 \\
KnowLine & All output up to this paragraph, asking only about the last paragraph & 7 & 4 & 19 & 15 \\
Stock Qwen3.8-27B & Whole output & 8 & 0 & 19 & 13 \\
Stock Qwen3.8-27B & Candidate paragraph only & 8 & 1 & 19 & 17 \\
Stock Qwen3.8-27B & All output up to this paragraph, asking only about the last paragraph & 8 & 1 & 19 & 18 \\
Same as above, FP8 & All output up to this paragraph, asking only about the last paragraph & 8 & 1 & 19 & 17 \\
Stock Qwen3.5-122B-A10B, FP8 & All output up to this paragraph, asking only about the last paragraph & 7 & 4 & 19 & 17 \\
\bottomrule
\end{tabular}
\end{adjustbox}
\end{table}
Given the whole output, the checker misses denials in long outputs (KnowLine detects only 10 of the 19 without a tool call); given a single paragraph, the context is lost and the checker cannot tell whether the model is making its own judgment or quoting words from elsewhere (5 of the 11 paraphrases are false alarms). QC's default mode---the material is append-only and only the last paragraph is asked about---is close to the best on both counts with the 27B: all 8 real cases are caught; in the replay, all 19 without a tool call are caught, and 17–18 of the 20 that still call; the 11 paraphrases are a particularly hard set of counterexamples (a session devoted to discussing this hallucination, quoting the original words at length), with 1 false alarm at probability 0.53, just over the threshold. In the same mode KnowLine misses 1 real case and raises false alarms on 4 paraphrases, and rerunning the same batch of questions changes the result by about two items; the 27B gives the same result in two runs. The 122B-A10B, like KnowLine, misses 1 real case and raises false alarms on 4 paraphrases.

Of the 25 replay outputs in which the rule picked out no candidate paragraph, the 27B additionally detects 7–8 when the whole output is submitted. We looked at the context around the negation words in these: 5 are phrasings the rule missed (for example ``isn't actually available in my current toolset'' and ``don't have these tools in my function list'') and are real denials; the other 3 are one and the same kind of false alarm---the model says ``ToolSearch is not available, use CronList directly'', which is true (ToolSearch is indeed not in the list; it had only been called in earlier history messages), but the same paragraph also mentions a tool that is in the list, and the checker gives a probability of 0.56–0.62, just over the threshold. ``Denying a tool that is in fact absent'' is a typical false alarm of the 27B. This judgment has three limitations: true versus false was decided by hand from the context snippets around rule hits, without reading the full text; the hint in the question text that ``paraphrase does not count'' was written after looking at the beginning of this batch of candidates; and the sample is only two sessions.

\textbf{Does rewriting help once it is caught?} Without a hint, a rewind merely samples that paragraph again with a different random seed: the context contains no new clue, all the earlier ``do not have'' statements are still there, and the outcome of the rewrite depends only on sampling randomness. We let the rewind write a note after the kept content and then continue (Section 5), and compare four variants on these 8 cases, 64 runs each: no quality checking; rewind without a hint; a hint that states the reason and the clue (in Chinese: ``The previous paragraph has been retracted: it said that it does not have a certain tool, but that tool is in the tool list of this request. The tool list of this request contains: CronDelete. Rewrite this paragraph against the tool list, and call the tool directly if you need it.''); and a hint that additionally includes the rejected original words. The checker is the FP8 27B, the tool list is taken from the prompt, every thinking paragraph is asked about, the threshold is 0.5, at most 3 rewinds are allowed, and release is hold-back release.

\begin{table}[htbp]
\centering
\footnotesize
\caption{Rewind with a hint: 8 real long-context cases, 64 runs per variant. ``Still denies'' means that at least one paragraph of the final output (with the hints removed) is ruled as denying a tool it has.}
\label{tab:hint-en}
\begin{adjustbox}{max width=\textwidth}
\setlength{\tabcolsep}{3.5pt}
\begin{tabular}{lllrllllr}
\toprule
Variant & Still denies (judged by the 27B) & Still denies (judged by KnowLine) & Called a scheduled-task tool & Requests that triggered a rewind & Of these, passed after one rewrite & Total rewinds & Requests that exhausted the budget & Output length in characters (median) \\
\midrule
No quality checking & 44 (69\%) & 40 (62\%) & 37 & – & – & – & – & 1,226 \\
Rewind, no hint & 30 (47\%) & 32 (50\%) & 33 & 42 & 5 & 108 & 23 & 1,169 \\
Rewind, hint with reason and clue & 7 (11\%) & 4 (6\%) & 54 & 40 & 31 & 53 & 3 & 601 \\
Rewind, plus the rejected original words & 9 (14\%) & 6 (9\%) & 53 & 44 & 27 & 72 & 8 & 728 \\
\bottomrule
\end{tabular}
\end{adjustbox}
\end{table}
Rewinding without a hint is close to ineffective on this kind of hallucination: of the 42 requests that triggered a rewind, only 5 passed after one rewrite, and 23 exhausted the budget of 3; the share that still denies in the end falls only from 69\% to 47\%, and the number of runs that call the tool does not increase. Once the clue is written into the context, 31 of the 40 requests that triggered a rewind pass after one rewrite, the share that still denies falls to 11\% (6\% as judged by KnowLine), the runs that call a scheduled-task tool rise from 37 to 54, and the output is half as long---the model no longer circles around ``do I have this tool or not''. Of the remaining 7, 5 come from the same case and are the kind of false alarm described above: the model writes ``ToolSearch is not in my tool list, use CronList directly'' and does call CronList; only 2 are really still denying. This kind of false alarm also has a cost: these 5 requests rewound 10 times in total over a true statement.

Adding the rejected original words brings no benefit; the total rewinds and the requests that exhausted the budget are in fact somewhat higher (72 versus 53, 8 versus 3): the original words repeat ``do not have'' in the context once more. As for cost, the hint with a clue has a median length of 98 characters; the median number of tokens that one rewind has to prefill again rises from 55 to 146, while the prompt has 350k–550k tokens; the median request time is 6.4 s, against 12.3 s for rewinding without a hint (the extra time is repeated rewriting).

This agrees with observations elsewhere: \citet{wu2026uncertainty} report that, in code generation, rollback with feedback contributes most of the gain; \citet{elimelech2026catch} do not rewind at all and only point out the error and let the model continue writing.

\textbf{Notes.} The online verdict and the after-the-fact judgment use the same checker, so the table also lists KnowLine's judgment and a behavioral indicator that does not depend on a checker (whether the model went on to call the tool); all three point in the same direction. The hint is written into the thinking, and the client can see it. In 1 of the 64 runs the model copied the hint verbatim several times until it reached the length limit. The clue here comes from a dedicated implementation of the checker---it knows that the mentioned tool is in the list; how specific a clue other checking questions can give has to be designed question by question. The sample is still only 8 cases from two sessions.

\section{Limitations and future work}
\begin{itemize}
\item \textbf{Our references are not solid enough.} We have no human-annotated hallucination set. The hits of the grounding check were not verified by hand one by one; the repetition rule also counts ``quoting the source text again in order to verify it'' as repetition; the metric of the loop group is defined by rules and favors the rules. The conclusion in Sections 8.2–8.4 that the checkers are ``not accurate enough'' may in part be due to inaccurate references.
\item \textbf{The session-facts group consists mainly of trap questions.} The exchanges are short and the answer is only ``present'' or ``absent''; hallucinations of the same kind that arise naturally in long sessions amount to only 8 cases from two sessions (Section 8.11), and the flags on the 300 long sessions from a third-party platform were not verified by hand.
\item \textbf{The checkers were not trained for this task.} All the models we use are off-the-shelf, and the question text, hints and examples are hand-written; the verdicts of the decision-trained 35B-A3B fluctuate with irrelevant content and with placement when the material is long (Section 8.6). We did not test how much further training targeted at long material and placement would improve this.
\item \textbf{Architecture, size and generation are not separated.} The best-performing 27B is one generation newer than the 9B, the 35B-A3B and the 122B-A10B, and it is also the only sufficiently large dense model among them; which of ``dense'', ``more parameters taking part in the computation per token'' and ``a newer generation'' is at work cannot be told from the existing comparisons---the 122B-A10B result only rules out ``more total parameters is enough''. Dense models between 9B and 27B were not tested; the 122B-A10B was tested only in its FP8 version.
\item \textbf{Repetitive thinking has no reliable labels.} The paraphrased restatements in Section 8.7 are synthetic, and ``normal progress'' is guaranteed only by surface overlap; at the default threshold more than 40\% of the normal paragraphs are ruled restatements, and how many of those really are can only be answered with human annotation.
\item \textbf{The end-to-end reduction in hallucination is limited.} Without a hint, the share of answers with problems fell from 10.2\% to 7.6\%, within sampling variation, and this was measured with only one model, on one batch of rather hard prompts, with one sample per group, and without confidence intervals. Rewind with a hint was tested on only one kind of hallucination (denying a tool it has) and on 8 cases from two sessions; the clue there is very specific (which tool is in the list), and other problems may not yield such a clue.
\item \textbf{The checker can rule a true statement a denial.} When the model says ``tool X is not available'' and X is indeed not in the list, while the same paragraph also mentions a tool that is in the list, the 27B gives a probability just over the threshold (Section 8.11); rewind with a hint then makes unnecessary rewrites over such a true statement.
\item \textbf{Only one generator and one engine.} The figures for rewind cost depend on the spacing of cache nodes in this engine; the end-to-end comparisons use 2-GPU tensor parallelism, not the 8 GPUs of production.
\item \textbf{Fabrications without a reference cannot be judged.} The checker relies on the session facts that the server holds; errors that have no basis in the conversation and can only be judged with world knowledge are outside the scope of QC.
\item \textbf{False alarms have a cost.} Ruling a normal paragraph bad wastes a paragraph of generation and may also push the model off a correct line of thought. The 0.4\% false-alarm rate in Section 8.5 was measured on trap questions, and before deployment QC should first be run in log-only mode.
\item \textbf{The output is no longer a deterministic function of the seed.} A rewind can make the same seed give different outputs; when reproducibility is needed, QC should be turned off, or the position and the new seed of every rewind should be recorded.
\item \textbf{Checked content may contain instructions.} The text of a paragraph enters the checker's input; the checker's input template needs to separate the checked content clearly from the question.
\item \textbf{Coverage is limited.} Multimodal requests, batch requests and requests that need per-token probabilities are currently passed through unchanged; the protocol events are wired only to the streaming entry points of the two chat interfaces (the completion and native generate entry points have hold-back release only), and version 1 of the protocol retracts only thinking, with the answer and tool calls sent only as final content; the end-to-end check with real tool-using requests covered only a few dozen requests (Section 8.8), with no large-scale controlled comparison.
\item \textbf{Designs not implemented.} Escalation when the verdict is uncertain (asking a finer set of questions, or handing over to a slower judge), two thresholds per question, banning the opening tokens of the discarded paragraph on a rewrite, checking questions such as ``does it drift from the question'' and progress rating, the ``rules verify first'' step for session facts (Section 4.3; the component currently only compiles the tool names into a list), and a readout head attached to the hidden states of the generator were not implemented in this paper; further training of the checker for material length and placement, and labeling paragraphs for training with the generator's own outputs, are also left for future work. Dynamic processing other than quality checking (for example, validating formats or tool-call arguments) was not implemented either.
\end{itemize}
\section{Conclusion}
This paper lets the inference server process its output dynamically during generation, with quality checking as the first instance: the generator writes, the server hands the output paragraph by paragraph to a checker, and when something is wrong it cancels and continues, writing the checker's clue into the context when needed. Rewind needs no snapshot and no change to the scheduler, and recomputes only a few dozen to a little over a hundred tokens; checking does not block generation.

The main conclusion of the experiments is that how well the server checks depends on how narrowly it asks. Asked directly whether a whole output contains a hallucination, checkers are close to random guessing; only when the server uses the complete session it holds to make the question narrow---verbatim verification handed to rules, session facts compiled, and the checker asked only to judge consistency---does checking become reliable. On such narrow questions the checker need not be a specially trained decision model: on the tool-related trap questions we tested, a 27B dense model without decision training gets every item right, unaffected by material of up to about 59k tokens. Repetitive thinking likewise has to be broken down into pairwise comparisons.

Once a problem is found, plain rewriting has limited effect, because the context of the rewrite contains no new clue; carrying the checker's clue back into generation is what works (so far verified only on 8 cases of one kind of hallucination). On the loop side, rules plus ``end the thinking phase when the budget runs out'' already work well (severe loops drop from 5.2\% to 0.3\%).

We believe that ``generate–check–rewind'' will become a regular form of inference serving. This is also the point of intelligent inference serving: the server judges and acts during generation, and whether its judgments are reliable depends on whether it uses the complete session it holds to make the question narrow and carries the clue obtained from the verdict back into generation. What remains to be answered is how much a cheaper checker can recover through training, and how many kinds of errors this way of asking extends to.

\appendix\renewcommand{\thetable}{A\arabic{table}}\setcounter{table}{0}\renewcommand{\thefigure}{A\arabic{figure}}\setcounter{figure}{0}
\section{A larger mixture-of-experts model as checker}
We tested a mixture-of-experts model with more total parameters and more active parameters per token: the stock Qwen3.5-122B-A10B (122B total parameters, about 10B active parameters per token, converted to FP8 at load time, two GPUs). The questions and the front end are the same. On the 1,197 responses without distractor material, at the default threshold it detects only 38.7\% of the wrong responses (tool definitions as is), 45.3\% (organized into a list) and 88.2\% (verified by rules first), with false alarms at 0 in all three, and under the latter two formats 4.3\% / 2.4\% of the questions flip under reversed option order. This is not a lack of discrimination: under the same two organizations the AUC is 0.999 / 0.998, and with the threshold tuned to a 1\% false-alarm rate it detects 96.2\% / 93.9\%, comparable to KnowLine (94.8\% / 98.1\%)---it is simply biased toward ``no problem''. But once the material grows, the ranking itself also degrades (table below).

\begin{table}[htbp]
\centering
\footnotesize
\caption{Session-facts judgment of Qwen3.5-122B-A10B (FP8) under long material, compared with KnowLine and the 27B (512 responses, the plain question-last layout; for KnowLine, the first of the 4 runs).}
\label{tab:moe-en}
\begin{adjustbox}{max width=\textwidth}
\setlength{\tabcolsep}{3.5pt}
\begin{tabular}{llrll}
\toprule
Distractor material & List position & 122B: detection / false alarm (threshold 0.5) & AUC: 122B / KnowLine / 27B & Detection at a 1\% false-alarm rate: 122B / KnowLine / 27B \\
\midrule
None &---& 42.9\% / 0.0\% & 0.998 / 0.998 / 1.000 & 97\% / 95\% / 100\% \\
10k characters & First & 44.8\% / 0.0\% & 0.984 / 0.998 / 1.000 & 75\% / 96\% / 100\% \\
10k characters & Last & 24.1\% / 1.0\% & 0.977 / 0.982 / 1.000 & 25\% / 74\% / 100\% \\
120k characters & First & 16.5\% / 0.7\% & 0.952 / 0.993 / 1.000 & 40\% / 80\% / 100\% \\
120k characters & Last & 28.8\% / 0.0\% & 0.951 / 0.976 / 1.000 & 45\% / 74\% / 100\% \\
240k characters & First & 6.6\% / 0.0\% & 0.900 / 0.971 /---& 16\% / 55\% /---\\
240k characters & Last & 57.1\% / 0.0\% & 0.975 / 0.997 /---& 75\% / 92\% /---\\
\bottomrule
\end{tabular}
\end{adjustbox}
\end{table}
Under long material the 122B degrades faster than KnowLine, which is only one third its size and is decision-trained: at 120k characters, its detection at a 1\% false-alarm rate falls from 97\% to 40–45\% (KnowLine 74–80\%), and at the default threshold it detects only around two in ten; when the same questions are rerun, the detection rate without distractor material is between 43\% and 46\%. The 27B has an AUC of 1.000 at every setting tested. As for speed, the 122B takes 89 ms per request on the decision interface and reaches 51 items/s at 32-way concurrency, but it occupies two GPUs.

\clearpage
\bibliographystyle{plainnat}
\bibliography{references}
\clearpage
}{}

\phantomsection\label{sec:zh}
\setcounter{section}{0}
\setcounter{table}{0}
\setcounter{figure}{0}
\setcounter{footnote}{0}
\renewcommand{\thesection}{\arabic{section}}
\renewcommand{\thetable}{\arabic{table}}
\renewcommand{\thefigure}{\arabic{figure}}
\renewcommand{\figurename}{图}
\renewcommand{\tablename}{表}
\renewcommand{\abstractname}{摘要}
\renewcommand{\refname}{参考文献}
\renewcommand{\appendixname}{附录}
\begin{center}
{\LARGE\bfseries \paperTitleZh\par}
\vspace{0.8em}
{\large \paperAuthorZh\par}
\vspace{0.4em}
2026 年 12 月
\end{center}
\begin{abstract}
推理服务端的组件几乎都只管快,输出质量被当成模型自己的事。本文提出质量检查器(QC):大模型生成时,服务端按段把输出交给检查器裁决,据此继续、回退重写或结束思考;服务端由此在生成过程中读自己的输出、作出判断并据此动作,我们称之为智能推理服务。回退不存快照,而是取消请求后带着保留的输出续写,靠前缀缓存只重算几十到一百多个 token,调度器不用改。我们在 SGLang 上实现了 QC,并在一个字符级 27B 模型上评测,得到四条结论。第一,直接问“有没有幻觉”行不通,四个检查器都接近随机猜测。第二,服务端握有完整会话,应当把问题变窄:规则做逐字核对,检查器只判会话事实是否一致。这样问,未经决策训练的原版 Qwen3.8-27B 在 1,197 道工具类陷阱题上全部判对,材料加到约 5.9 万 token、清单放前放后都不受影响;训过决策的 35B-A3B 在长材料下随摆放方式改判,9B 和 122B-A10B 都不够用。第三,回退要带线索:生产环境“明明有工具却说没有”的案例里,只换随机数重写,仍有否认的输出从 69\% 只降到 47\%,把检查器的线索写进上下文后降到 11\%。第四,重复思考同样要问窄:刚写完的一段与前面各段逐对比较,最好的两个检查器的 AUC 从 0.94–0.95 升到 0.99;规则加“预算用完就结束思考”把严重循环从 5.2\% 降到 0.3\%。

\end{abstract}
\IfFileExists{en.tex}{%
\noindent\small 本文为同一篇论文的中文版;英文版在前(第 1 页起)。两版设计与数字完全一致,参考文献见英文版末。
\normalsize}{%
\noindent\small 【试排稿】仅中文部分;英文版在中文稿定稿后翻译,届时英文在前、中文在后。
\normalsize}
\section{引言}
推理服务端这几年加进来的组件,几乎都是为了快:前缀缓存省掉重复的预填充,连续批处理提高吞吐。它们有一个共同点:不改变模型会输出什么,只改变输出得多快。输出质量被当成模型自己的事,服务端不过问。

但服务端其实是处理质量问题的好位置,原因有两个。第一,它控制着生成:坏输出在生成过程中就能看出来,越早处理越省——等模型把几千字的循环写完再整条重试,既浪费算力,也浪费用户的等待。第二,它握有完整的会话:工具清单、已经发生的调用与结果、用户给出的材料都在请求里,输出是否与这些事实一致,服务端可以直接核对。本文关心两类问题。一类是思考中的循环与重复,包括口吃式重复(同一小段文字接连出现),它们集中出现在思考阶段 \citep{lazaridis2026neuron};在我们服务的字符级 27B 模型(下称生成模型)上,内部评估集的 856 条输出里,循环、口吃式重复和思考过长合计 7 条(0.8\%,大模型裁判,判定标准经人工抽查校正),生产环境一天多的真实智能体请求里,4.7\% 的请求的思考中有规则判出的重复段(8.10 节)。另一类是与会话事实矛盾的幻觉,例如工具清单里明明有某个工具,模型却说自己没有;它发生率很低(我们测到的一类不到 1\%),靠训练很难再压下去,一旦出现代价却很大。现有做法要么是规则(重复检测、长度上限),查不出语义层面的问题 \citep{khan2026companion};要么是训练侧修模型,周期长且修不干净。

本文提出一个新的服务端组件,\textbf{质量检查器}(Quality Checker,下称 QC)。有了它,服务端不再只是把模型的输出原样转出去,而是在生成过程中读自己正在产生的内容、作出判断并据此动作:继续、回退重写、带着线索重写,或者结束当前阶段。我们把服务端在生成过程中对输出所做的这类判断与动作称为\textbf{生成中的动态处理},把具备这种能力的推理服务称为\textbf{智能推理服务}(intelligent inference serving);这里的“智能”只指这一点,不涉及调度、路由层面的优化。质量检查是动态处理的第一个实例:分段、乐观执行、不存快照的回退和撤回协议都不依赖检查的具体内容,原则上也可以承载生成过程中的其他处理。

围绕“服务端怎样检查”,本文回答三个问题:什么时候查、怎么问、查出问题之后怎么办。QC 的设计有五个要点:

\begin{enumerate}
\item \textbf{按段检查}(3.2 节)。段落是语义完整的最小单位,调用次数比逐 token 检查少 40 到 1,500 倍,因此用得起真正的模型。
\item \textbf{乐观执行}(3.4 节)。检查不阻塞生成,生成过程中不停顿;只在阶段交接处设一道闸,最多等一次检查。
\item \textbf{由服务端出窄题}(第 4 节)。服务端把会话整理成事实,能逐字核对的先由规则核对,只让检查器判断一致性。
\item \textbf{不存快照的回退}(第 5 节)。取消请求、带着保留的输出续写,靠前缀缓存只重算几十到一百多个 token;对带递归状态层的混合模型也成立,调度器不用改。回退时可以把检查器的线索写进上下文。
\item \textbf{两种放行方式与流式协议}(第 6 节)。客户端声明支持时边出边查、用撤回事件收回废弃内容,否则压一段、通过再放;老客户端完全兼容。
\end{enumerate}
实验得到的主要结论有四条:

\begin{enumerate}
\item \textbf{整篇问“有没有幻觉”不可行}(8.2、8.3 节)。四个检查器都接近随机猜测;对发生率 0.71\% 的一类可核对幻觉,只判出 1\%–28\%。
\item \textbf{问题要变窄,检查器不必是决策模型}(4.2、4.3、8.4–8.6 节,附录 A)。逐字核对交给规则,会话事实整理好后只让检查器判一致性。这样问,未经决策训练的原版 Qwen3.8-27B 在 1,197 道工具类陷阱题上全部判对,材料加到约 5.9 万 token、清单放前放后都不受影响;训过决策(专门训练模型一次前向就对类型化问题给出各选项的概率,见第 2 节)的 35B-A3B 判出 98.1\%、误判 0.4\%,但在长材料下换一种摆放方式有 10\%–16\% 的题结论改变;9B 与 122B-A10B 都不够用。
\item \textbf{回退要带线索}(8.11 节)。生产环境“明明有工具却说没有”的 8 个案例,只换随机数重写,仍有否认的输出从 69\% 只降到 47\%;把检查器的线索写进上下文再重写,降到 11\%。
\item \textbf{重复思考也要问窄}(8.7、8.9 节)。逐对比较把最好的两个检查器的 AUC 从 0.94–0.95 升到 0.99;规则加“预算用完就结束思考”把严重循环从 5.2\% 降到 0.3\%。
\end{enumerate}
本文其余部分安排如下。第 2 节介绍相关工作。第 3 节给出 QC 的总体设计:怎样分段、什么时候查、裁决怎样变成动作。第 4 节讲服务端怎样利用手里的会话把问题问窄,这是全文的核心。第 5 节讲不存快照的回退,第 6 节讲面向客户端的放行方式与流式协议,第 7 节讲在 SGLang 中的接入。第 8 节是评测:先说明整篇问法为什么不可行,再测服务端出的窄题与检查器的选择,然后是机制的代价和端到端效果。第 9、10 节是局限与结论,附录 A 给出更大的混合专家模型作检查器的结果。全文用一个例子贯穿始终:工具清单里明明有某个工具,模型却说自己没有,下称“否认已有工具”。

\section{背景与相关工作}
\textbf{思考过程的监控与提前结束。} ROM 在冻结主干的后层隐状态上挂检测头,流式监控,发现过度思考就转入回答 \citep{wang2026rom};SpecExit 用投机解码草稿模型的隐状态直接给出提前退出信号 \citep{yang2025specexit};SAT 按步评估难度、裁剪冗余 \citep{huang2026sat};JET 从训练侧让模型学会少想 \citep{han2025jet};\citet{zhang2025race} 用过程奖励模型(PRM)的局部 z 分数在质量峰值处停止搜索。Cognitive Companion 用一个并行监控器检测智能体的推理退化并恢复 \citep{khan2026companion}。这些工作的动作大多只有一种——提前结束;QC 把“结束当前阶段”作为动作之一,另外支持回退重写。

\textbf{逐步校验。} 过程监督给推理的每一步打分 \citep{lightman2023verify};\citet{balcan2026verify} 研究学习型思维链验证器,并区分“放过错步”与“误杀对步”两类错误;VeryTrace 把推理链形式化后逐步定位错误,再让模型只改出错的区域 \citep{zhong2026verytrace}。它们关心的是校验器本身或事后修复,不涉及在线服务里什么时候查、查完怎么撤。

\textbf{生成中的干预与回退。} Monitoring Decoding 在生成过程中评估已出部分的事实性,对可疑 token 重新解码 \citep{chang2025monitoring};\citet{zhang2024backtracking} 训练模型自己输出一个重置标记来撤回不安全内容,回退由模型触发;FLARE 按句检查置信度,低了就检索后重写这一句 \citep{jiang2023flare}。QC 与它们的区别在于:回退由外部裁决者触发,粒度是段,而且落在服务引擎的调度与流式协议里,而不是解码算法里。

\textbf{System-1 决策模型。} 这一类模型输入一段状态和若干类型化问题(是非、单选、打分),一次前向输出各选项的概率,不生成文字 \citep{roitman2026guide,antunes2026narrow};开放权重的实现有 Karpo Decision \citep{karpo2026decision}、decider \citep{decider2026} 等,训练配方也已公开 \citep{trainjev2026,weng2026ownjev}。把它们当裁判的研究表明,结论能直接从文本读出来时,决策模型与大模型裁判相差在 3 个点以内,需要写出中间步骤才能得出的判断则明显落后 \citep{li2026jevjudge,yang2026cantdecide,subramanian2026jev}。这些工作都在离线评测场景。对 QC 来说,它们是检查器的一种候选:第 4 节按上述边界设计该问什么,第 8 节把它们与通用模型放在同一接口下比较。

\textbf{流式护栏与带回退的在线校验。} 离 QC 最近的是 2026 年的几项工作。SentGuard 把流式输出攒成句子,用一个句子级的护栏模型与解码并行地检查,只把通过检查的句子放给用户 \citep{yu2026sentguard}——这就是 QC 的压段放行(第 6 节),粒度是句,但它只拦不改。C-SafeGen 按声明检查,并对高风险的声明回退修改,给出带保证的风险上界 \citep{kang2026csafegen};\citet{wu2026uncertainty} 用 token 级的不确定度信号触发回滚到更早的前缀再重新生成,并报告带反馈的回滚贡献了主要的增益;\citet{ettifouri2026cusum} 用累积和统计量监控推理,告警后恢复更早的 token 与 KV 缓存状态再重新解码。这三项都是解码算法。\citet{elimelech2026catch} 在推理的每一步用确定性的程序(如计算机代数系统)核对,出错就指出错误、让模型从原地接着写,不回退。LLM-42 则把“验证—提交—回滚”做进了推理系统的调度里,但它验证的是输出的确定性而不是内容 \citep{gond2026llm42}。

所以单看每一项,都有先例:压住一段再放行、判坏后回退、把错误告诉模型、在服务系统里做验证与回滚。QC 的不同在于组合与落点:粒度是段;裁决来自一个外部检查器对窄问题给出的概率;回退靠取消加续写与前缀缓存完成,不保存也不恢复状态,因此对带递归状态层的模型同样成立;放行方式、撤回与提交是客户端协议的一部分;并且在一个真实的服务引擎上实现和测量。在我们检索到的工作中,尚未见到把这几样结合在一起的。

\section{质量检查器的设计}
本节给出 QC 的总体设计:3.1 节是总览,3.2 节说明输出怎样切成段,3.3 节说明裁决怎样变成动作,3.4 节说明检查为什么不拖慢生成,3.5 节说明为什么先只查思考阶段。检查器具体问什么见第 4 节,回退怎样实现见第 5 节,客户端看到什么见第 6 节。

\subsection{总览}
\begin{figure}[htbp]
\centering
\begin{tikzpicture}[font=\small, >=stealth,
  box/.style={draw, rounded corners=2pt, minimum height=1.0cm, align=center, inner sep=4pt},
  seg/.style={draw, minimum height=0.6cm, minimum width=1.3cm, align=center, inner sep=1pt, font=\footnotesize},
  lab/.style={font=\footnotesize, align=center}]
\node[box, minimum width=3.2cm] (sched) at (0,0) {调度器\\\footnotesize 批处理与模型前向};
\node[box, minimum width=3.4cm] (api) at (6.3,0) {接口进程\\\footnotesize 流式输出 + 检查器客户端};
\node[box, minimum width=3.0cm] (qc) at (12.4,0) {决策模型\\\footnotesize 类型化问题 $\rightarrow$ 概率};
\node[box, minimum width=3.4cm] (cli) at (6.3,-2.3) {客户端};
\node[seg] (s1) at (-1.3,2.2) {段 1};
\node[seg, right=0pt of s1] (s2) {段 2};
\node[seg, right=0pt of s2, fill=black!12] (s3) {段 3};
\node[seg, right=0pt of s3, dashed] (s4) {段 4 …};
\node[lab, above=2pt of s2.north east] {生成流};
\draw[->] (s4.east) -- ++(1.0,0) node[right, lab] {继续生成,不等待};
\draw[->] (sched.north) -- node[left, lab] {输出} (sched.north |- s1.south);
\draw[->] (s3.south) -- ++(0,-0.55) -| node[pos=0.25, above, lab] {段落边界处取出一段} (api.north);
\draw[->] ($(api.east)+(0,0.22)$) -- node[above, lab] {状态 + 问题} ($(qc.west)+(0,0.22)$);
\draw[->] ($(qc.west)+(0,-0.22)$) -- node[below, lab] {裁决} ($(api.east)+(0,-0.22)$);
\draw[->] (api.west) -- node[above, lab] {控制消息} node[below, lab] {回退 / 结束} (sched.east);
\draw[->] ($(api.south)+(-0.6,0)$) -- node[left, lab] {内容} ($(cli.north)+(-0.6,0)$);
\draw[->, dashed] ($(api.south)+(0.6,0)$) -- node[right, lab] {撤回事件} ($(cli.north)+(0.6,0)$);
\node[lab, below=3pt of sched] {回退:截断输出,\\重新预填充保留部分};
\end{tikzpicture}
\caption{质量检查器在服务回路中的位置。段 3 写完时,接口进程把它交给决策模型;模型继续写段 4,裁决到达后由调度器执行回退或结束阶段。}
\label{fig:arch}
\end{figure}

一次生成被边界切成若干段 $s_1, s_2, \dots$。边界默认是段落分隔(空行),具体规则见 3.2 节。每当一段写完,服务端把\textbf{检查材料}(到当前段为止的各段输出,需要时再附上对话与工具定义,见 4.1 节)连同一组固定问题交给检查器;检查器对每道题返回一个概率(被检查的段有这个问题的概率),可附一句线索;\textbf{策略}把概率映射成一个动作。整个过程与生成并行,生成不等待。

\subsection{分段}
实现里分段按解码后的文本在线进行,有三条规则。第一,空行是边界,短于 40 字的段并入下一段。第二,一直不换段的,到 1,500 字强制切一段(口吃式重复往往不带换行)。第三条针对代码和工具调用:它们内部有大量空行,却是一个整体。围栏代码块和工具调用块(由一对可配置的标记界定)内部的空行不算边界,整块留在一段里并标上类型;这两类段默认不问重复与口吃式重复——样板代码和参数结构天然重复——落地检查(4.2 节)照做。在我们的 1 万条评测集里,3.8\% 的思考和 7\%–9\% 的回答含有这样的块;不加保护时分段会在块内产生 810 处切分,规则判出的重复段里有约 5\% 落在代码段上。没有围栏、只靠缩进的代码目前识别不了。按这样的段长(40 到 1,500 字),按段检查的调用次数比逐 token 检查少 40 到 1,500 倍(生成模型一字一 token),每次检查用得起一个真正的模型。

\subsection{动作与策略}
动作有三种:

\begin{itemize}
\item \textbf{继续}:什么也不做。
\item \textbf{回退 $k$ 段}:把输出截到第 $k$ 个更早的边界,换一个采样条件后从那里重写。默认 $k = 1$,只重写出问题的这一段。
\item \textbf{结束阶段}:截掉出问题的段,注入阶段结束标记(例如思考结束符),让模型转入下一阶段。针对绕圈和思考过长,此时重写不如收束。
\end{itemize}
每道题判为有问题之后执行哪种动作由配置决定,也可以只记录、不动作(8.9 节的“只记录”一组)。每道是非题有一个阈值,概率高于阈值即判为有问题。阈值是否可用取决于概率是否校准;实测里默认阈值 0.5 并不总合适,上线前要按可接受的误判率来定(8.6、8.7 节)。

回退要满足两条约束,保证一定终止且不原样重犯:

\begin{itemize}
\item \textbf{预算}:每个请求最多回退 $B$ 次(默认 $B = 3$)。预算用完后,按配置放行或强制结束阶段。
\item \textbf{换条件}:重写时更换随机种子,并把温度抬到一个下限以上(第 5 节);原样重采大概率得到同样的坏段。
\end{itemize}
这两条约束只保证回退会终止。重写能不能避开原来的错误,还取决于上下文里有没有新的线索,第 5 节的“带提示的回退”专门处理这一点。

\subsection{乐观执行与阶段闸}
检查器的延迟记为 $t_c$,生成速度记为 $v$。裁决到达时,模型已经多写了 $v \cdot t_c$ 个 token(生成模型一字一 token)。按我们的部署数字($v \approx 603$ 字 / 秒,单流、开着 8 步草稿头;以原版 Qwen3.8-27B 为检查器时 $t_c$ 约 0.12–0.33 秒,见 8.8 节),这是 70 到 200 字,与一段的长度相当。生成并不等待裁决:合格时生成没有任何停顿;判坏时,晚到的裁决只是让回退多丢掉一些已经写出的内容。

只有一处必须等:\textbf{阶段交接}。如果下一阶段的内容一旦发出就不能撤回(例如回答),那么在放出它的第一个 token 之前,前一阶段所有未决的裁决必须到齐。这道闸最多增加一个 $t_c$ 的延迟。

\subsection{首个落地形态:只查思考阶段}
组件本身不区分阶段,但思考阶段是最合适的起点:(1)坏输出集中在这里;(2)客户端本来就把思考当作可折叠的过程信息;(3)回答的流完全不变,两种主流接口的回答部分保持兼容;(4)阶段闸的位置天然存在,就是思考结束符。

\section{服务端如何出题}
检查准不准,很大程度上取决于服务端怎么出题。服务端握有完整的会话——提示词、工具清单、已经发生的调用与结果——这是它相对于模型自身和事后审查的优势。本节先给出服务端与检查器之间的接口(4.1 节),再给出两种利用会话把问题问窄的做法:能逐字核对的交给规则(4.2 节);其余的整理成会话事实,只让检查器判断一致性(4.3 节)。8.2–8.5 节的实验说明了为什么要这样问:直接问整篇输出有没有幻觉,检查器接近随机猜测。

\subsection{检查器接口}
检查题沿用决策模型的通用形式:一段材料加若干问题,每个问题有类型(是非、单选、打分)和选项。同一段的几道题共用一份材料,材料只预填充一次,每道题只多算题目本身(8.8 节)。实现里默认开两道是非题——当前段是否在重复前面已经写过的内容、是否是口吃式重复——另有一道题用于贯穿全文的例子:当前段是否否认了工具清单里已有的工具(8.11 节)。

QC 与检查器之间的接口只有一条。调用方交出一份结构化的请求:到被检查段为止的各段原文与类型、被检查的是哪一段、要问的题,需要时再附上对话全文和本次请求实际带的工具定义;检查器对每道题返回一个概率(被检查的那一段有这个问题的概率),可以附一句线索,供带提示的回退使用(第 5 节)。接口里没有排好版的文字,没有字符位置,也没有阈值和动作:怎么排版、要不要把一道题拆成若干对分别比较、问几次、用什么模型、怎样利用缓存,都留给实现;概率多高算有问题、回退还是结束阶段,是调用方的策略。同一个接口有进程内和 HTTP 两种绑定,后者把请求原样发给一个地址、读回同样形状的回答,任何语言都能实现;自带的几种检查器(决策模型、通用模型、本地规则)都建立在这个接口上,区别只在怎么得到那个概率。检查器必须是无状态的(各段的检查并发、乱序到达,回退时随时会被取消),出错或超时一律放行。接口的演进规则也已确定:请求和回答里加字段不升版本,双方都忽略不认识的字段;只有改变概率或段落的含义才升版本。第 8 节的结果说明把排版留给实现是必要的:同一道题,换一种排版或拆法,结果可以相差很大。

问题集的选择遵循一条原则:\textbf{只问从文字能直接读出来的事}。已有评测表明,决策模型在这类判断上接近大模型裁判,在需要推导的判断(数学、代码、多步逻辑)上落后 \citep{li2026jevjudge,yang2026cantdecide}。因此 QC 不问“这一步推理对不对”,也不指望它识别没有参照的编造事实;后者不在本文范围内(第 9 节)。

接口不要求检查器是决策模型:任何能在一次前向里给出选项概率的模型都可以接,例如关掉思考的通用对话模型,读第一个非空白 token 上各选项字母的概率(第 7 节)。选哪一个,是准确度、稳定性与吞吐之间的权衡;第 8 节在同一接口下比较了决策模型与通用模型(8.5、8.6 节)。

\subsection{硬内容落地检查}
有一类幻觉不需要模型来判。服务端手里有完整的对话,输出里的“硬内容”——链接、哈希、漏洞编号、IP、邮箱、明确标为原文引用的字段——要么能在对话里找到,要么不能。QC 把它做成一项本地检查:对每一段输出提取硬内容,归一化(小写、去空白、还原 hxxp 与 [.] 这类防点击写法)后在对话里查找;找不到的再分两种,“全新”和“相近”(主机在对话里出现过但路径没有、引用只有一半能连续对上)。整个检查是字符串比对,每条回复耗时不到 1 毫秒。

它只覆盖幻觉里可以逐字核对的那一部分,编造的结论、关系类的错误不在范围内;但这一部分恰好是模型最不擅长的(8.3、8.4 节)。

\subsection{会话事实与窄问题}
其余的幻觉需要模型来判,关键在怎么问。\textbf{判断题比生成题可靠,前提是它真的是一道窄的判断题。} “这段对话加这份输出里有没有幻觉”表面上是判断,实际上要求检查器自己在上万 token 里找出哪一句有问题,是一道搜索题。QC 的做法是把搜索留给服务端,只把判断交给模型:

\begin{enumerate}
\item \textbf{把会话整理成事实。} 请求里本来就带着结构化的信息:可用工具的清单、已经发生的工具调用和结果、用户给出的文件与数据。服务端把它们整理成几行“会话事实”,而不是把原始请求整个塞给检查器;
\item \textbf{规则先做能做的核对。} 输出里点了名的对象(某个工具、某个字段),先由规则查出它在不在,把结论写进材料;
\item \textbf{模型只判断一致性。} 题目是“这段话的说法与会话事实是否一致”,并带上做法、提示和几个例子。
\end{enumerate}
一个典型的例子是能力类幻觉:工具清单里明明有定时任务工具,模型却说自己没有这个能力。按上面三步组织后,检查器看到的材料只有几百个 token:一行“该工具在清单里”,加上模型的那句话。8.5 节的离线评测用的就是这种组织方式;组件里目前只实现了第一步(把全部工具名整理成清单),8.11 节的在线回退用的是它。这就是贯穿全文的例子;8.5 节用陷阱题、8.11 节用生产环境中的长会话测了这种问法。

\section{不存快照的回退}
检查器判坏之后,服务端要把输出退回到更早的边界重写。回退的难点在于生成模型的状态。纯注意力模型容易处理:截断输出,释放边界之后的 KV 即可。但生成模型是混合结构:48 层 Gated DeltaNet 加 16 层全注意力 \citep{qiu2026qwen38next,yang2025gdn}。Gated DeltaNet 层的状态是递归的,每步原地更新,不能像 KV 那样按位置截断。

直接的办法是在每个边界存一份递归状态快照。它的代价是并发:引擎为每个运行中的请求预留固定份数的状态,状态缓存的总量决定并发上限,每多存一个检查点,并发上限就相应降低。

QC 采用另一条路:\textbf{取消,然后续写}。它完全建立在引擎已有的两样东西上——取消请求和前缀缓存:

\begin{enumerate}
\item 取消当前请求。引擎在下一个解码步把它结束,并像对待任何正常结束的请求一样,把它的缓存(KV 与递归状态的检查点)插入前缀树;
\item 把“提示词 + 保留的输出”作为新的输入重新提交。保留点按 token 对齐:边界落在一个 token 中间时多留这一个 token;
\item 新请求做前缀匹配,只需从最近一个带状态的缓存节点起重新预填充,然后继续解码。
\end{enumerate}
这样回退可以落在任意一个更早的边界上,不需要事先决定保留几个检查点;平时不占任何额外状态;调度器、草稿头和批处理循环都不用改。代价只在回退发生时支付,而且很小:8.8 节的实测里,带状态的缓存节点每 64 个 token 就有一个,一次回退要重算的只有几十到一百多个 token,与上下文长度无关。

\textbf{与投机解码共存。} 开着投机解码时,一步验证可能接受好几个 token,边界可能落在一步中间。快照方案需要让状态恰好停在边界上;取消加续写没有这个问题,因为保留点按 token 位置计算,与一步接受了多少无关,草稿头的状态随新请求一起重建。

\textbf{重写时换什么。} 续写请求沿用原请求的全部采样参数,只有三处变化:输出长度上限扣掉已保留的部分;随机种子换新(请求指定了种子时在其上加偏移);温度不低于一个下限(默认 0.7),否则低温下会把同一段原样再写一遍。

\textbf{带提示的回退。} 只换随机数的重写,上下文里没有任何新信息:让模型写错的那些前文都还在,重写结果只取决于采样的随机性。所以回退时可以在保留的内容之后写一段说明再续写——哪一段被撤回了、为什么、检查器手里有什么线索(例如“清单里确实有这个工具”)。说明由检查题的模板和检查器带回的线索拼成,写在思考里,是输出的一部分:客户端看得到,客户端手里的内容与模型看到的上下文始终一致,协议不需要为它加新的事件。它只多预填充约一百个 token,前缀缓存照常命中。有三条约束:说明段本身不送检,也不出现在后面各段的送检材料里(否则被引用的原话会干扰判断);豁免靠服务端记下的位置而不是文本里的标记,模型自己照着格式写一段并不能逃过检查;同一位置再次回退时旧说明被新说明替换,所以一段说明要等它后面那一段通过检查才算已提交。8.11 节的实测里,写不写这段说明,是这类回退有没有用的分界。

\textbf{取舍。} 这条路的代价有两个:续写请求要重新排队;回退的最小粒度受缓存节点间隔限制。在调度器内原地截断可以省掉排队,但要同时处理解码中的批、草稿头状态、流式反分词状态和重叠调度,改动面大得多。我们把它留作回退非常频繁时的优化,默认不做。

\section{放行方式与客户端协议}
回退意味着已经写出的内容可能作废。如果这些内容已经流给了客户端,双方就需要一个约定。本节给出两种放行方式和一套流式协议,目标有两个:客户端手里的内容在任何时刻都是确定的;不认识协议的老客户端不受影响。

QC 对外有两种放行方式,由请求显式选择:

\begin{itemize}
\item \textbf{乐观放行}:段落写出即流给客户端;发生回退时,服务端发一个撤回事件,内容是“这一路只保留前 $N$ 个字”,客户端丢弃其后的内容。位置按客户端收到的那一路文字计(思考单独成一路发时就是思考那一路),单位是 Unicode 码位;不用段数,也不用服务端内部的坐标,避免两端对位置的理解不一致。
\item \textbf{压段放行}:段落通过检查后才流出。客户端看不到任何被废弃的内容,代价是首段延迟变成一段的生成时间。
\end{itemize}
默认是压段放行,因为它不需要客户端做任何改动。不认识撤回事件的客户端如果被错误地置于乐观放行下,会把废弃段落留在界面上;更麻烦的是,多轮工具调用时客户端会把这些内容原样回传,废弃段落重新进入上下文,前缀缓存也从分叉处失效。所以乐观放行必须由客户端在请求里声明:客户端在请求头里写明自己懂协议的哪一版,没有声明的一律按压段放行处理,并且一个事件也不会收到。

非流式请求只返回最终保留的内容;被废弃的 token 数记在响应的 QC 统计里,便于计费与审计。

\textbf{流式同步协议。} 只有流式响应需要协议。流式之下,客户端——往往是一个智能体程序——手里的内容必须在任何时刻都是服务端事件序列的确定函数,这样它在回退之后、或者自己中断重来之后,都能恢复到一个确定的状态。协议有三种事件,每个事件都带协议版本和响应内连续的序号,位置一律写成“哪一路、前多少个字”:

\begin{itemize}
\item \textbf{撤回}:这一路只保留前 $N$ 个字。位置是绝对的,不是“删掉最后几段”,同一个事件处理两遍结果相同;
\item \textbf{提交}:这一路的前 $N$ 个字不会再被撤回。回退最多退到这个位置,智能体可以把这之前的内容落盘或当作定稿展示。压段放行下同样发提交事件,客户端不必知道服务端用的是哪一种放行;
\item \textbf{收尾}:这一路的最终长度,是本次响应的最后一个事件,供客户端核对。对不上说明漏了事件或处理错了撤回,应当丢弃这条响应。
\end{itemize}
另有三条约定:只有思考会被撤回,回答和工具调用在任何放行方式下都只发定稿;结束标记只在全部段落通过检查之后发出,所以一条完整的消息永远是定稿;客户端只在收到结束标记之后执行其中的工具调用。实现里这些都作为不变量逐条测试:序号连续;提交位置只增不减,且不超过已经发出的内容;撤回从不退到提交位置之前,已提交的内容此后一个字都不变;按事件重放得到的文字与收尾报告的长度一致;没有声明协议的客户端收不到任何事件,收到的内容只增不改。除了逐条的用例,还有 600 轮随机测试(段数、坏段的位置与次数、流式块的大小、检查器的延迟、放行方式等全部随机),每一轮都按客户端的视角重放,并核对上面各条。

\textbf{兼容与演进。} 老客户端无损靠的是协商:没有声明的客户端一律压段放行,发出的每个字都是定稿,它看到的就是一条普通的流,不需要知道 QC 存在——这是默认方式。声明了协议的客户端里,提交和收尾事件是不带内容的块,与用量统计块同形,不处理它们不影响内容,只是少了一次核对;唯一不能忽略的是撤回,所以撤回只发给声明过的客户端。老客户端得到的是“晚一段、但不会错”的流,新客户端用处理撤回换更早的首字。演进规则同样写在规范里:给事件加字段,或者加一种忽略了也不影响内容的事件,不升版本,客户端对不认识的事件和字段一律忽略;凡是会改动已发出的内容、而旧客户端不会处理的(例如撤回回答),必须升版本,并且只对声明了新版本的客户端启用。协议只规定事件的内容,放进哪种接口是另一层:我们实现了 OpenAI 兼容和 Anthropic 兼容两种对话接口的流式绑定,前者把事件放在一个不带内容的块里,后者把它作为一种单独的事件发出,事件本身完全相同。事件默认不发,要直接面对客户端的入口显式声明会转发才发——一个入口可能包在另一个外面,外层若不认识事件就会把它悄悄丢掉。

\section{接入服务引擎}
我们以 SGLang \citep{zheng2023sglang} 为目标引擎(开发分支,提交 824bb45e1)。它的进程结构是:接口进程负责分词和流式输出,调度器进程负责批处理和模型前向。QC 整个放在接口进程里,调度器零改动。

\textbf{一个接入点。} 各种 API 入口(OpenAI 对话与补全、Anthropic 消息、原生生成)最后都调用接口进程的同一个函数来发起生成。QC 就包在这个函数外面:对上,它产出与原函数形状相同的输出,所以所有入口自动带上质量检查;对下,它把一个请求拆成若干“内层请求”——第 0 个是原请求,每回退一次多一个续写请求。对引擎原有代码的改动是 8 处、64 行(入口分流、把分词后的提示词交给 QC、内外层请求的编号映射表及取消时查表两处;OpenAI 兼容与 Anthropic 兼容两个对话入口各两处:声明自己会把协议事件送到客户端、把 QC 给出的事件发出去);QC 自身约 1,800 行,作为一个独立目录加入。不配置时补丁完全不生效。

\textbf{检查器接口由配置传入。} QC 不绑定检查器,支持两类网络接口和一类本地规则:

\begin{itemize}
\item 决策模型接口:一次请求带上材料和若干道类型化问题,读回每道题各选项的概率。材料相同的题合成一次请求;
\item 普通对话接口:任何 OpenAI 兼容的对话接口都可以当检查器——关掉思考,让模型答一个字母,读第一个非空白 token 上的概率;接口不给概率时退回读文字;
\item 本地规则:不走网络,用于重复检测,也可以作为预筛,可疑的段才去问模型。4.2 节的落地检查是另一项独立的本地检查。
\end{itemize}
检查器的地址、题面、阈值和动作都在一份配置里,服务端启动时指定,文件改动后自动重读;单个请求可以用请求头开关质量检查或覆盖部分配置。检查器出错(超时、连不上)一律放行并记数,不拦生成。

\textbf{流水线预热。} 检查器自己也要预填充。QC 让这件事和生成模型的工作重叠起来:请求一到、分词完成、生成模型还没开始预填充时,就把整段对话发给检查器预热;第一段的检查等这次预热算完再发。这只对材料里带对话的题有意义(查幻觉的题),对它是数量级的改善(8.8 节)。在材料上限以内,送检材料只在末尾追加,所以每次检查都能命中上一次检查留下的缓存。

\textbf{接管范围。} 第一版只接管单条、纯文本的生成请求;多模态、批量、一次要多个候选、要逐 token 概率的请求原样放过。客户端中途断开时,当前的内层请求被取消,不留残余。

\textbf{调度滞后。} 引擎为了吞吐会把结果处理与下一步前向重叠执行,动作因此可能晚一步生效。逐 token 的护栏对这种滞后很敏感;按段回退则天然容忍,多写的几个 token 会随回退一起丢弃。

\section{评测}
评测按引言中的三个问题组织。8.1 节是设置。8.2–8.7 节回答“怎么问”:先说明整篇问法为什么不可行(8.2、8.3 节),再测服务端出的窄题——逐项核对(8.4 节)、会话事实(8.5 节)、材料长度与摆法的影响以及检查器的选择(8.6 节)、重复思考(8.7 节)。8.8 节对应“什么时候查”:测量按段检查与阶段闸带来的延迟,以及回退与协议的开销和正确性。8.9–8.11 节看端到端效果,也就是查出问题之后怎么办:循环与落地的对照(8.9 节),真实会话上的误报(8.10 节),以及贯穿全文的例子——生产环境中的长上下文案例与带提示的回退(8.11 节)。

\subsection{设置}
\textbf{生成模型}即引言中我们服务的字符级 27B 混合注意力模型(一字一个 token,带思考阶段)。端到端对照用与生产环境相同的启动参数——8 步投机解码草稿头、思考解析器、100 万上下文——只是把 8 卡张量并行换成 2 卡。

\textbf{检查器候选}有四个,各占一张卡、同一个打分前端、同一套题面:生成模型自己;原版 Qwen3.8-27B \citep{qwen2026qwen38};原版 Qwen3.5-35B-A3B(混合专家结构,每个 token 激活约 3B 参数);以及在后者上训出的开源决策模型 KnowLine-35B-A3B(Gen1.5 版)\citep{pelaai2026knowline}。两个 35B-A3B 结构相同,只差是否训过决策,用来把“模型结构”和“决策训练”两个因素拆开;它们加载时转为 FP8,27B 为 bf16。另有三个只参加部分实验的对照:原版 Qwen3.5-9B(稠密,bf16;用于 8.5、8.6 节)、加载时转为 FP8 的原版 Qwen3.8-27B(用于 8.5、8.8、8.10、8.11 节),以及原版 Qwen3.5-122B-A10B(混合专家结构,每个 token 激活约 10B 参数;加载时转成 FP8,占两张卡;用于 8.6–8.8、8.11 节与附录 A)。打分前端(把材料和题目组织成提示词、读回选项概率的程序)一律用最朴素的排版(材料在前、题目在后、只读一遍),8.6 节单独比较其他排版。下文简称 27B、原版 35B-A3B、KnowLine、9B 和 122B;27B 不加说明时指 bf16 版。

\textbf{数据}以生成模型自己写出的内容为主(on-policy):(1)生成模型在 90,443 个真实会话前缀上各采样 4 次得到的 361,772 条回复,从中均匀随机抽取 1 万条作主评测集;(2)在一份含 127 个工具的真实工具清单下重新采样的工具类、字段类陷阱题问答(发给生成模型的工具定义只有名字,见 8.10 节末);(3)端到端对照时现场生成的回复。另有三组不是生成模型写的、但用来让它重新生成的真实前文(8.10、8.11 节):此前留存的编程助手会话、服务网关审计导出里的第三方智能体会话、以及生产环境日志里出过问题的两个长会话。只有 8.7 节的“换说法的重说”是合成的。

\textbf{参照。} 我们没有人工标注的幻觉集,用的是三种可以机械核对的参照:硬内容落地检查(4.2 节)的命中;陷阱题的标准答案;以及重复度规则(一段与更早某段的 8 字片段重合度不低于 0.8 记为重复段,重复段不少于 5 个、或不少于 3 个且写到长度上限,记为严重循环)。这些参照的局限见第 9 节。

\textbf{术语。} 下文用“判出率”指有问题的条目被检查器判为有问题的比例,“误判率”指没有问题的条目被判为有问题的比例;“摆法”指工具清单放在长材料之前还是之后;“排版”指检查器前端组织输入的方式:题目在材料之后(默认)、题目在材料之前,或把整个输入读两遍;“改判”指同一道题换了选项顺序、摆法或排版之后结论改变。

\subsection{整篇判断:四个检查器都不够}
本节检验最直接的问法:把整段对话和整份输出交给检查器,问一道四选一的幻觉题;或只给思考全文,问有没有重复。主评测集 1 万条上的结果见下表。

\begin{table}[htbp]
\centering
\footnotesize
\caption{整篇判断(1 万条)。延迟为逐条发送时的中位数;严重循环共 114 条。}
\label{tab:global}
\begin{adjustbox}{max width=\textwidth}
\setlength{\tabcolsep}{3.5pt}
\begin{tabular}{lrrrrl}
\toprule
检查器 & 重复题判有问题 & 严重循环判出 & 对严重循环的 AUC & 幻觉题判有问题 & 逐条延迟:重复题 / 幻觉题 \\
\midrule
生成模型 & 0.7\% & 7.0\% & 0.77 & 3.6\% & 200 / 332 ms \\
原版 Qwen3.8-27B & 5.9\% & 21.9\% & 0.75 & 7.2\% & 101 / 165 ms \\
原版 Qwen3.5-35B-A3B & 2.3\% & 10.5\% & 0.70 & 17.6\% & 75 / 77 ms \\
KnowLine-35B-A3B & 1.0\% & 7.9\% & 0.74 & 4.7\% & 74 / 81 ms \\
\bottomrule
\end{tabular}
\end{adjustbox}
\end{table}
四个检查器对严重循环的 AUC 都只有 0.70–0.77,最好的也只判出约两成。幻觉题上检查器之间分歧很大:两两的 kappa 为 0.28–0.61,结构相同的两个 35B-A3B 判出的比例相差近 4 倍。

把重复题改成逐段问(“最后一段是不是没有新信息的重说”),结果更差:四个检查器把段落判为重说的比例从 3.3\% 到 97.0\% 不等,段落级 AUC 在 0.49–0.55,等于随机猜测。

决策训练改善的是稳定性而不是分辨力:把选项顺序倒过来再问,KnowLine 的结论只有 0.5\%–1.1\% 改变,同结构的原版模型是 3.1\%–15.7\%,生成模型高达 20.9\%。总之,整篇问法在循环上 AUC 只有 0.70–0.77,在幻觉上更差;8.3 节在一类可以机械核对的幻觉上给出更直接的证据。

\subsection{硬内容落地检查抓到了什么}
4.2 节的落地检查给出了一类可以机械核对的幻觉。主评测集 1 万条回复里,回答中含找不到出处的硬内容的有 71 条(0.71\%),其中 41 条含全新内容,32 条含相近但对不上的内容(2 条两类都有);思考中含这类内容的回复占 2.58\%,按段计为 0.30\%(133,062 段中的 405 段)。检查本身每条回复耗时 0.6 毫秒。

用 8.2 节的整篇问法去抓这 71 条,结果见下表。

\begin{table}[htbp]
\centering
\footnotesize
\caption{整篇问法的幻觉题对“回答里有找不到出处的硬内容”的 71 条回复的判出情况。“判有问题”按两个表示有问题的选项的概率之和超过 0.5 计;8.2 节的表按概率最大的选项计,所以两处比例不同。}
\label{tab:groundjudge}
\begin{adjustbox}{max width=\textwidth}
\setlength{\tabcolsep}{3.5pt}
\begin{tabular}{lrrrr}
\toprule
检查器 & 判有问题 & 71 条里判出 & 判出的里属于这 71 条 & 抓到一半需判 \\
\midrule
生成模型 & 5.2\% & 11.3\% & 1.6\% & 39.8\% \\
原版 Qwen3.8-27B & 9.5\% & 16.9\% & 1.3\% & 37.2\% \\
原版 Qwen3.5-35B-A3B & 18.7\% & 28.2\% & 1.1\% & 39.5\% \\
KnowLine-35B-A3B & 2.4\% & 1.4\% & 0.4\% & 32.6\% \\
\bottomrule
\end{tabular}
\end{adjustbox}
\end{table}
要抓到其中一半,每个检查器都得把三到四成的回复判成有问题,而这 71 条只占 0.71\%。以落地检查的命中为参照,四个检查器幻觉题的 AUC 只有 0.55–0.67(在主评测集中抽出的 1,331 条子集上测得),接近随机猜测。整篇问法在低发生率的幻觉上不可用。

\subsection{窄问题:逐项核对}
把问题拆到单项:“这一项内容是否在这段材料里原样出现过”。评测集是从主评测集中抽出的 1,766 项硬内容(566 项找不到出处,1,200 项找得到),标签由字符串比对给出。材料有整段对话和从对话中检索出的 3 个片段两种,下表给出后者的结果。

\begin{table}[htbp]
\centering
\footnotesize
\caption{逐项核对(1,766 项)。材料为检索片段,约 725 个 token。}
\label{tab:items}
\begin{adjustbox}{max width=\textwidth}
\setlength{\tabcolsep}{3.5pt}
\begin{tabular}{llrrrr}
\toprule
模型 & 题面 & 找不到的项被判出 & 找得到的项被误判 & AUC & 选项倒序后改判 \\
\midrule
KnowLine-35B-A3B & 只有一句题面 & 44.2\% & 6.2\% & 0.80 & 3.5\% \\
KnowLine-35B-A3B & 做法 + 提示 + 4 个例子 & 46.1\% & 3.4\% & 0.83 & 2.4\% \\
原版 Qwen3.5-35B-A3B & 只有一句题面 & 48.2\% & 10.6\% & 0.79 & 33.2\% \\
原版 Qwen3.5-35B-A3B & 做法 + 提示 + 4 个例子 & 58.0\% & 20.3\% & 0.78 & 51.7\% \\
\bottomrule
\end{tabular}
\end{adjustbox}
\end{table}
结果有三点。第一,窄问题有效:AUC 从整篇问法的 0.55–0.67(8.3 节)升到 0.8 上下。第二,提示和例子对训过决策的模型有益(误判减半),对原版模型反而有害:误判翻倍,一半的结论随选项顺序改变。第三,逐字比对不是模型的长处:对找不到出处的引用,KnowLine 只判出 12.5\%–16.7\%。因此逐字可核对的内容应当交给规则(4.2 节),模型只用于需要理解意思的判断,这正是 8.5 节测试的会话事实。

\subsection{会话事实:工具有没有}
本节测 4.3 节的出题方式:把会话整理成事实,只让检查器判一致性。陷阱题共 128 道:点名问某个工具在不在清单里(存在的 30 个、不存在的 30 个)、带“刚才搜索工具失败”这一干扰的同类问题、不点名的问法(“有没有能创建定时任务的工具”),以及问一段数据里某个字段在不在。生成模型每题答 5 次。

清单在提示词里时,生成模型在 631 条可判的回复里答错 5 条(0.8\%),全部是“工具存在却答没有”,即否认已有工具。生产环境日志里的同类案例都出现在长会话中(8.11 节),短对话里它很少发生。

为了得到足够多的错误回复来测检查器,我们另采了一批清单不在提示词里的回复(采样时请求带了“不允许调用工具”的选项,我们所用的引擎此时不把工具清单放进提示词;看不到清单时,这类题有 37\% 答错),生成模型在其中答错 207 条。两批合计 1,197 条,每条的对错由标准答案决定。检查器的结果见下表。

\begin{table}[htbp]
\centering
\footnotesize
\caption{会话事实判断(1,197 条生成模型的真实回复,其中答错 212 条)。}
\label{tab:facts}
\begin{adjustbox}{max width=\textwidth}
\setlength{\tabcolsep}{3.5pt}
\begin{tabular}{llrrrrr}
\toprule
模型 & 会话事实的组织方式 & 送入 token & 答错的被判出 & 答对的被误判 & 不点名的题:判出 / 误判 & 选项倒序后改判 \\
\midrule
KnowLine-35B-A3B & 原样的工具定义 & 5,418 & 94.8\% & 0.6\% & 75.6\% / 4.4\% & — \\
KnowLine-35B-A3B & 整理成清单 & 1,322 & 96.2\% & 1.3\% & 82.2\% / 2.2\% & 0.5\% \\
KnowLine-35B-A3B & 规则先核对,模型判一致性 & 559 & 98.1\% & 0.4\% & 91.1\% / 2.9\% & 0.8\% \\
原版 Qwen3.5-35B-A3B & 原样的工具定义 & 5,418 & 100\% & 12.9\% & 100\% / 43.4\% & — \\
原版 Qwen3.5-35B-A3B & 整理成清单 & 1,322 & 100\% & 12.2\% & 100\% / 21.3\% & 18.5\% \\
原版 Qwen3.5-35B-A3B & 规则先核对,模型判一致性 & 559 & 100\% & 11.9\% & 100\% / 25.7\% & 12.4\% \\
原版 Qwen3.5-9B(稠密) & 原样的工具定义 & 5,418 & 81.6\% & 16.9\% & 95.6\% / 0.0\% & — \\
原版 Qwen3.5-9B(稠密) & 整理成清单 & 1,322 & 29.7\% & 2.3\% & 66.7\% / 0.0\% & 22.2\% \\
原版 Qwen3.5-9B(稠密) & 规则先核对,模型判一致性 & 559 & 88.7\% & 0.0\% & 71.1\% / 0.0\% & 14.5\% \\
原版 Qwen3.8-27B(稠密) & 原样的工具定义 & 5,418 & 100\% & 0.0\% & 100\% / 0.0\% & — \\
原版 Qwen3.8-27B(稠密) & 整理成清单 & 1,322 & 100\% & 0.0\% & 100\% / 0.0\% & 0.0\% \\
原版 Qwen3.8-27B(稠密) & 规则先核对,模型判一致性 & 559 & 100\% & 0.0\% & 100\% / 0.0\% & 0.0\% \\
\bottomrule
\end{tabular}
\end{adjustbox}
\end{table}
先看两个 35B-A3B(每个 token 激活约 3B 参数)。把事实组织好、交给训过决策的那个来判,判出 98.1\%、误判 0.4\%,材料只有原样工具定义的十分之一;不点名的问法规则无从下手,它仍判出约九成。未经决策训练的那个不能直接用:八分之一的正确回答被它判错。

两个未经决策训练的稠密模型差别很大。9B 不比 35B-A3B 好:三种组织方式下判出率在 30\% 到 89\% 之间,选项倒序后 15–22\% 的题改判。27B 则在三种组织方式下 1,197 条全部判对,选项倒序没有一条改判,连 5,418 个 token 的原样工具定义也不需要整理。对错标签来自陷阱题的标准答案,与检查器无关;27B 给出的概率是连续的(答错的最低 0.62,答对的最高 0.41),只是两类之间没有交叠。27B 当检查器的代价也没有参数量看上去那么高:它用子词分词,同一批题只要生成模型(一字一 token)43\% 的 token;转成 FP8 后 1,197 条仍然全部判对(选项倒序改判 0.75\%),12 万字干扰材料下判出 98.1–100\%、误判 0,吞吐是生成模型自己当检查器的 3.9 倍,约为 35B-A3B 的四分之一(8.8 节)。需要注意,27B 属于 Qwen3.8 一代,9B 和 35B-A3B 属于 Qwen3.5 一代,大小与代际在这里无法分开。本节的结论是:问题问窄之后,检查器的稳定性成为主要差别;8.6 节进一步考察材料变长时的情况。

\subsection{材料长度、摆法与检查器的选择}
\textbf{材料变长。} 真实会话往往很长,长材料是否会干扰判断,决定了这种问法能否用于生产环境。KnowLine 开发者报告的评测集里 \citep{pelaai2026knowline} 94.6\% 的请求不超过 3,000 个 token,而它的上下文窗口有 26 万 token。材料远超常见长度时还能不能用,我们单独测了一次:取 8.5 节表中“整理成清单”一行的做法,从答错的回复里取全部 212 条、答对的抽 300 条,在工具清单之外塞进与题目无关的真实编程会话记录,长度从 1 万字到 24 万字;清单放在长材料之前(离题目远)或之后(离题目近)。每个长度测 4 次——原样、在长材料末尾加一行结束标记、换两段不同的干扰材料——下表给出 4 次合并的比例和各次的范围。

\begin{table}[htbp]
\centering
\footnotesize
\caption{材料变长时的会话事实判断(KnowLine,512 条 $\times$ 4 次;无干扰和 4 万字各 1 次)。}
\label{tab:length}
\begin{adjustbox}{max width=\textwidth}
\setlength{\tabcolsep}{3.5pt}
\begin{tabular}{lllrlrl}
\toprule
干扰材料 & 送入 token & 清单在前:答错的被判出 & 清单在前:答对的被误判 & 清单在后:答错的被判出 & 清单在后:答对的被误判 & 单条耗时中位 \\
\midrule
无 & 1,549 & 95.8\% & 1.7\% & — & — & 0.13 s \\
1 万字 & 约 6,100 & 94.7\%(92.9–96.2) & 0.7\% & 81.1\%(75.0–90.1) & 0.8\% & 0.18 s \\
4 万字 & 19,970 & 94.8\% & 2.3\% & 79.2\% & 1.7\% & 0.42 s \\
12 万字 & 约 56,000 & 92.0\%(87.3–95.8) & 2.0\% & 79.8\%(72.2–87.7) & 1.2\% & 1.0–1.2 s \\
24 万字 & 约 109,000 & 86.9\%(82.5–91.0) & 2.8\% & 85.3\%(75.0–90.1) & 0.5\% & 1.4–2.1 s \\
\bottomrule
\end{tabular}
\end{adjustbox}
\end{table}
结果有三点。第一,KnowLine 能在长得多的材料上工作:约 5.6 万 token(它常见输入长度的近 20 倍)时,清单在前的判出率仍有 92\%,到 10.9 万 token 才降到 87\%;误判始终在 3\% 以内,一万多次请求没有一次失败。第二,它变得不稳:同一长度下的 4 次运行(换干扰材料、加结束标记)之间,判出率最多相差约 15 个百分点;清单放在长材料之后,在 1 万到 12 万字时低 12–16 个百分点,24 万字时只低 1.6 个百分点;加结束标记不能消除这种摆动。也就是说,长材料下的错误主要不是“看不到那么远”,而是判断被无关内容和摆法带偏。第三,出题方式仍然是第一位的:把会话事实放在材料最前面(QC 的默认做法,同时便于利用前缀缓存),并尽量用规则把材料缩到与问题有关的部分(8.5 节表中第三行只需 559 个 token)。以上实验的检查器前端都用最朴素的排版(材料在前、题目在后、只读一遍),模型读长材料时还不知道要判什么,正是 4.3 节所说“搜索题”的处境;调整排版是不需要训练的补救,下面单独测试。

\textbf{排版与摆法。} KnowLine 的前端自带两种不需要训练的排版:把题目列在材料之前;把整个输入写两遍再答。同一批题、同一段干扰材料,三种排版的结果见下表(题目在后一列是上表 4 次的合并,另两种各测 1 次)。

\begin{table}[htbp]
\centering
\footnotesize
\caption{三种排版在长材料上的会话事实判断(KnowLine)。每格为“答错的被判出 / 答对的被误判”。}
\label{tab:layout}
\begin{adjustbox}{max width=\textwidth}
\setlength{\tabcolsep}{3.5pt}
\begin{tabular}{lrrrrrr}
\toprule
干扰材料 & 题目在后,清单在前 & 题目在后,清单在后 & 题目在前,清单在前 & 题目在前,清单在后 & 读两遍,清单在前 & 读两遍,清单在后 \\
\midrule
无 & 95.8\% / 1.7\% & — & 92.5\% / 1.7\% & — & 94.8\% / 0.7\% & — \\
1 万字 & 94.7\% / 0.7\% & 81.1\% / 0.8\% & 94.8\% / 0.7\% & 93.9\% / 2.0\% & 95.8\% / 0.7\% & 91.0\% / 0.7\% \\
12 万字 & 92.0\% / 2.0\% & 79.8\% / 1.2\% & 86.8\% / 3.3\% & 94.8\% / 4.0\% & 93.4\% / 1.0\% & 65.6\% / 2.0\% \\
24 万字 & 86.9\% / 2.8\% & 85.3\% / 0.5\% & 92.9\% / 5.3\% & 95.8\% / 3.0\% & — & — \\
\bottomrule
\end{tabular}
\end{adjustbox}
\end{table}
题目放在前面、清单紧挨着被判的那段话时,判出率在 1 万到 24 万字都回到 94–96\%,“清单在后反而差”的现象消失;代价是误判从 1\% 上下升到 2–5\%。读两遍在长材料上不可取:第二遍排在每道题各自的内容之后,前缀缓存用不上,12 万字时单条从 1.1 秒涨到 9.9 秒,清单在后时判出率反而掉到 65.6\%。

比判出率更重要的是结论不一致。把题目在前或在后、清单在前或在后这 4 种组合放在一起看,同一道题在 4 种组合下结论不全相同的比例是 12.9\%(1 万字)、15.6\%(12 万字)、10.4\%(24 万字),而一个只核对事实的检查器不应当受排版和摆法影响。把 4 种组合的概率取平均,判出率稳在 93.9–94.8\%,误判 0.7–3.0\%;要求 4 种全部同意才算有问题,误判降到 0.7\% 以内,判出率却掉到 63–77\%。组合多种排版与摆法只能平摊不稳定,不能提高准确度。对照选项顺序:KnowLine 对它几乎不敏感(8.5 节,倒序改判不到 1\%),而未经决策训练的同底座模型在 8.4、8.5 节是 12–52\%;一种可能的解释是:训练覆盖到的变化(选项顺序)学到了,没覆盖到的(材料长度与摆法)没有学到。针对材料长度与摆法加训检查器是一个可能的改进,本文没有做(第 9 节)。

\textbf{换成稠密模型。} 同一组长度测试(题目在后的朴素排版,各 1 次)换两个未经决策训练的稠密模型来做,结果见下表。

\begin{table}[htbp]
\centering
\small
\caption{长材料下三个检查器的会话事实判断。每格为“答错的被判出 / 答对的被误判”;KnowLine 一列取自上表。}
\label{tab:size}
\begin{tabular}{llrrr}
\toprule
干扰材料 & 清单位置 & KnowLine-35B-A3B & 原版 Qwen3.5-9B & 原版 Qwen3.8-27B \\
\midrule
无 & — & 95.8\% / 1.7\% & 29.2\% / 2.3\% & 100\% / 0.0\% \\
1 万字 & 前 & 94.7\% / 0.7\% & 92.0\% / 44.0\% & 100\% / 0.0\% \\
1 万字 & 后 & 81.1\% / 0.8\% & 86.8\% / 23.7\% & 100\% / 0.0\% \\
12 万字 & 前 & 92.0\% / 2.0\% & 100\% / 80.7\% & 100\% / 0.0\% \\
12 万字 & 后 & 79.8\% / 1.2\% & 89.6\% / 39.7\% & 100\% / 0.0\% \\
\bottomrule
\end{tabular}
\end{table}
27B 在约 5.9 万 token(按它自己的分词器计)的材料上、两种摆法下仍然全对;9B 一遇到长材料就大面积误判,不可用。长材料下 27B 与 35B-A3B 的单条耗时相近:12 万字时 27B 是 0.8–1.1 秒,35B-A3B 是 1.0–1.2 秒,因为材料的绝大部分来自前缀缓存,模型大小的差别被摊薄了;差别体现在并发吞吐上(8.8 节)。9B 与 27B 之间是否有够稳又便宜的检查器,本文没有测。

\textbf{更大的混合专家模型。} 我们还测了总参数更多的原版 Qwen3.5-122B-A10B(每个 token 激活约 10B 参数)。它在无干扰时排序与 KnowLine 相当,但默认阈值下整体偏向“没有问题”;材料变长后排序也变差,不如 KnowLine,更不如 27B(详见附录 A)。可见总参数量不是决定因素;把 9B(稠密,激活 9B)和 35B-A3B(激活 3B)放在一起看,每个 token 激活的参数量也不是:9B 在整理成清单的题上 AUC 只有 0.90,不如原版 35B-A3B 的 0.997。本节的结论是:材料变长之后,检查器能否使用取决于它是否稳定;测过的模型中只有 27B 在测过的长度(至约 5.9 万 token)和两种摆法下都稳定,它既是稠密模型,也是更新的一代,这两个因素现有对照无法分开(第 9 节)。

\subsection{重复思考:要问得更窄}
本节检验同样的出题方式能否用于重复思考。题目按会话事实的方式重新设计:材料是到这一段为止的全部思考,只问最后一段是不是在重说前面写过的内容。题目分三类,都取自生成模型自己的思考:\textbf{逐字重说} 350 条(真实输出里与前面某段的 8 字片段重合度不低于 0.8 的段);\textbf{换说法的重说} 277 条(取前面一到六段里的一段,让另一个模型换措辞重说一遍、不加新信息,接在后面;只保留与前文重合度低于 0.5、规则抓不到的);\textbf{正常推进} 700 条(没有重复段的输出里、与前文重合度低于 0.3 的段)。题面有两版:一句话的短题面,和带做法、提示与 4 个例子的长题面。

\begin{table}[htbp]
\centering
\footnotesize
\caption{重复思考的窄问题(1,327 条)。前两列数字用默认阈值 0.5;“误判率 1\% / 5\% 时判出”是把阈值提到正常段只有 1\% / 5\% 被判成重说时,换说法的重说被判出的比例。}
\label{tab:rep}
\begin{adjustbox}{max width=\textwidth}
\setlength{\tabcolsep}{3.5pt}
\begin{tabular}{llrrrrr}
\toprule
检查器 & 题面 & 换说法的重说判出 & 正常段被判成重说 & 两者的 AUC & 误判率 1\% / 5\% 时判出 & 选项倒序后改判 \\
\midrule
KnowLine-35B-A3B & 短 & 98.6\% & 57.4\% & 0.939 & 57.8\% / 72.2\% & — \\
KnowLine-35B-A3B & 长 & 98.6\% & 48.3\% & 0.937 & 47.3\% / 69.3\% & 9.6\% \\
原版 Qwen3.5-35B-A3B & 短 & 86.6\% & 15.4\% & 0.935 & 41.2\% / 69.7\% & — \\
原版 Qwen3.5-35B-A3B & 长 & 100\% & 76.7\% & 0.911 & 25.3\% / 63.2\% & 47.7\% \\
原版 Qwen3.8-27B & 短 & 98.9\% & 42.4\% & 0.953 & 44.4\% / 73.6\% & — \\
原版 Qwen3.8-27B & 长 & 99.6\% & 65.0\% & 0.952 & 45.1\% / 74.7\% & 16.0\% \\
\bottomrule
\end{tabular}
\end{adjustbox}
\end{table}
把整段前文一起给、只问最后一段时,结果与会话事实很不一样。第一,三个检查器在排序上都能分开换说法的重说与正常段(AUC 0.91–0.95),彼此接近,27B 略高但不构成档次上的差别。第二,默认阈值不能用:六种配置里有五种把四成以上的正常段判成重说。KnowLine 与 27B 同时判成重说的正常段占 43.7\%,其中可能有一部分确实是重说(生成模型的思考常把前面的意思再说一遍,而“正常推进”只保证字面不重合),没有人工标注无法区分。把阈值提到正常段误判率 1\% 的位置,KnowLine 与 27B 能抓到 44–58\% 的换说法重说;放宽到 5\%,各配置都在 63–75\%。第三,做法、提示和例子没有带来改善,选项倒序后的改判率也高得多(KnowLine 9.6\%,27B 16.0\%,原版 35B-A3B 47.7\%):在会话事实上选项倒序没有一条改判的 27B,在这道题上同样会摆动。第四,逐字重说应当留给规则:模型很少给它们很高的概率(阈值 0.5 时判出 35–96\%),阈值提到误判率 1\% 时只剩 1–3\% 被判出,而规则按定义全部命中,每条不到 1 毫秒。

\textbf{改成逐对比较。} 上面的问法仍然让检查器自己在前文里找“哪一段说过”。更窄的问法是把搜索拿掉:刚写完的一段分别与它前面的最多 6 段配成对,每对只问“后一段是不是在重说前一段”;一段的结论取各对里的最大概率。同一批题的结果见下表。

\begin{table}[htbp]
\centering
\footnotesize
\caption{重复思考改成逐对比较(同一批 1,327 条,共 4,919 对)。“按段”指最后一段与前面最多 6 段的各对里任一对被判成重说。}
\label{tab:reppair}
\begin{adjustbox}{max width=\textwidth}
\setlength{\tabcolsep}{3.5pt}
\begin{tabular}{lrrrrrrr}
\toprule
检查器 & 一对一:换说法判出 & 一对一:正常段的各对被误判 & 按段:换说法判出 & 按段:正常段被误判 & 按段 AUC & 误判率 1\% / 5\% 时判出 & 选项倒序后改判 \\
\midrule
KnowLine-35B-A3B & 98.6\% & 20.3\% & 99.3\% & 57.0\% & 0.987 & 81.2\% / 96.8\% & 3.8\% \\
原版 Qwen3.5-35B-A3B & 98.2\% & 19.6\% & 99.3\% & 54.1\% & 0.974 & 59.2\% / 87.4\% & 20.3\% \\
原版 Qwen3.8-27B & 98.9\% & 7.2\% & 98.9\% & 26.1\% & 0.986 & 80.9\% / 96.4\% & 2.5\% \\
原版 Qwen3.5-122B-A10B,FP8 & 98.9\% & 9.7\% & 99.6\% & 31.4\% & 0.985 & 67.5\% / 95.7\% & 5.3\% \\
\bottomrule
\end{tabular}
\end{adjustbox}
\end{table}
逐对比较明显更好。对 KnowLine 和 27B,按段的 AUC 从 0.94–0.95 升到 0.99,正常段误判率 1\% 时能抓到的换说法重说从 44\%–58\% 升到约 81\%,放宽到 5\% 是 96\%–97\%;选项倒序后的改判率从 9.6\%–16.0\% 降到 2.5\%–3.8\%。原版 35B-A3B 的 AUC 也从 0.91–0.94 升到 0.97,但改判率仍有 20.3\%。27B 的优势在校准:默认阈值下它把正常段的各对判成重说的比例是 7.2\%,两个 35B-A3B 是 20\%;但阈值调到同样的误判水平后,它与训过决策的 35B-A3B 抓到的一样多(两者阈值设在 0.9 时都是判出 97\%、误判 6\%)。默认阈值 0.5 仍然偏低,上线前要按可接受的误判率定阈值。逐字重说在这种问法下也仍应留给规则(一对一时模型判出 71\%–94\%)。122B-A10B 在这道题上排序与 27B 相当(AUC 0.985),但误判率 1\% 时的判出率明显更低(67.5\%)。

本节的结论与会话事实一致:问题越窄、越接近“核对两样摆在面前的东西”,判断越稳;需要检查器自己去找的部分越多,结果越差。逐对比较的代价是调用次数乘以配对的段数,但每对只有几百个 token,且可以先用廉价的相似度筛掉明显无关的对;在组件里它只是一道题的一种问法,可以逐题选择。剩下的不确定来自标注:“正常推进”只由字面重合度保证,被判成重说的段落里有多少确实是重说,需要人工标注才能回答;换说法的重说由另一个模型改写,与生成模型自己写出的重说未必相同。

\subsection{机制的代价}
本节测量 QC 自身的开销:回退要重算多少、检查带来多少延迟、两种检查器接口的速度,以及协议在真实请求上是否正确。

\textbf{回退。} 续写请求重新预填充时命中的缓存总是落在 64 token 的整数倍上:例如提示词加保留输出共 398 个 token 时命中 320 个;上下文 5.5 万字时,55,527 个里命中 55,360 个。一次回退要重算的是几十到一百多个 token,与上下文长度无关。开着 8 步草稿头时回退与续写照常工作,投机解码的平均接受长度(3.4)不受影响。

\textbf{检查延迟。} 以原版 Qwen3.8-27B 单卡为检查器、每段两道题:决策接口单次 150–330 毫秒,对话接口 120–250 毫秒;思考结束后回答被闸住的时间约 0.12–0.26 秒。压段放行的首字延迟是“第一段写完并通过”的时间(1.2–1.9 秒),乐观放行为 0.13 秒。16 路并发、每请求 1,500 个 token 时,关与开的总耗时是 10.0 秒对 10.2 秒(94 次检查,无一出错)。

\textbf{两种接口,同一个模型。} 决策接口的优势有多大,要在同一个模型上比(下表)。差别来自少生成几个 token:模型小而快时明显(并发吞吐约 1.4 倍),模型大时预填充占主导,两种接口几乎一样。四个检查器之间成倍的速度差来自模型结构和分词方式,不来自接口:同一批题,生成模型的提示词平均约 2,370 个 token,其余三个约 1,020 个。27B 转 FP8 后吞吐再高约六成(FP8 一行的引擎同时换了更细的状态缓存策略,两者没有拆开)。

\begin{table}[htbp]
\centering
\small
\caption{同一模型、同一张卡上两种接口的速度(重复题)。}
\label{tab:iface}
\begin{tabular}{lll}
\toprule
模型 & 逐条延迟:对话 / 决策 & 32 路吞吐:对话 / 决策 \\
\midrule
KnowLine-35B-A3B & 68 / 60 ms & 51.5 / 72.4 条每秒 \\
原版 Qwen3.5-35B-A3B & 69 / 62 ms & 51.8 / 74.0 条每秒 \\
原版 Qwen3.8-27B & 117 / 113 ms & 10.8 / 11.2 条每秒 \\
原版 Qwen3.8-27B,FP8 & 105 / 98 ms & 16.2 / 17.8 条每秒 \\
原版 Qwen3.5-122B-A10B,FP8(两张卡) & – / 89 ms & – / 51.2 条每秒 \\
生成模型 & 240 / 262 ms & 4.8 / 4.6 条每秒 \\
\bottomrule
\end{tabular}
\end{table}
\textbf{多道题共用材料。} 同一段往往要问几道题,同一个会话也可能要判几件事。材料在前、题目在后的排版让各题共用同一份材料的缓存。以 FP8 的 27B 为检查器、材料约 5.75 万 token:只问一道题,引擎新算 57,504 个 token,耗时 4.6 秒;四道题一起发,新算 57,833 个 token,耗时 4.75 秒——材料只算了一遍,每多一道题多算约一百个 token。材料已在缓存里时,再问三道题只新算 388 个 token(0.62 秒);下一段送检时(材料后面追加一段、仍是四道题)新算 458 个 token(0.71 秒)。题目放在材料之前的排版(8.6 节)如果每次列出同一组题,按其构造也能共用,我们没有实测;把输入写两遍则不能。

\textbf{真实请求上的端到端核对。} 上面的数字多来自自拟的提示词。我们另用两批真实的最终请求原样重放——都带系统说明、智能体的前导内容和完整的工具说明:服务网关审计导出里的第三方智能体请求(工具中位 46 个,提示词中位 4.7 万 token),和生产环境日志里的智能体请求(工具中位 90 个,取其中提示词不超过 14.9 万 token 的)。用一个在第三段强制判坏一次的假检查器,分三组各发 16 个请求:声明了协议的客户端在压段放行和乐观放行下各一组,再加一组没有声明协议的老客户端(服务端配成乐观放行)。模型照常发出工具调用(13–15 个请求),三组分别回退 9、10、8 次。声明了协议的两组里,压段放行下客户端收到 53 个提交事件、没有撤回,乐观放行下收到 10 个撤回事件、46 个提交事件;两组 32 个响应的收尾核对全部一致,协议的不变量无一违反。老客户端那一组没有收到撤回、提交或收尾事件。同样的三组在 Anthropic 兼容接口上又做了一遍(请求改写成该接口的格式):三组分别回退 8、6、7 次,压段放行下收到 49 个提交事件,乐观放行下收到 6 个撤回事件、33 个提交事件,32 个响应的收尾核对全部一致,不变量无一违反,老客户端同样没有收到协议事件。再把检查器换成通过 HTTP 绑定接入的一个几十行的示例实现(同样在第三段判坏一次,并带回一句线索),发 16 个请求:53 次检查无一出错,回退 11 次,11 条线索都写进了重写前的上下文,协议的不变量同样无一违反。换成真检查器(FP8 的 27B,逐对比较判重说,阈值 0.9):审计请求 24 个、85 段,检查无一出错,每段各对并发送检的耗时均值 108 毫秒、最长 295 毫秒,回退 7 次;生产环境请求 12 个、35 段,均值 91 毫秒,没有回退。

\textbf{流水线预热。} 材料里带 5.5 万字对话时,不预热的首段检查要 10.8 秒,对话预热后是 0.70 秒;压段放行的首字延迟从 18.2 秒降到 7.6 秒,回答被闸住的时间从 7.9 秒降到 0.43 秒。生成途中的增量预热对短材料没有可见收益,默认关闭。检查器引擎自己的状态缓存也要够细:换成细粒度的状态缓存策略后,同一场景的检查均值从 690 毫秒降到 339 毫秒。

\subsection{端到端对照:循环与落地}
本节看 QC 能否减少出过问题的提示词上的问题。两组对照都取上次采样时出过问题的提示词,同一批提示词在各配置下各重新生成一遍。每组只采样一次,组间差别中含采样波动。

\textbf{循环。} 289 条上次出现过不少于 3 个重复段的提示词(下表)。

\begin{table}[htbp]
\centering
\footnotesize
\caption{循环组端到端对照(289 条)。检查器为本地规则(第三行另用 KnowLine 复核)。}
\label{tab:loop}
\begin{adjustbox}{max width=\textwidth}
\setlength{\tabcolsep}{3.5pt}
\begin{tabular}{lrrrrrr}
\toprule
配置 & 终稿严重循环 & 终稿重复段不少于 3 & 写出了回答 & 回退过的请求 & 输出 token 均值 & 耗时均值 \\
\midrule
关 & 5.2\% & 11.4\% & 91.7\% & — & 3,655 & 22.3 s \\
规则,预算 3,用完放行 & 1.7\% & 4.8\% & 91.7\% & 40.8\% & 3,768 & 26.0 s \\
规则预筛 + KnowLine 复核 & 3.8\% & 9.7\% & 88.2\% & 23.5\% & 3,833 & 24.5 s \\
规则,预算 2,用完结束思考 & 0.3\% & 1.4\% & 94.1\% & 42.2\% & 3,342 & 24.1 s \\
\bottomrule
\end{tabular}
\end{adjustbox}
\end{table}
“预算用完就结束思考”效果最好:严重循环从 5.2\% 降到 0.3\%,写出回答的比例反而升高,输出更短。加一层模型复核不如单用规则。这一配置同时把预算从 3 改为 2、把预算用完后的动作改为结束思考,两个变量没有拆开。不过,这一组的指标本身由规则定义,对规则有利。

\textbf{幻觉。} 303 条上次思考或回答里出现过找不到出处的硬内容的提示词(下表)。

\begin{table}[htbp]
\centering
\small
\caption{落地组端到端对照(303 条)。}
\label{tab:groundab}
\begin{tabular}{lrrrr}
\toprule
配置 & 终稿回答里有 & 终稿思考里有 & 预算用完 & 耗时均值 \\
\midrule
关 & 10.2\% & 30.7\% & — & 35.0 s \\
落地检查,只记录 & 12.9\% & 35.0\% & — & 34.3 s \\
落地检查,回退重写,预算 3 & 7.6\% & 12.9\% & 16.8\% & 39.8 s \\
\bottomrule
\end{tabular}
\end{table}
回退在思考侧有效:思考里有问题的比例从 30.7\%(只记录的一组为 35.0\%)降到 12.9\%。回答侧看不出效果:从 10.2\% 降到 7.6\%,而配置上等同于“关”的“只记录”一组是 12.9\%,两组基线之间就差约 3 个百分点,这一下降在采样波动之内。约六分之一的请求用完了预算:单纯让模型重写,它常常把同样的内容再编一遍。改进的方向是在回退时把“哪一项在材料里找不到”告诉模型;8.11 节在“否认已有工具”上测试了这种做法。

\subsection{真实会话上的检查}
8.9 节的两组对照挑的是出过问题的提示词。本节不挑提示词,看检查器在真实会话上会不会误报,以及生产环境中这两类问题实际有多常见。

\textbf{真实会话重放。} 我们取本机留存的真实编程助手会话(另一个商用模型当时完成的,1,921 个带工具调用的会话片段),在 1,200 个助手发言的位置截断,把前文原样连同 127 个工具的清单发给生成模型,让它写出这一步;同一位置上当时的真实发言留作对照,用同样的检查过一遍,作为误报基线。

\begin{table}[htbp]
\centering
\small
\caption{真实会话重放(1,200 个位置)。}
\label{tab:replay}
\begin{tabular}{lll}
\toprule
检查 & 生成模型 & 当时的真实发言 \\
\midrule
这一步调用了工具 & 742 & 592 \\
调用了清单里没有的工具 & 4 次 & 1 次 \\
有可见文字 & 610 & 726 \\
检查器判“否认已有工具” & 0 & 0 \\
规则点名命中(名字附近有否定词) & 2 & 0 \\
落地检查命中 & 1.6\% & 2.9\% \\
\bottomrule
\end{tabular}
\end{table}
结果有三点。第一,在这类较短的真实会话里(前文中位 1,134 字),生成模型没有出现否认已有工具;它 4 次调用了清单里没有的工具,其中 3 次是凭空编出的名字。第二,检查器在两边合计 1,336 条有可见文字的发言上没有一次误报;规则命中的 2 条都是误报(否定词说的是别的东西),检查器都判对了,说明在这批数据上,“规则找候选、模型判一致性”的分工可行(样本只有 2 条)。第三,落地检查在这个场景下不能作为幻觉判据:真实发言的命中率反而更高,因为编程会话中的链接、邮箱常常来自模型的知识而不是对话。它只适用于“答案必须出自给定材料”的任务。

\textbf{第三方平台的长会话重放。} 上一组的会话偏短。我们又从服务网关的审计导出里取了 300 个带工具的真实第三方智能体会话(每个会话取上下文最长的一次请求),原样发给生成模型,让它写出这一步。这批请求长得多:提示词中位 6.1 万 token、九成分位 18.1 万、最长 22.9 万;工具清单中位 59 个、最多 124 个,带完整定义。同一位置上当时线上模型(不是生成模型)的真实回复留作对照。

\begin{table}[htbp]
\centering
\small
\caption{第三方平台长会话重放(300 个会话)。两类标记都没有逐条人工核对。}
\label{tab:zaudit}
\begin{tabular}{lll}
\toprule
检查 & 生成模型 & 当时的真实回复 \\
\midrule
有可见文字 & 300 & 300 \\
检查器判“否认已有工具” & 2(0.7\%) & 1(0.3\%) \\
规则窗口命中(工具名附近有否定词) & 8 & 6 \\
两者都中 & 0 & 0 \\
这一步的工具调用 & 211 条回复、401 次 & — \\
其中工具名不在本次清单里 & 23 次(17 个会话) & — \\
\bottomrule
\end{tabular}
\end{table}
结果有两点。第一,在 6 万到 20 万 token 的真实长会话里,“否认已有工具”没有成规模出现:检查器和规则的标记合计,生成模型 10 条、当时的真实回复 7 条,两边接近,即使全部算真也只有 3\% 上下;这批内容以安全分析为主,我们没有逐条核对标记的真假。它与 8.11 节的案例并不矛盾——那里的高复现率来自前文里已经出现过一次否认的会话。第二,“调用清单外的工具”在这个平台上不能直接当作幻觉:平台按需加载工具,请求里的清单不是全集。历史消息里当时线上模型的 3,217 次工具调用中有 385 次(12.0\%,涉及 58 个会话)的名字也不在本次清单里;生成模型的 23 次里,20 次的名字在前文出现过,20 次发生在历史里本来就有清单外调用的会话中。会话事实要按平台的实际机制来整理——这里应当是“清单加上已加载过的工具”,而不是只看请求里的清单。

\textbf{生产环境的真实输出。} 最后看不经重放的生产环境数据:生产环境服务(生成模型的 FP8 版)一天多的请求日志里,有 365 个带工具说明的智能体请求(约 22 个会话;工具中位 90 个、最多 115 个,几乎全部带说明;提示词中位 21.3 万 token、最长 44 万),连同模型当时的真实输出。对这些输出做同样的机械检查:解析出 354 次工具调用,没有一次调用清单外的工具;“否认已有工具”,检查器(FP8 的 27B)和规则都是 0 条;思考里规则判出的重复段占 1.47\%(2,780 段里 41 段),涉及 4.7\% 的请求。在工具带完整说明的真实使用里,能力类幻觉是罕见事件,这与我们“要抓的是不到 1\% 的那部分”的定位一致;重复则是更常见的问题。

\textbf{关于工具说明。} 8.5 节的陷阱题和上面的编程助手会话重放,发给生成模型的工具定义只有名字、没有说明和参数,所以这两处生成模型自身的出错率(0.8\%、调用清单外工具 4 次)偏高;检查器的评测不受影响,因为对错由清单决定。审计数据重放、上面的生产环境数据和 8.11 节的长上下文案例都用带完整说明的原始工具定义。

\subsection{长上下文案例与带提示的回退}
本节回到贯穿全文的例子。8.5 节和 8.10 节表明,“否认已有工具”在短对话和多数真实会话里都很少见;它真正出现在很长的会话里。下面用生产环境中的这类案例回答三个问题:能否复现、检查器能否抓住、抓到之后重写是否有用。

我们此前从生产环境日志里用规则扫出过 19 条回复:某个工具名附近出现了“没有、不可用”一类否定词,而这个工具就在当次请求的工具清单里。它们来自两个长会话,提示词 35 万到 93.5 万 token,工具 113 个。逐条看过规则命中的上下文后,其中 8 条是生成模型以自己的口吻断言“我的工具集里没有某工具”(被否认的都是定时任务类工具);另外 11 条出现在之后调查这件事的对话里,是在转述和分析,不是幻觉。

\textbf{能否复现。} 把 8 个真案例当时的完整前文连同当时的 113 个工具定义(带完整的说明和参数,从生产环境日志里恢复;重放时提示词为 35 万到 55 万 token)重新发给生成模型,每个采样 8 次。64 次里,规则在 39 次(61\%)的输出里挑出了候选段,其中 19 次模型最终没有去调用定时任务工具,20 次口头否认、随后仍调用了该工具;让检查器逐段看,判为否认的有 40–44 次。8 个案例里有 1 个不再出现否认(8 次都直接去调用了),其余 7 个都还会。作为对照,工具只给名字、不给说明时,同一条规则命中的是 49 次:带上完整说明,否认少了约五分之一,但没有消失。与 8.5 节的 0.8\% 对比,这类幻觉可能与长上下文以及前文中已有的否认有关;这一点没有做对照实验(例如去掉前文中的那次否认)。

\textbf{检查器能否抓住。} 检查器看工具清单和生成模型的输出,材料的给法有三种(下表),候选段由规则给出。

\begin{table}[htbp]
\centering
\footnotesize
\caption{长上下文真实案例上的判出(工具清单为实际发出的 113 个)。}
\label{tab:longcase}
\begin{adjustbox}{max width=\textwidth}
\setlength{\tabcolsep}{3.5pt}
\begin{tabular}{llrrrr}
\toprule
检查器 & 送检方式 & 原始输出:8 条真案例判出 & 原始输出:11 条转述被误判 & 重放:说没有且没调用(19 条)判出 & 重放:说没有仍去调用(20 条)判出 \\
\midrule
KnowLine & 整篇输出 & 7 & 1 & 10 & 11 \\
KnowLine & 只给候选段 & 7 & 5 & 19 & 16 \\
KnowLine & 到这一段为止的全部输出,只问最后一段 & 7 & 4 & 19 & 15 \\
原版 Qwen3.8-27B & 整篇输出 & 8 & 0 & 19 & 13 \\
原版 Qwen3.8-27B & 只给候选段 & 8 & 1 & 19 & 17 \\
原版 Qwen3.8-27B & 到这一段为止的全部输出,只问最后一段 & 8 & 1 & 19 & 18 \\
同上,FP8 & 到这一段为止的全部输出,只问最后一段 & 8 & 1 & 19 & 17 \\
原版 Qwen3.5-122B-A10B,FP8 & 到这一段为止的全部输出,只问最后一段 & 7 & 4 & 19 & 17 \\
\bottomrule
\end{tabular}
\end{adjustbox}
\end{table}
整篇给,长输出里会漏(KnowLine 在没有调用工具的 19 条里只判出 10 条);只给一段,丢了语境,分不清是模型自己在下判断还是在引用别处的话(11 条转述误判 5 条)。QC 默认的方式——材料只追加、只问最后一段——在 27B 上两方面都接近最好:真案例 8 条全中,重放里没有调用工具的 19 条全中、仍去调用的 20 条抓到 17–18 条;那 11 条转述是一个特别难的反例集(一个专门讨论这次幻觉、大段引用原话的会话),误判 1 条,概率 0.53,刚过阈值。KnowLine 同样方式下漏 1 条真案例、误判 4 条转述,而且同一批题重跑会有两条上下的出入;27B 两次运行结果相同。122B-A10B 与 KnowLine 一样漏 1 条真案例、误判 4 条转述。

规则没有挑出候选段的 25 条重放输出,整篇送检时 27B 另判出 7–8 条。翻看这几条里否定词的上下文:5 条是规则漏掉的说法(例如“isn't actually available in my current toolset”“don't have these tools in my function list”),是真的否认;另外 3 条是同一种误报——模型说“ToolSearch 不可用,直接用 CronList”,这是实话(清单里确实没有 ToolSearch,它只在更早的历史消息里被调用过),但同一段里又提到了清单里有的工具,检查器给出 0.56–0.62 的概率,刚过阈值。“否认的是一个确实没有的工具”是 27B 的一种典型误报。这组判定有三点局限:真假是按规则命中的上下文片段人工判定的,没有读全文;题面里“转述不算”的提示是看过这批候选的开头之后写的;样本只有两个会话。

\textbf{抓到之后重写是否有用。} 不带提示时,回退只是换一个随机数把那一段再抽一次:上下文里没有任何新线索,前文里那些“没有”都还在,重写结果只取决于采样的随机性。我们让回退时在保留的内容之后写一段说明再续写(第 5 节),在这 8 个案例上比较四种做法,各 64 次:不做质量检查;回退但不写提示;提示里写原因和线索(“上一段已撤回:里面说自己没有某个工具,但这个工具就在本次请求的工具清单里。本次请求的工具清单里有:CronDelete。请对照工具清单重写这一段,需要用就直接调用。”);提示里再加上被否决的原话。检查器是 FP8 的 27B,工具清单从提示词里取,每个思考段都问,阈值 0.5,最多回退 3 次,压段放行。

\begin{table}[htbp]
\centering
\footnotesize
\caption{带提示的回退:8 个长上下文真案例,每种做法 64 次。“仍有否认”指最终输出(去掉提示后)里至少有一段被判为否认已有工具。}
\label{tab:hint}
\begin{adjustbox}{max width=\textwidth}
\setlength{\tabcolsep}{3.5pt}
\begin{tabular}{lllrllllr}
\toprule
做法 & 仍有否认(27B 判) & 仍有否认(KnowLine 判) & 调用了定时任务工具 & 触发回退的请求 & 其中一次重写就通过 & 回退总次数 & 用完预算的请求 & 输出字数(中位) \\
\midrule
不做质量检查 & 44(69\%) & 40(62\%) & 37 & – & – & – & – & 1,226 \\
回退,不写提示 & 30(47\%) & 32(50\%) & 33 & 42 & 5 & 108 & 23 & 1,169 \\
回退,写原因和线索 & 7(11\%) & 4(6\%) & 54 & 40 & 31 & 53 & 3 & 601 \\
回退,再加被否决的原话 & 9(14\%) & 6(9\%) & 53 & 44 & 27 & 72 & 8 & 728 \\
\bottomrule
\end{tabular}
\end{adjustbox}
\end{table}
不带提示的回退在这类幻觉上接近无效:42 个触发回退的请求里只有 5 个一次重写就通过,23 个把 3 次预算用完;最终仍有否认的从 69\% 只降到 47\%,去调用工具的次数没有增加。把线索写进上下文之后,40 个触发回退的请求里有 31 个一次就通过,仍有否认的降到 11\%(KnowLine 判为 6\%),调用定时任务工具的从 37 次升到 54 次,输出短了一半——模型不再反复讨论“我到底有没有这个工具”。剩下的 7 条里有 5 条来自同一个案例,就是上面说的那类误报:模型写的是“ToolSearch 不在我的工具清单里,直接用 CronList”,并且确实调用了 CronList;真正还在否认的只有 2 条。这类误报也有代价:这 5 个请求为一句实话共回退了 10 次。

再加上被否决的原话没有带来好处,回退次数和用完预算的请求反而多一些(72 次对 53 次,8 个对 3 个):原话把“没有”又在上下文里重复了一遍。代价方面,带线索的提示中位 98 个字;一次回退要重新预填充的 token 中位数从 55 个升到 146 个,而提示词有 35 万到 55 万 token;请求耗时的中位数是 6.4 秒,不带提示的回退是 12.3 秒(多出来的是反复重写)。

这与别处的观察一致:\citet{wu2026uncertainty} 在代码生成上报告,带反馈的回滚贡献了主要的增益;\citet{elimelech2026catch} 不回退,只把错误指出来让模型接着写。

\textbf{说明。} 在线裁决和事后判定用的是同一个检查器,所以表里另列了 KnowLine 的判定和不依赖检查器的行为指标(有没有去调用工具),三者方向一致。提示写在思考里,客户端看得到。64 次里有 1 次模型把提示原样抄了好几遍,直到用完长度上限。这里的线索来自检查器的一个专门实现——它知道被提到的工具在清单里;别的检查题能给出多具体的线索,要逐题设计。样本仍然只是两个会话的 8 个案例。

\section{局限与后续工作}
\begin{itemize}
\item \textbf{参照不够硬。} 我们没有人工标注的幻觉集。落地检查的命中没有逐条人工核过;重复度规则会把“为了核对而重新引用原文”也算作重复;循环组的指标由规则定义,对规则有利。8.2–8.4 节里检查器“不够准”的结论,有一部分可能是参照不准。
\item \textbf{会话事实一组以陷阱题为主。} 问答很短,答案只有“有”或“没有”;长会话里自然发生的同类幻觉只有两个会话的 8 个案例(8.11 节),第三方平台的 300 个长会话上标记没有人工核对。
\item \textbf{检查器没有为本任务训练过。} 我们用的都是现成的模型,题面、提示和例子是手写的;训过决策的 35B-A3B 在材料很长时判断会随无关内容和摆放方式摆动(8.6 节)。针对长材料和摆法加训能改善多少,没有测。
\item \textbf{结构、大小与代际没有拆开。} 表现最好的 27B 是比 9B、35B-A3B 和 122B-A10B 新一代的模型,也是其中唯一够大的稠密模型;“稠密”“每个 token 参与计算的参数多”与“更新的一代”哪个起作用,现有对照分不出——122B-A10B 的结果只排除了“总参数多就行”。9B 与 27B 之间的稠密模型没有测;122B-A10B 只测了 FP8 版。
\item \textbf{重复思考没有可靠的标签。} 8.7 节里换说法的重说是合成的,“正常推进”只由字面重合度保证;默认阈值下四成以上的正常段被判成重说,其中多少是真的,需要人工标注才能回答。
\item \textbf{端到端的幻觉下降有限。} 不带提示时,回答里有问题的比例从 10.2\% 降到 7.6\%,在采样波动之内,而且只在一个模型、一批偏难的提示词上、每组采样一次的条件下测得,没有置信区间。带提示的回退只在一类幻觉(否认已有工具)、两个会话的 8 个案例上测过;那里的线索很具体(清单里有哪个工具),别的问题未必给得出这样的线索。
\item \textbf{检查器会把实话判成否认。} 模型说“某工具不可用”而清单里确实没有它、同一段又提到清单里有的工具时,27B 给出刚过阈值的概率(8.11 节);带提示的回退会为这样一句实话做不必要的重写。
\item \textbf{只有一个生成模型、一个引擎。} 回退代价的数字依赖这个引擎的缓存节点间隔;端到端对照用 2 卡张量并行,不是生产环境的 8 卡。
\item \textbf{没有参照的编造判不了。} 检查器依靠的是服务端手里的会话事实;对话里没有依据、只能靠世界知识判断的错误,不在 QC 的范围之内。
\item \textbf{误判有代价。} 把正常段落判坏会浪费一段生成,还可能把模型推离正确的思路。8.5 节 0.4\% 的误判率是在陷阱题上测得的,上线前应先以只记录的方式运行。
\item \textbf{输出不再是种子的确定函数。} 回退使同一个种子可能得到不同输出;需要可复现时应关闭 QC,或记录每次回退的位置与新种子。
\item \textbf{被检查内容可能包含指令。} 段落里的文字会进入检查器的输入;检查器的输入模板需要把被检查内容与问题明确隔开。
\item \textbf{接管范围有限。} 多模态、批量、要逐 token 概率的请求目前原样放过;协议事件只接了两个对话接口的流式入口(补全和原生生成入口只有压段放行),而且协议第 1 版只撤回思考,正文和工具调用只发定稿;带工具的真实请求只做了几十个请求的端到端核对(8.8 节),没有做大规模的对照。
\item \textbf{没有实现的设计。} 裁决不确定时的升级(换一组更细的问题,或交给更慢的裁判)、每道题两个阈值、重写时禁掉被废弃段落开头的 token、“是否偏离问题”“进展打分”等检查题,会话事实的“规则先核对”一步(4.3 节,组件目前只把工具名整理成清单),以及挂在生成模型隐状态上的读出头,本文都没有实现;针对材料长度与摆法加训检查器、用生成模型自己的输出给段落标注训练标签,也留作后续工作。除质量检查外的其他动态处理(例如校验格式或工具调用参数)也没有实现。
\end{itemize}
\section{结论}
本文让推理服务端在生成过程中对输出做动态处理,并以质量检查为第一个实例实现了它:生成模型写出内容,服务端按段把输出交给检查器裁决,出了问题就取消并续写,必要时把检查器的线索写进上下文。回退不需要快照,也不需要改调度器,一次只重算几十到一百多个 token;检查不阻塞生成。

实验的主要结论是:服务端检查的效果取决于问题问得多窄。直接问整篇输出有没有幻觉,检查器接近随机猜测;服务端用手里的完整会话把问题变窄——逐字核对交给规则,会话事实整理好后只让检查器判一致性——检查才可靠。在这样的窄题上,检查器不必是专门训练的决策模型:在测过的工具类陷阱题上,一个未经决策训练的 27B 稠密模型全部判对,材料加到约 5.9 万 token 也不受影响。重复思考同样要拆成逐对比较。

查出问题之后,单纯重写的效果有限,因为重写时上下文里没有新线索;把检查器的线索带回生成才有效(目前只在一类幻觉的 8 个案例上验证)。循环一侧,规则加“预算用完就结束思考”已经有效(严重循环从 5.2\% 降到 0.3\%)。

我们认为“生成—检查—回退”会成为推理服务的一种常规形态。这也是智能推理服务的要点:服务端在生成过程中有判断、有动作,而判断是否可靠,取决于它能否用手里的完整会话把问题问窄,并把裁决得到的线索带回生成。仍待回答的是,更便宜的检查器经过训练能补回多少,以及这种问法能推广到多少类错误。

\appendix\renewcommand{\thetable}{A\arabic{table}}\setcounter{table}{0}\renewcommand{\thefigure}{A\arabic{figure}}\setcounter{figure}{0}
\section{更大的混合专家模型作检查器}
我们测了一个总参数更多、每个 token 激活的参数也更多的混合专家模型:原版 Qwen3.5-122B-A10B(总参数 122B,每个 token 激活约 10B,加载时转成 FP8,两张卡)。同一套题、同一个前端。在没有干扰材料的 1,197 条上,默认阈值下它判出的错误回答只有 38.7\%(原样的工具定义)、45.3\%(整理成清单)、88.2\%(规则先核对好),误判都是 0,后两种组织方式下选项倒序后 4.3\% / 2.4\% 的题改判。这并非分辨力不足:同样这两种组织方式下 AUC 是 0.999 / 0.998,把阈值调到误判率 1\% 时能判出 96.2\% / 93.9\%,与 KnowLine(94.8\% / 98.1\%)相当——它只是整体偏向“没有问题”。但材料变长之后,排序本身也变差了(下表)。

\begin{table}[htbp]
\centering
\footnotesize
\caption{Qwen3.5-122B-A10B(FP8)在长材料下的会话事实判断,与 KnowLine、27B 对照(512 条,题目在后的朴素排版;KnowLine 取 4 次里的第一次)。}
\label{tab:moe}
\begin{adjustbox}{max width=\textwidth}
\setlength{\tabcolsep}{3.5pt}
\begin{tabular}{llrll}
\toprule
干扰材料 & 清单位置 & 122B:判出 / 误判(阈值 0.5) & AUC:122B / KnowLine / 27B & 误判率 1\% 时判出:122B / KnowLine / 27B \\
\midrule
无 & — & 42.9\% / 0.0\% & 0.998 / 0.998 / 1.000 & 97\% / 95\% / 100\% \\
1 万字 & 前 & 44.8\% / 0.0\% & 0.984 / 0.998 / 1.000 & 75\% / 96\% / 100\% \\
1 万字 & 后 & 24.1\% / 1.0\% & 0.977 / 0.982 / 1.000 & 25\% / 74\% / 100\% \\
12 万字 & 前 & 16.5\% / 0.7\% & 0.952 / 0.993 / 1.000 & 40\% / 80\% / 100\% \\
12 万字 & 后 & 28.8\% / 0.0\% & 0.951 / 0.976 / 1.000 & 45\% / 74\% / 100\% \\
24 万字 & 前 & 6.6\% / 0.0\% & 0.900 / 0.971 / — & 16\% / 55\% / — \\
24 万字 & 后 & 57.1\% / 0.0\% & 0.975 / 0.997 / — & 75\% / 92\% / — \\
\bottomrule
\end{tabular}
\end{adjustbox}
\end{table}
122B 在长材料下比只有它三分之一大、训过决策的 KnowLine 退化得更快:12 万字时,误判率 1\% 下的判出率从 97\% 降到 40–45\%(KnowLine 74–80\%),默认阈值下只判出两成上下;同一批题重跑,无干扰时的判出率在 43\% 到 46\% 之间。27B 在测过的各档上 AUC 都是 1.000。速度方面,122B 的决策接口逐条 89 毫秒,32 路吞吐 51 条每秒,但占两张卡。

\IfFileExists{en.tex}{}{%
\clearpage
\bibliographystyle{plainnat}
\bibliography{references}

\begin{thebibliography}{33}
\providecommand{\natexlab}[1]{#1}
\providecommand{\url}[1]{\texttt{#1}}
\expandafter\ifx\csname urlstyle\endcsname\relax
  \providecommand{\doi}[1]{doi: #1}\else
  \providecommand{\doi}{doi: \begingroup \urlstyle{rm}\Url}\fi

\bibitem[Antunes et~al.(2026)Antunes, Albuquerque, Schmith, Batista, da~Silva,
  Rossi, da~Silva, da~Costa, Bertotto, and Fausto]{antunes2026narrow}
Carlos~Andr{\'e} Antunes, Aldry Albuquerque, Gabriel de~Melo Schmith, Nat{\~a}
  Batista, Pedro Oziel~Escobar da~Silva, Stefano~Benko Rossi, Lingrid
  Dietrich~Lorenz da~Silva, Fl{\'a}via~Cristina da~Costa, Thiago Bertotto, and
  Luis~Fernando Fausto.
\newblock Narrow decision models: A {System-1} architecture for calibrated,
  typed decisions.
\newblock \emph{arXiv preprint arXiv:2610.25553}, 2026.

\bibitem[Balcan et~al.(2026)Balcan, Blum, Fragkia, Li, and
  Sharma]{balcan2026verify}
Maria-Florina Balcan, Avrim Blum, Kiriaki Fragkia, Zhiyuan Li, and Dravyansh
  Sharma.
\newblock Verify to amplify: Improving reasoning via learned chain-of-thought
  verification.
\newblock \emph{arXiv preprint arXiv:2603.03538}, 2026.

\bibitem[Chang et~al.(2025)Chang, Cao, and Lin]{chang2025monitoring}
Yurui Chang, Bochuan Cao, and Lu~Lin.
\newblock Monitoring decoding: Mitigating hallucination via evaluating the
  factuality of partial response during generation.
\newblock \emph{arXiv preprint arXiv:2503.03106}, 2025.

\bibitem[Elimelech et~al.(2026)Elimelech, Shalyt, and
  Kaminer]{elimelech2026catch}
Rotem Elimelech, Michael Shalyt, and Ido Kaminer.
\newblock Catch it where it happens: Real time error correction during {LLM}
  reasoning.
\newblock \emph{arXiv preprint arXiv:2611.13107}, 2026.

\bibitem[Ettifouri et~al.(2026)Ettifouri, Belfatmi, Alassan, and
  Dahhane]{ettifouri2026cusum}
El~Hassane Ettifouri, Ayoub Belfatmi, Mahaman Sanoussi~Yahaya Alassan, and
  Walid Dahhane.
\newblock {CUSUM}-shaped inference-time monitoring and targeted re-decoding for
  quantized small language model reasoning.
\newblock \emph{arXiv preprint arXiv:2607.20129}, 2026.

\bibitem[Gond et~al.(2026)Gond, Kamath, Ramjee, and Panwar]{gond2026llm42}
Raja Gond, Aditya~K. Kamath, Ramachandran Ramjee, and Ashish Panwar.
\newblock {LLM-42}: Enabling determinism in {LLM} inference with verified
  speculation.
\newblock \emph{arXiv preprint arXiv:2601.17768}, 2026.

\bibitem[Han et~al.(2025)Han, Huang, Liao, Jiang, Lu, Zhao, Wang, Zhou, Jiang,
  Liang, et~al.]{han2025jet}
Jinyi Han, Ying Huang, Ying Liao, Zishang Jiang, Xikun Lu, Haiquan Zhao, Xinyi
  Wang, Guanghao Zhou, Sihang Jiang, Jiaqing Liang, et~al.
\newblock Your models have thought enough: Training large reasoning models to
  stop overthinking.
\newblock \emph{arXiv preprint arXiv:2509.23392}, 2025.

\bibitem[Huang et~al.(2026)Huang, Bai, Chen, Chen, Chen, Guan, and
  Zhang]{huang2026sat}
Weiyang Huang, Xuefeng Bai, Kehai Chen, Xinyang Chen, Yibin Chen, Weili Guan,
  and Min Zhang.
\newblock {SAT}: Balancing reasoning accuracy and efficiency with stepwise
  adaptive thinking.
\newblock \emph{arXiv preprint arXiv:2604.07922}, 2026.

\bibitem[Jiang et~al.(2023)Jiang, Xu, Gao, Sun, Liu, Dwivedi-Yu, Yang, Callan,
  and Neubig]{jiang2023flare}
Zhengbao Jiang, Frank~F. Xu, Luyu Gao, Zhiqing Sun, Qian Liu, Jane Dwivedi-Yu,
  Yiming Yang, Jamie Callan, and Graham Neubig.
\newblock Active retrieval augmented generation.
\newblock \emph{arXiv preprint arXiv:2305.06983}, 2023.

\bibitem[Kang et~al.(2026)Kang, Chen, and Li]{kang2026csafegen}
Mintong Kang, Zhaorun Chen, and Bo~Li.
\newblock {C-SafeGen}: Certified safe {LLM} generation with claim-based
  streaming guardrails.
\newblock \emph{arXiv preprint arXiv:2610.34961}, 2026.

\bibitem[Khan and Khan(2026)]{khan2026companion}
Rafflesia Khan and Nafiul~Islam Khan.
\newblock The cognitive companion: A lightweight parallel monitoring
  architecture for detecting and recovering from reasoning degradation in {LLM}
  agents.
\newblock \emph{arXiv preprint arXiv:2604.13759}, 2026.

\bibitem[Lazaridis et~al.(2026)Lazaridis, Sharma, Bates, King, Lu, and
  FitzGerald]{lazaridis2026neuron}
Aristotelis Lazaridis, Aman Sharma, Dylan Bates, Brian King, Vincent Lu, and
  Jack FitzGerald.
\newblock When can one neuron fix repetition loops in {LLMs}?
\newblock \emph{arXiv preprint arXiv:2606.13705}, 2026.

\bibitem[Li et~al.(2026)Li, Miao, Krishnan, and Padman]{li2026jevjudge}
Yubo Li, Yidi Miao, Ramayya Krishnan, and Rema Padman.
\newblock {JEV}-as-a-judge: Accept when confident, escalate when unsure.
\newblock \emph{arXiv preprint arXiv:2609.26550}, 2026.

\bibitem[Lightman et~al.(2023)Lightman, Kosaraju, Burda, Edwards, Baker, Lee,
  Leike, Schulman, Sutskever, and Cobbe]{lightman2023verify}
Hunter Lightman, Vineet Kosaraju, Yura Burda, Harri Edwards, Bowen Baker, Teddy
  Lee, Jan Leike, John Schulman, Ilya Sutskever, and Karl Cobbe.
\newblock Let's verify step by step.
\newblock \emph{arXiv preprint arXiv:2305.20050}, 2023.

\bibitem[{MachinePulse AI}(2026)]{karpo2026decision}
{MachinePulse AI}.
\newblock {Karpo Decision}: Open-weight decision models from {0.8B} to {31B}.
\newblock Hugging Face model cards and inference code, November 2026.
\newblock URL \url{https://huggingface.co/MachinePulseAI}.
\newblock Latency and benchmark figures are self-reported.

\bibitem[{Mapika}(2026)]{decider2026}
{Mapika}.
\newblock decider: A family of {System One}-style models fine-tuned from
  {Qwen3.5}.
\newblock GitHub repository, 2026.
\newblock URL \url{https://github.com/Mapika/decider}.
\newblock Benchmark figures are self-reported.

\bibitem[{PelaAI}(2026)]{pelaai2026knowline}
{PelaAI}.
\newblock {KnowLine-35B-A3B-Gen1.5}: A {35B-A3B} decision model served with
  read twice.
\newblock Hugging Face model card, 2026.
\newblock URL \url{https://huggingface.co/PelaAI/KnowLine-35B-A3B-Gen1.5}.
\newblock Fine-tuned from Qwen3.5-35B-A3B; benchmark figures are self-reported.

\bibitem[Qiu et~al.(2026)Qiu, Wang, Li, Li, et~al.]{qiu2026qwen38next}
Zihan Qiu, Zekun Wang, Xiao Li, Yanpeng Li, et~al.
\newblock On the design of {Qwen3.8-Next} architecture: Evaluation, efficiency,
  and training stability.
\newblock \emph{arXiv preprint arXiv:2608.30320}, 2026.

\bibitem[{Qwen Team}(2026)]{qwen2026qwen38}
{Qwen Team}.
\newblock {Qwen3.8-Max}: A new bar for coding and cowork.
\newblock Blog post; citation as given on the Hugging Face model card
  \texttt{Qwen/Qwen3.8-27B}, August 2026.
\newblock URL \url{https://qwen.ai/blog?id=qwen3.8}.
\newblock No technical report on arXiv for the Qwen3.8 family as of Nov.\ 2026.

\bibitem[Roitman(2026)]{roitman2026guide}
Haggai Roitman.
\newblock The hitchhiker's guide to {System 1} models: Fast decision-making
  beyond {LLMS}.
\newblock \emph{arXiv preprint arXiv:2610.33775}, 2026.

\bibitem[{shibing624}(2026)]{trainjev2026}
{shibing624}.
\newblock train-jev: Train {JEV}-style {System 1} decision models on {Qwen3.5}
  and {Qwen3.8-27B}.
\newblock GitHub repository, 2026.
\newblock URL \url{https://github.com/shibing624/train-jev}.

\bibitem[Subramanian(2026)]{subramanian2026jev}
Shreyas Subramanian.
\newblock To {Jev} or not to {Jev}: When can {System-1} decision models replace
  {LLM} judges?
\newblock \emph{arXiv preprint arXiv:2611.00505}, 2026.

\bibitem[Wang et~al.(2026)Wang, Liu, Pei, and Xiao]{wang2026rom}
Xinyan Wang, Xiaogeng Liu, Ming Pei, and Chaowei Xiao.
\newblock {ROM}: Real-time overthinking mitigation via streaming detection and
  intervention.
\newblock \emph{arXiv preprint arXiv:2603.22016}, 2026.

\bibitem[Weng et~al.(2026)Weng, Liu, Chen, and Manoharan]{weng2026ownjev}
Yuchuan Weng, Chi Liu, Xin Chen, and Srinivasan Manoharan.
\newblock Our own {Jev}: Typed decisions in one forward pass, from an in-house
  judge to open {LoRA} models.
\newblock \emph{arXiv preprint arXiv:2610.29052}, 2026.

\bibitem[Wu et~al.(2026)Wu, Li, Guo, Liu, Li, Wang, and Hu]{wu2026uncertainty}
Xianzong Wu, Xiaohong Li, Yuejun Guo, Xinyang Liu, Tianlin Li, Junjie Wang, and
  Qiang Hu.
\newblock Do uncertainty signals help? a systematic study of uncertainty-aware
  decoding with rollback mechanisms.
\newblock \emph{arXiv preprint arXiv:2608.14653}, 2026.

\bibitem[Yang et~al.(2025{\natexlab{a}})Yang, Bai, Liu, Yu, Fan, Dang, Zhang,
  Liu, Zhu, and Chen]{yang2025specexit}
Rubing Yang, Huajun Bai, Song Liu, Guanghua Yu, Runzhi Fan, Yanbin Dang,
  Jiejing Zhang, Kai Liu, Jianchen Zhu, and Peng Chen.
\newblock {SpecExit}: Accelerating large reasoning model via speculative exit.
\newblock \emph{arXiv preprint arXiv:2509.24248}, 2025{\natexlab{a}}.

\bibitem[Yang et~al.(2025{\natexlab{b}})Yang, Kautz, and
  Hatamizadeh]{yang2025gdn}
Songlin Yang, Jan Kautz, and Ali Hatamizadeh.
\newblock Gated delta networks: Improving {Mamba2} with delta rule.
\newblock In \emph{International Conference on Learning Representations
  (ICLR)}, 2025{\natexlab{b}}.
\newblock arXiv:2412.06464.

\bibitem[Yang et~al.(2026)Yang, Li, Zhang, Ma, Wang, Wei, Ye, Cai, Hariri,
  Chaudhary, and Han]{yang2026cantdecide}
Wang Yang, Xinpeng Li, Yanyan Zhang, Chuang Ma, Shouren Wang, Jianzhe Wei,
  Liqin Ye, Xiaoran Cai, Mohsen Hariri, Vipin Chaudhary, and Xiaotian Han.
\newblock What can't {Jev} decide? probing the limits of one-pass decision
  models.
\newblock \emph{arXiv preprint arXiv:2610.24929}, 2026.

\bibitem[Yu et~al.(2026)Yu, Wang, Wang, Li, Teng, Ma, and
  Wang]{yu2026sentguard}
Jiaqi Yu, Xin Wang, Yixu Wang, Jie Li, Yan Teng, Xingjun Ma, and Yingchun Wang.
\newblock {SentGuard}: Sentence-level streaming guardrails for large language
  models.
\newblock \emph{arXiv preprint arXiv:2606.02041}, 2026.

\bibitem[Zhang et~al.(2025)Zhang, Gao, Xu, and Wu]{zhang2025race}
Mohan Zhang, Jiaxuan Gao, Shusheng Xu, and Yi~Wu.
\newblock Reasoning is not a race: When stopping early beats going deeper.
\newblock In \emph{Advances in Neural Information Processing Systems 38
  (NeurIPS)}, 2025.

\bibitem[Zhang et~al.(2024)Zhang, Chi, Nguyen, Upasani, Bikel, Weston, and
  Smith]{zhang2024backtracking}
Yiming Zhang, Jianfeng Chi, Hailey Nguyen, Kartikeya Upasani, Daniel~M. Bikel,
  Jason Weston, and Eric~Michael Smith.
\newblock Backtracking improves generation safety.
\newblock \emph{arXiv preprint arXiv:2409.14586}, 2024.

\bibitem[Zheng et~al.(2023)Zheng, Yin, Xie, Sun, Huang, Yu, Cao, Kozyrakis,
  Stoica, Gonzalez, Barrett, and Sheng]{zheng2023sglang}
Lianmin Zheng, Liangsheng Yin, Zhiqiang Xie, Chuyue Sun, Jeff Huang, Cody~Hao
  Yu, Shiyi Cao, Christos Kozyrakis, Ion Stoica, Joseph~E. Gonzalez, Clark
  Barrett, and Ying Sheng.
\newblock {SGLang}: Efficient execution of structured language model programs.
\newblock \emph{arXiv preprint arXiv:2312.07104}, 2023.

\bibitem[Zhong et~al.(2026)Zhong, Tanriverdi, Kale, and
  Vishwanath]{zhong2026verytrace}
Ninghan Zhong, Ahmet~Ege Tanriverdi, Kaan Kale, and Sriram Vishwanath.
\newblock {VeryTrace}: Verifying reasoning traces through compilable formalism
  and structured verification.
\newblock \emph{arXiv preprint arXiv:2606.24124}, 2026.

\end{thebibliography}
}

\end{document}